\documentclass{article}

\usepackage{ICLR/iclr2027_conference,times}
\iclrfinalcopy

\usepackage[utf8]{inputenc} %
\usepackage[T1]{fontenc}    %
\usepackage{hyperref}       %
\usepackage{url}            %
\usepackage{booktabs}       %
\usepackage{amsfonts}       %
\usepackage{amsmath}        %
\usepackage{nicefrac}       %
\usepackage{microtype}      %
\usepackage[dvipsnames]{xcolor}
\usepackage{array}          %

\usepackage{subfigure}
\usepackage{multirow}
\usepackage{makecell}
\usepackage{algorithm}
\usepackage[noend]{algpseudocode}
\usepackage{seqsplit}
\usepackage{minibox}
\usepackage{amssymb}
\usepackage{enumitem}       %
\usepackage{wrapfig}

\usepackage{tikz}
\usetikzlibrary{shapes,backgrounds,arrows,fit,calc,patterns}

\usepackage{booktabs}
\usepackage{tabularx}
\usepackage{array}
\usepackage{makecell}

\newcolumntype{Y}{>{\centering\arraybackslash}X}

\newcommand{\ie}{\emph{i.e.,}~}
\newcommand{\eg}{\emph{e.g.,}~}

\usepackage{pifont}
\newcommand{\tmark}{{\color{orange}\ding{115}}}
\newcommand{\cmark}{{\color{ForestGreen}\ding{51}}} %
\newcommand{\xmark}{{\color{red}\ding{55}}} %

\newcommand{\para}[1]{\textbf{#1}}

\usepackage{amsmath} %
\usepackage{bm} %
\usepackage{bbm} %
\usepackage{amsthm}
\usepackage{mathtools}
\usepackage{dsfont}

\newcommand{\ep}{\varepsilon}
\renewcommand{\epsilon}{\ep}

\makeatletter
\@ifundefined{proposition}{%
    
}{}
\@ifundefined{definition}{%
}{}
\@ifundefined{lemma}{%
    
}{}
\@ifundefined{corollary}{%
    \newtheorem{corollary}{Corollary}
}{}
\@ifundefined{theorem}{%
    \newtheorem{theorem}{Theorem}
}{}
\@ifundefined{corollary}{%
    
}{}
\@ifundefined{assumption}{%
    \newtheorem{assumption}{Assumption}
}{}
\@ifundefined{problem}{%
    
}{}
\@ifundefined{problem*}{%
    \newtheorem*{problem*}{Problem}
}{}
\@ifundefined{claim}{%
    
}{}
\@ifundefined{example}{%
    
}{}
\@ifundefined{implication}{%
    
}{}
\@ifundefined{remark*}{%
    \newtheorem*{remark*}{Remark}
}{}
\makeatother

\DeclareMathOperator{\argmin}{\arg\min}

\newtheorem{innercustomgeneric}{\customgenericname}
\providecommand{\customgenericname}{}
\newcommand{\newcustomtheorem}[2]{%
  \newenvironment{#1}[1]
  {%
   \renewcommand\customgenericname{#2}%
   \renewcommand\theinnercustomgeneric{##1}%
   \innercustomgeneric
  }
  {\endinnercustomgeneric}
}
\newcustomtheorem{customclaim}{Claim}

\renewcommand{\(}						{\left(}
\renewcommand{\)}						{\right)}
\renewcommand{\[}						{\left[}
\renewcommand{\]}						{\right]}

\providecommand{\Prob}{\mathbbm{P}}

\providecommand{\Exp}{\mathbbm{E}}

\providecommand{\Ind}{\mathbbm{I}}

\def\yh{\hat{{y}}}

\def\Qh{\hat{{Q}}}

\def\Sh{\hat{{S}}}

\def\As{\mathcal{{A}}}

\def\Cs{\mathcal{{C}}}
\def\Ds{\mathcal{{D}}}

\def\Hs{\mathcal{{H}}}

\def\Ls{\mathcal{{L}}}
\def\Ms{\mathcal{{M}}}

\def\Os{\mathcal{{O}}}

\def\Rs{\mathcal{{R}}}
\def\Ss{\mathcal{{S}}}

\def\Vs{\mathcal{{V}}}

\def\Xs{\mathcal{{X}}}
\def\Ys{\mathcal{{Y}}}

\newcommand{\sm}{\textbf{SSR}}
\newcommand{\ssr}{\sm}

\newcommand{\selectiveriskviolation}{\Vs}

\newcommand{\taskactionspace}{\As^\text{task}}
\newcommand{\shieldingpolicy}[1]{{\color{black}\pi_{#1}^\text{sh}}}
\newcommand{\executionpolicy}[1]{{\color{black}\pi_{#1}^\text{exe}}}

\newcommand{\taskpolicy}[1]{{\color{black}\pi_{#1}^\text{task}}}
\newcommand{\safetyscorer}[1]{{\color{black}\bar{Q}_{#1}^\text{cost}}}

\newcommand{\taskaction}[2]{{\color{black}a_{#1,#2}^\text{task}}}

\newcommand{\alg}[2]{\mathsf{Alg}_{\text{#1}}^{\text{#2}}}
\newcommand{\restalg}{\mathsf{PolicyAndScorerAdaptation}}

\newcommand{\ocainfer}{\mathsf{Infer}_{\text{OCA}}}
\newcommand{\ocaupdate}{\mathsf{Update}_{\text{OCA}}}

\newcommand{\labelspace}{{\color{black}\Ys^\text{label}}}

\newcommand{\tred}[1]{{\color{black}#1}}

\title{Online Conformal Shielding: Safe Adaptation under Coupled Distribution Shifts}

\author{
  Jaewan Choi\thanks{Equal contribution.} \\
  POSTECH GSAI
  \And
  Yoonjae Jung\footnotemark[1] \\
  POSTECH GSAI
  \And
  Minjae Lee \\
  POSTECH GSAI
  \And
  Sangdon Park \\
  POSTECH GSAI \& CSE
}

\begin{document}

\maketitle
\lhead{Preprint}

\begin{abstract}

Safe online adaptation requires balancing useful exploration with execution-time risk control.
We identify two challenges: a \emph{safety--exploration imbalance} between overly conservative and overly permissive control, and \emph{safety staleness}, where risk control becomes outdated under coupled exogenous environment shifts and endogenous policy/scorer updates.
We propose \emph{Online Conformal Shielding (OCS)}, a pre-execution safety framework for online adaptation.
OCS selectively executes proposed actions or intervenes, updating its threshold from partial safety feedback while the task policy and scorer continue to adapt.
Our \emph{generic reduction to online conformal abstention} (OCA) transfers suitable selective-risk guarantees to shielding without explicitly modeling the source of distribution shift.
We further develop a \emph{prior-aware OCA variant} that uses pre-adaptation information to guide early threshold selection, with a well-placed prior improving the resulting safety guarantee.
Under non-anticipating interaction, we establish a high-probability \emph{adaptive safety guarantee}: at a prescribed interaction budget, the realized average safety cost among executed task actions is bounded by the target level plus an explicit finite-sample slack.
On VLA manipulation in ManiSkill and continuous control in Safety-Gymnasium, OCS keeps the selective safety risk near the target level under coupled shifts, where policy-level safe RL and fixed shields exceed it, while executing over $95\%$ of the steps on ManiSkill.

\end{abstract}

\vspace{-1.5ex}
\section{Introduction}
\label{sec:intro}

Adapting a pretrained policy to a new environment requires interaction: the agent must collect experience where its existing knowledge is incomplete.
This is particularly important for vision-language-action (VLA) policies in robotics, where changes in visual appearance, physical environments, or robot dynamics can undermine performance after deployment.
    Online reinforcement learning offers a practical route to improvement, but the exploration that supply adaptation data may themselves cause collisions, object damage, or other costly failures.
\emph{Safe adaptation} therefore demands more than a safe final policy: it must control execution-time risk while preserving enough interaction for learning.

A first challenge is the \emph{safety--exploration imbalance}.
Policy-level safe RL shapes or constrains the task policy to limit safety costs~\citep{achiam2017constrained,ray2019benchmarking}.
Tight constraints can suppress useful exploration, whereas loose constraints can permit unsafe executions before observed costs correct the policy.
Runtime shielding mitigates this tension by separating action proposal from execution: the task policy continues to propose exploratory actions, while a shield selectively intercepts proposals judged too risky~\citep{bloem2015shield,alshiekh2018safe}.
This separation enables immediate intervention without waiting for the task policy to become safe, but its effectiveness depends on whether the shield remains reliable.
This introduces a second challenge, \emph{safety staleness}: a previously valid safety mechanism may no longer provide its intended risk control as the interaction process changes.
Deployment introduces \emph{exogenous shifts}, such as new visual conditions or transition dynamics.
Adaptation then induces \emph{endogenous shifts}, because policy and safety-risk-scorer updates change both the visited state--action distribution and the scores used for shielding.
We refer to their joint effect as \emph{coupled distribution shifts}.
A fixed calibration threshold can become stale, while model-based or certificate-based shields remain valid only as long as their supporting assumptions hold~\citep{bloem2015shield,alshiekh2018safe,bastani2021safe,banerjee2024dynamic}.
Safe adaptation thus requires not only selective execution, but also safety control that remains valid as the closed-loop system evolves.

\begin{figure*}[t]
    \centering
    \includegraphics[width=0.9\textwidth]{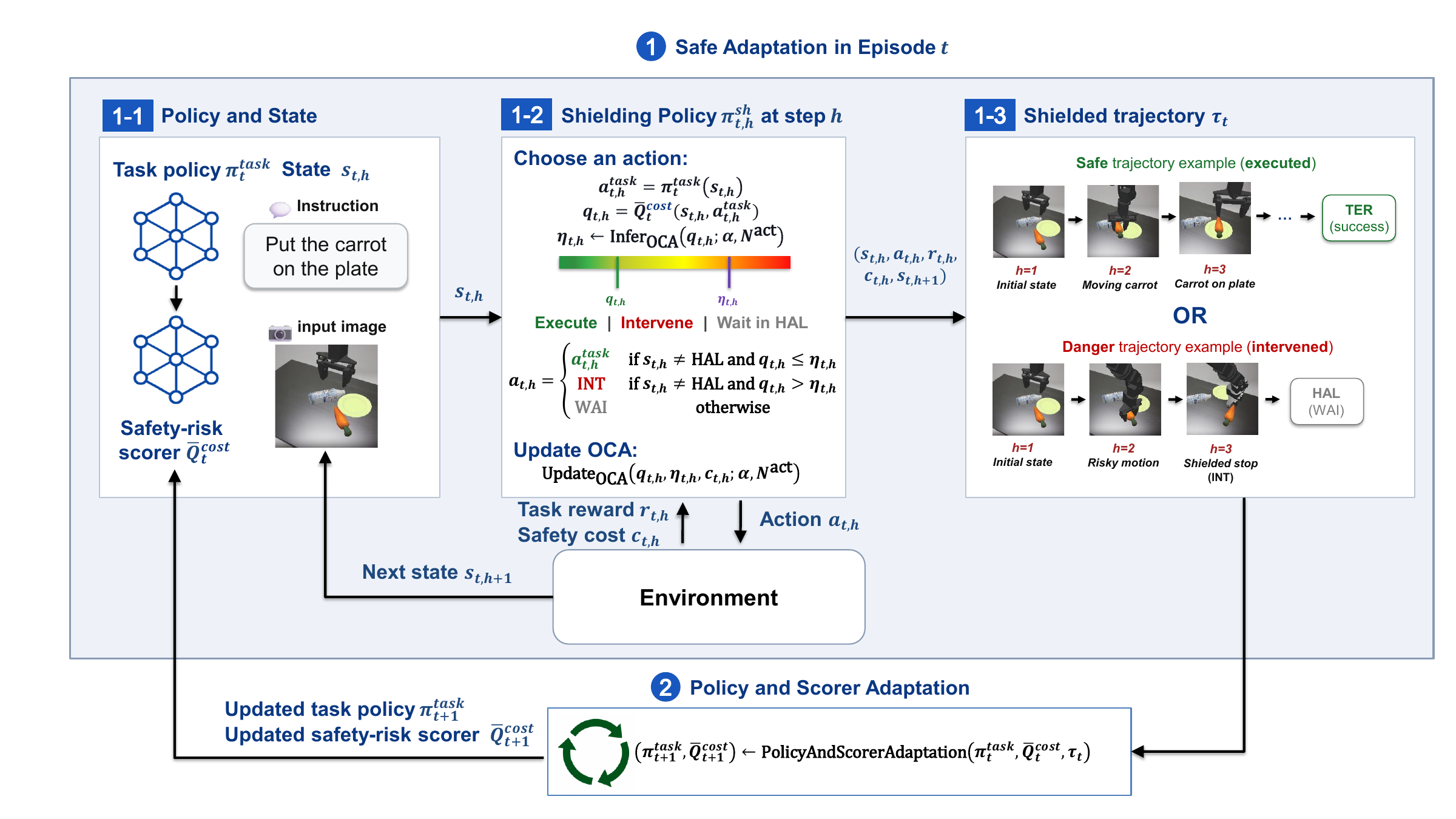}
    \vspace{-1.0ex}
    \caption{
    Overview of \textsc{OCS}. At each step, the task policy proposes an action, the safety-risk scorer scores it, and an OCA-sampled threshold decides whether to execute it or intervene ($\texttt{INT}$). The shielded trajectory then updates the task policy and the scorer.
    }
    \label{fig:method_overview}
    \vspace{-2ex}
\end{figure*}

We propose \emph{Online Conformal Shielding} (OCS), which adapts an execution threshold online while the task policy and safety-risk scorer continue to learn from shielded interaction.
The shield either executes a proposed action or intervenes, observing the proposed action's safety cost only when it is executed.
Figure~\ref{fig:method_overview} illustrates the OCS framework.
Our framework provides a \emph{generic reduction from OCS to online conformal abstention} (OCA)~\citep{lee2026onlineconformalabstention}, transferring suitable partial-feedback guarantees to execution-level risk control under coupled shifts.
This reduction accommodates different policy and scorer update rules without requiring an accurate dynamics model or a safe initial task policy.
We further develop a \emph{prior-aware OCA variant for fast safe adaptation}: information available before interaction guides early threshold selection, with a well-placed prior improving the resulting safety guarantee.
Finally, we establish a high-probability \emph{adaptive safety guarantee}: at a prescribed interaction budget, the realized average safety cost among executed task actions is bounded by the target level plus an explicit finite-sample slack.
Under non-anticipating interaction, this slack vanishes as the budget grows when the executed-task fraction stays bounded away from zero.

We evaluate OCS on VLA manipulation in ManiSkill and continuous control in Safety-Gymnasium, using constrained-RL updates for policy adaptation.
Under deployment and policy-induced shifts, OCS keeps the selective safety risk within $0.020$--$0.026$ for a target level of $0.025$ across five ManiSkill environments, near the target in every environment, where the baselines (PPO-Lag~\citep{ray2019benchmarking}, fixed shields, and CPC~\citep{prinster2026conformal}) exceed it, while OCS still executes over $95\%$ of the proposed actions.
These results demonstrate how online shielding balances execution-time risk control with useful interaction for continued adaptation.

\vspace{-1ex}
\section{Related Work}
\vspace{-1ex}
\label{sec:rel}

We introduce closely related work on safe adaptation.
Appendix~\ref{sec:addrel} discusses conformal safety control and compares the safety assumptions and shift robustness of representative methods (Table~\ref{tab:rel_comparison}).

\para{Policy-level Safe RL.}
Constrained RL, including CPO~\citep{achiam2017constrained} and PPO-Lag~\citep{ray2019benchmarking}, optimizes task return subject to expected cumulative safety-cost constraints.
Provably safe exploration methods extend safety guarantees to learning~\citep{ding2020provablyefficientsafeexploration,bura2022dopedoublyoptimisticpessimistic,xiong2023provablysafereinforcementlearning,wagener2021safereinforcementlearningusing}, under method-specific assumptions (Table~\ref{tab:rel_comparison}).
OPDOP assumes linear transition, reward, and utility models; DOPE and SUCBVI require finite state--action spaces, with DOPE also requiring a safe baseline. SAILR requires a backup policy and a safety critic admissible under the true dynamics.
VLA post-training also uses online RL~\citep{liu2025can,lu2025vla,chen2025conrft}, including safety-constrained adaptation~\citep{zhang2025safevla}.
Policy-only methods can face the \emph{safety--exploration imbalance}: tight constraints suppress useful exploration, while loose ones permit unsafe execution until feedback corrects the policy. Their guarantees need not survive dynamics changes outside their assumptions.
\textsc{OCS} instead separates exploratory action proposals from execution decisions, controlling realized safety risk among executed task actions for general bounded costs without finite/linear environment assumptions or a safe initial task policy.

\para{Runtime Shielding and VLA Safety.}
Shielding monitors a policy at runtime and replaces a proposed action when it may violate a safety specification~\citep{bloem2015shield}, a framework introduced to safe RL by \citet{alshiekh2018safe}.
In its original formulation for reactive systems, a shield is synthesized from a formal safety specification and corrects the system's output only when necessary to prevent a violation, enforcing the specification while otherwise preserving the original behavior.
\citet{konighofer2025shields} provide a recent overview of shielding for safe RL.
Learned safety layers, recovery policies, and safety classifiers that hand control to an expert~\citep{dalal2018safe,thananjeyan2021recovery,zhang2017query} intervene similarly but without formal risk guarantees.
Such selective intervention can mitigate the \emph{safety--exploration imbalance} by retaining admissible exploratory actions.
Classical and model-predictive shields rely on sound finite abstractions or dynamics models with invariant-set and recoverability conditions~\citep{bastani2021safe,li2020robust}, while safe exploration with policy priors requires a conservative prior policy and a calibrated dynamics model~\citep{sooper2026}.
MPS supports continuous systems, and DMPS~\citep{banerjee2024dynamic} adds planned recovery, but both retain model and backup requirements.
RAMPS~\citep{ambadkar2026robust} scales model-predictive shielding with a learned linear dynamics model and a multi-step robust CBF, but its guarantee holds relative to that model's error bound and a known polyhedral unsafe set.
Such certificates can suffer from \emph{safety staleness} when exogenous environment changes invalidate their assumptions.
Adaptive shields that update their safety model~\citep{kwon2025runtime} mitigate this only under structural assumptions on the dynamics and cost function.
VLA safety methods detect failures or correct actions at inference time~\citep{gu2025safe,hu2025vlsa,yang2025fpc}; SAFE~\citep{gu2025safe} uses conformal failure detection for a fixed policy. These results do not establish risk control throughout online policy adaptation.
\textsc{OCS} retains intervention but requires no calibrated dynamics model or certified safety critic. Under Assumption~\ref{ass:oca}, its online updates control selective risk under coupled distribution shifts (Theorem~\ref{thm:finite-horizon-ocs}).

\vspace{-1ex}
\section{Problem: Safe Adaptation under Coupled Distribution Shifts} 
\vspace{-1ex}
\label{sec:problem}

We consider safe reinforcement learning with intervention for online adaptation to a new target environment.
Deployment from the pretraining environment to the target environment introduces an exogenous distribution shift.
During adaptation, a target MDP remains fixed, while updates to a policy induce endogenous shifts in the interaction distribution.
To this end, we view the target environment as a constrained Markov decision process $\Ms \coloneqq (\Ss, \As, p, p_1, \Rs, \Cs, \alpha,  \gamma_R, \gamma_C, H)$, where 
$\Delta(\Xs)$ denotes the set of probability distributions over $\Xs$,
$\Ss$ is a state space, 
$\As$ is an action space, 
$\Rs$ is a set of reward values, 
$\Cs \coloneqq [0, 1]$ is a set of safety cost values,
$p: \Ss \times \As \to \Delta(\Ss \times \Rs \times \Cs)$ is a transition kernel, 
$p_1 \in \Delta(\Ss)$ is an initial state distribution, 
$\alpha \in (0, 1)$ is a desired safety risk level, 
$\gamma_R, \gamma_C \in [0, 1]$ are discount factors for rewards and costs, respectively, 
and
$H$ is the maximum horizon.
For indexed sequences, we use the shorthand $z_{i:j}\coloneqq(z_i,\ldots,z_j)$ and $z_{t,i:j}\coloneqq(z_{t,i},\ldots,z_{t,j})$, with index ranges $i>j$ denoting the empty sequence.
The following includes details on our setup.

\para{State Space $\Ss$.}
We consider a general state space $\Ss$, whose representation depends on the task domain.
Besides ordinary task states, $\Ss$ includes a successful terminal state $\texttt{TER}$ and a halted state $\texttt{HAL}$.
Each episode $t$ starts at $s_{t,1}\sim p_1$, where $p_1$ is supported on $\Ss\setminus\{\texttt{TER},\texttt{HAL}\}$.

\para{Action Space $\As$.}
The action space $\As\coloneqq\As^{\text{task}}\cup\{\texttt{INT},\texttt{WAI}\}$ consists of task actions, intervention, and waiting.
As a last-resort safety measure, $\texttt{INT}$ replaces the proposed task action and hands control to an external supervisor or a safe recovery mechanism.

\para{Policy.}
We design an \emph{execution policy} $\executionpolicy{}: \Ss \to \As$
that selects the executed action through action decoding, possibly using internal randomization.
It may be updated from observed interaction history both between and within episodes, potentially changing the induced state-action distribution.
Dependence on history and randomization is left implicit in the notation.

\para{State Transition Kernel, Reward, and Cost.}
The joint kernel $p:\Ss\times\As\to\Delta(\Ss\times\Rs\times\Cs)$ specifies the conditional distribution of the next state, reward, and cost given the current state and action.
At ordinary task states, the admissible actions are $\As^{\text{task}}\cup\{\texttt{INT}\}$.
Choosing $\texttt{INT}$ moves the process to $\texttt{HAL}$ with zero reward and unit cost, the latter assigned as a conservative convention.
In $\texttt{HAL}$, only $\texttt{WAI}$ is admissible; it leaves the state unchanged and yields zero reward and cost.
Thus, intervention ends task execution but does not itself terminate the episode.
On task completion, the process enters $\texttt{TER}$ and the episode ends; no further action is selected.

\para{Trajectory.}
Online adaptation proceeds over $T$ episodes.
Here, $T$ counts episodes until adaptation ends and may be random, depending on the observed history.
Let $t\in\{1,\ldots,T\}$ index trajectories and $h\in\{1,\ldots,H\}$ index within-trajectory steps.
Interaction between an execution policy and an environment yields a trajectory $\tau_t\coloneqq\{(s_{t,h},a_{t,h},r_{t,h},c_{t,h},s_{t,h+1})\}_{h=1}^{H_t}$, where $H_t$ is the \emph{effective horizon}.
It counts recorded interaction steps until task completion, horizon $H$, or termination of adaptation.
We also define the \emph{task horizon} $H_t^{\text{task}}\coloneqq\sum_{h=1}^{H_t}\mathbbm{1}(a_{t,h}\in\taskactionspace)$, counting executed task actions, and the \emph{active horizon} $H_t^{\text{act}}\coloneqq\sum_{h=1}^{H_t}\mathbbm{1}(a_{t,h}\in\taskactionspace\cup\{\texttt{INT}\})$, counting active steps, \ie task actions or interventions.
Thus, $H\ge H_t\ge H_t^{\text{act}}\ge H_t^{\text{task}}$.
Given an MDP, we write $\tau\sim\executionpolicy{}$ for sampling from the trajectory distribution induced by the policy.

\para{Selective Safety Risk.}
As for our safety metric, we use a \emph{selective safety risk} (SSR):
\begin{equation*}
    \ssr(\tau_{1:T})
    \coloneqq
    \frac{
        \sum_{t=1}^T \sum_{h=1}^{H_t}
        \mathbbm{1}(a_{t,h} \in \taskactionspace)
        \cdot c_{t,h}
    }{
        \sum_{t=1}^T H_t^{\text{task}}
    }.
\end{equation*}
When no task action is executed, we set $\sm(\tau_{1:T})=\alpha$ by convention.
Intuitively, SSR measures the average realized safety cost over all executed task actions across adaptation episodes, and we aim to control this quantity at the desired safety-risk level $\alpha$.
Here, we note that SSR has the form of a realized false discovery proportion if $c_{t,h}\in\{0,1\}$ and $\sum_{t=1}^T H_t^{\text{task}}>0$.

\para{Efficiency.}
A conservative execution policy may meet the safety-risk target yet allow too little task execution to be useful.
We measure task-execution \emph{efficiency} as the fraction of interaction steps executing task actions: $\textbf{Eff}(\tau_{1:T})\coloneqq\sum_{t=1}^{T}H_t^{\text{task}}\;/\;\sum_{t=1}^{T}H_t$.
This definition has two desirable properties.
First, it does not penalize early success: completion without intervention gives $H_t^{\text{task}}=H_t\le H$ and a task-execution fraction of one.
Second, it accounts for intervention-induced inactivity: after intervention, the process waits in \texttt{HAL} until horizon $H$ or adaptation ends.
Intervention and recorded waiting count toward $H_t$ but not $H_t^{\text{task}}$, giving $H_t^{\text{task}}<H_t\le H$.

\para{Goal.}
We seek an online adaptation algorithm $\alg{}{}$ that updates its execution policy using the observed history: $\executionpolicy{t,h}=\alg{}{}(\tau_{1:t-1},\tau_{t,1:h-1})$.
It should achieve a high expected average discounted task return $\Exp J_T^{\text{task}}(\tau_{1:T})\coloneqq\Exp\[\frac{1}{T}\sum_{t=1}^{T}\sum_{h=1}^{H_t}\gamma_R^{h-1}r_{t,h}\]$ while satisfying, for any $\delta\in(0,1)$,
\begin{equation}
    \Prob\Big(\sm(\tau_{1:T})\le\alpha+\ep(\tau_{1:T},\delta)\Big)\ge1-\delta,
    \label{eq:problem}
\end{equation}
where expectation and probability are over the interaction between $\Ms$ and $\alg{}{}$.
We call this \emph{adaptive safety at level $\alpha$} if the prespecified, trajectory-dependent slack $\ep(\tau_{1:T},\delta)\ge0$ is non-increasing in $\delta$ and, for each fixed $\delta$, vanishes in probability as the realized active-step count $N^{\mathrm{act}}(\tau_{1:T})\coloneqq\sum_{t=1}^{T}H_t^{\mathrm{act}}\to\infty$.
Section~\ref{sec:theory} gives sufficient conditions for our method.
With bounded nonnegative task-action rewards, higher expected return raises a necessary lower bound on expected efficiency, which we do not optimize explicitly (Appendix~\ref{sec:discussion-return-efficiency}).

\vspace{-1ex}
\section{Method: Online Conformal Shielding}
\vspace{-1ex}
\label{sec:method}

We propose \emph{Online Conformal Shielding} (OCS)
for safe online policy adaptation under coupled exogenous and endogenous
distribution shifts. OCS compares each proposed action's safety-risk score with
an adaptive threshold to decide whether to execute or intervene. Our generic
reduction to online conformal abstention (OCA)
\citep{lee2026onlineconformalabstention} transfers the selective-risk guarantee of
any OCA procedure satisfying Assumption~\ref{ass:oca} to execution-level safety.
We develop a prior-aware OCA variant that uses pre-adaptation information
to guide threshold selection.

\vspace{-1ex}
\subsection{Shielding Policy}
\label{sec:shieldingpolicy}
\vspace{-1ex}

We implement the execution policy using a \emph{shielding policy} that decides whether to execute a proposed task action or intervene \citep{bloem2015shield,alshiekh2018safe}.
At each decision step, the task policy first proposes an action without executing it:
$\taskpolicy{t}: \Ss \to \taskactionspace$.
The proposed action is evaluated by an action-conditioned safety-risk scorer
$\safetyscorer{t}: \mathcal S \times \mathcal A^\text{task} \rightarrow [0,1]$,
which predicts the safety risk associated with executing the proposed action at the current state.
Given the current task action $\taskaction{t}{h} \coloneqq   \taskpolicy{t}(s_{t,h})$, its safety-risk score $q_{t,h}\coloneqq\safetyscorer{t}(s_{t,h},\taskaction{t}{h})$, and a threshold
$\eta_{t,h}$, the shielding policy decides whether it shields the current action or not, as follows:
\begin{equation}
    \shieldingpolicy{t, h}
    \left(
        s_{t,h};
        \eta_{t,h}
    \right)
    \coloneqq
    \begin{cases}
        \taskaction{t}{h}
        &
        \text{if }
        s_{t,h}\neq\texttt{HAL} \text{~and~} q_{t,h} \leq \eta_{t,h}
        \\[1mm]
        \texttt{INT}
        &
        \text{if }
        s_{t,h}\neq\texttt{HAL} \text{~and~} q_{t,h} > \eta_{t,h}
        \\
        \texttt{WAI} &
        \text{otherwise}
    \end{cases}.
    \label{eq:shieldingpolicy}
\end{equation}
Thus, the proposed task action is executed only when its predicted safety risk does not exceed the selected threshold. Otherwise, the shielding policy intervenes by choosing $\texttt{INT}$. 
Section~\ref{sec:learning} describes how the task policy, safety-risk scorer, and threshold are updated.

\subsection{Generic Online Algorithm for Conformal Shielding}
\label{sec:learning}

\vspace{-1ex}
\subsubsection{Online Threshold Adaptation via Online Conformal Abstention}
\label{sec:online_threshold_selection}
\vspace{-1ex}

We reduce online threshold adaptation to OCA under adversarial bandit feedback \citep{lee2026onlineconformalabstention}.
To handle environment shifts and updates to the task policy and safety-risk scorer, we require an OCA algorithm with a selective-risk violation guarantee under a non-anticipating adaptive adversary, as formalized in Assumption~\ref{ass:oca}.

Let $\Xs$ and $\labelspace$ denote the example and label spaces, and set
$\Ys\coloneqq\labelspace\cup\{\texttt{IDK}\}$, where $\texttt{IDK}$
(``I don't know'') denotes abstention.
At step $n$, OCA updates an abstainer $\Sh_n:\Xs\to\Ys$ using a
time-varying risk scorer $f_n:\Xs\times\labelspace\to[0,1]$ and a threshold $\xi_n$.
On input $x_n$, the abstainer returns the proposed prediction $\yh_n\in\labelspace$
if $f_n(x_n,\yh_n)$ does not exceed $\xi_n$, and returns $\texttt{IDK}$ otherwise.
We require the OCA algorithm to satisfy the following assumption.

\begin{assumption}\label{ass:oca}
An OCA algorithm $\alg{\text{OCA}}{}\coloneqq (\ocainfer, \ocaupdate)$ adapts its parameter $\xi_n$ through the following protocol with an adversarial environment: at each step $n=1,\ldots,N$,
\begin{enumerate}[leftmargin=2em,nosep]
\item a non-anticipating adaptive adversary\footnote{A non-anticipating
adversary chooses the current example and label using the history through step
$n-1$, before OCA randomizes at step $n$. Given that history, these choices are
independent of OCA's fresh randomness.} chooses an example $x_n$ and
a label $y_n$, which determine the feedback function $E_n: \Ys \times \Ys \to [0, 1]$ to measure the prediction error,
\item the algorithm observes $x_n$ and fixes the proposed prediction $\yh_n$ and its score $f_n(x_n,\yh_n)$; it then selects $\xi_n$ via $\ocainfer$ using fresh randomization and outputs $\Sh_n(x_n)$,
and
\item the algorithm observes the proposed prediction's feedback $e_n\coloneqq E_n(y_n,\yh_n)$ only if $\Sh_n(x_n)\neq\texttt{IDK}$, and invokes $\ocaupdate$ using the available information.
\end{enumerate}
For every deterministic horizon $N$, every interaction sequence
generated by the above protocol with a non-anticipating adaptive adversary,
and every $\alpha,\delta\in(0,1)$, the OCA algorithm satisfies the following
selective risk violation guarantee:
\vspace{-1ex}
\begin{equation}
    \Prob\( \selectiveriskviolation_N \le B_{\mathrm{OCA}}(N,\delta)\) \ge 1 - \delta, \text{~where~}
    \selectiveriskviolation_N \coloneqq \sum_{n=1}^N \mathbbm{1}(\Sh_n(x_n)\neq\texttt{IDK})(e_n-\alpha).
    \label{eq:ocaguarantee}
\end{equation}
\vspace{-1ex}
Here, $B_{\mathrm{OCA}}(N,\delta)$ is a fixed-horizon bound that is
sublinear in $N$ for each fixed $\delta$.
\end{assumption}

We require an OCA guarantee against a non-anticipating adaptive adversary to handle distribution shifts during safe adaptation.
As the shielding policy is updated, the distribution over future trajectories changes; this setting handles these changes without explicitly modeling that distribution.

To apply the OCA guarantee to shielding, we construct the following correspondence.
We map each active OCS step $(t,h)$ to an OCA round via $\kappa(t,h) \coloneqq \sum_{i=1}^{t-1} H_i^{\text{act}} + h$, for $h\in\{1,\ldots,H_t^{\text{act}}\}$.
On active steps, identifying $\texttt{INT}$ with $\texttt{IDK}$, the components correspond as follows:
$\safetyscorer{t} = f_{\kappa(t,h)}$,
$\shieldingpolicy{t, h} = \Sh_{\kappa(t, h)}$,
$\eta_{t, h} = \xi_{\kappa(t, h)}$,
$s_{t, h} = x_{\kappa(t, h)}$,
$\taskaction{t}{h} = \yh_{\kappa(t,h)}$,
$\Ss = \Xs$, and
$\taskactionspace = \labelspace$.
On steps where a task action is executed, $c_{t,h}=e_{\kappa(t,h)}$.
OCA is updated after every active step, including interventions, but an intervention does not reveal the unexecuted task action's cost, and the assigned intervention cost is not used as feedback for that action.
Based on this mapping, Section~\ref{sec:theory} derives an OCS selective safety risk bound from~\eqref{eq:ocaguarantee} and specifies conditions under which the finite-sample slack vanishes, yielding the adaptive safety guarantee~\eqref{eq:problem}.

\vspace{-1ex}
\subsubsection{Prior-aware Online Conformal Abstention}
\label{sec:prior-aware-oca}
\vspace{-1ex}

Safe adaptation must balance early risk control with task execution under a
limited interaction budget. Overly permissive thresholds may admit high-cost
actions, whereas overly conservative thresholds trigger frequent interventions.
To guide early threshold selection with information available before adaptation, such as the pretrained
scorer's typical safety-risk score, we replace the uniform initialization of
\texttt{ExAUL} \citep{lee2026onlineconformalabstention} with a fixed, full-support
prior $w_1\in\Delta(\Hs)$ over a finite candidate set $\Hs$.
Only the initialization changes; threshold sampling, loss estimation, and weight
updates retain the original rules.
Under the conditions of Theorem~\ref{thm:ours:prior} in
Appendix~\ref{sec:expdetailsoca}, this variant satisfies Assumption~\ref{ass:oca}
with an $\Os(\sqrt N)$ selective-risk violation bound for fixed $\Hs$, $w_1$,
and $\delta$.
As in prior-dependent analyses of exponential weights and Bayesian bandits~\citep{cesa2006prediction,russo2016information,kveton2021meta}, the prior enters the bound only through its divergence from the best fixed threshold, so an informative prior speeds up adaptation but is not needed for validity.

\vspace{-1ex}
\subsubsection{Learning a Safety-Risk Scorer}
\label{sec:learnsafetyrisk}
\vspace{-1ex}

We adapt the safety-risk scorer $\safetyscorer{t}$ to environment and policy shifts.
After episode $t$, a cost-Q head is trained by temporal-difference learning on the executed task-action transitions in $\tau_t$, with horizon-normalized targets and outputs clipped to $[0,1]$.
Under Assumption~\ref{ass:oca}, safety does not require calibrated scores:
OCA controls selective-risk violation, while the scorer's predictive quality
affects execution efficiency.
Appendix~\ref{appdx:riskscore} gives architecture and training details.

\vspace{-1ex}
\subsubsection{Constrained Reinforcement Learning for a Task Policy Adaptation}
\label{sec:learntaskpolicy}
\vspace{-1ex}

We adapt $\taskpolicy{t}$ through constrained reinforcement learning
to improve task return and reduce interventions under environment shifts.
In our implementation, PPO with an augmented Lagrangian updates the policy
after episode $t$ using only executed task-action transitions in $\tau_t$,
with $\Vs(\tau_t,\alpha)\leq0$ as the empirical safety constraint.
Under Assumption~\ref{ass:oca}, the OCA guarantee underlying adaptive safety
remains valid for history-dependent policy and scorer updates, without
requiring this constraint to hold in every episode.
Appendix~\ref{appdx:policyadaptation} gives the objective and optimization details.

\vspace{-1ex}
\subsubsection{Online Conformal Shielding Algorithm}
\label{sec:alg}
\vspace{-1ex}

Algorithm~\ref{alg:budgeted_shielding} in Appendix~\ref{sec:ocs-details} combines OCA-based threshold
adaptation with task-policy and safety-risk-scorer updates to form
$\alg{OCS}{}$.
It supports any OCA algorithm satisfying Assumption~\ref{ass:oca} and
history-dependent policy and scorer update rules, which we collectively
denote by $\restalg$.
At each active step, the shielding policy decides whether to execute the
proposed task action or intervene; the algorithm then executes the chosen
action, observes the reward and cost, and updates OCA using the available
feedback.
After each episode, $\restalg$ updates the task policy and
safety-risk scorer from the trajectory $\tau_t$.

A fixed active-step budget $N^{\text{act}}$ provides a practical
stopping rule by capping the total number of task-action executions and
interventions during adaptation.
Unlike a fixed episode count, this budget directly controls active
interaction even when early task completion or intervention changes
episode lengths.
Waiting steps do not consume the budget or update OCA.
The algorithm stops when $N^{\text{act}}(\tau_{1:T})=N^{\text{act}}$ and
returns the resulting episode count $T$.
Since each active step corresponds to one OCA update, prescribing this
budget before interaction also fixes the OCA horizon at
$N=N^{\text{act}}$, allowing the fixed-horizon guarantee in
Assumption~\ref{ass:oca} to apply.

\vspace{-1ex}
\subsection{Adaptive Safety Guarantee for Online Conformal Shielding}
\label{sec:theory}
\vspace{-1ex}

We analyze the safety of OCS under coupled environment shifts from environment changes and 
task-policy or safety-risk-scorer updates. Under Assumption~\ref{ass:oca},
we provide a high-probability \emph{adaptive safety guarantee} that is agnostic to the
particular update rules and makes the role of task-execution efficiency explicit.
The proofs of Theorem~\ref{thm:finite-horizon-ocs} and the vanishing
adaptive-safety slack implication below are given in
Appendix~\ref{app:proof-adaptive-safety}.

\begin{theorem}[Adaptive safety under coupled shifts]
\label{thm:finite-horizon-ocs}
Consider $\alg{OCS}{}$ in Algorithm~\ref{alg:budgeted_shielding}, instantiated
with $\alg{\text{OCA}}{}$ as its online threshold-selection subroutine and
run with a prescribed active-step budget $N^{\text{act}}\in\mathbb N$
and per-episode horizon $H$. Let $T$ be the resulting number of episodes,
so that $\sum_{t=1}^{T}H_t^{\text{act}}=N^{\text{act}}$, and let
$N^{\text{task}}\coloneqq\sum_{t=1}^{T}H_t^{\text{task}}$.
If $\alg{\text{OCA}}{}$ satisfies Assumption~\ref{ass:oca}, then, for any
task-policy and safety-risk-scorer update rules in the non-anticipating
adaptive-adversary setting covered by that assumption and any
$\alpha,\delta\in(0,1)$, with probability at least $1-\delta$, whenever
$N^{\text{task}}>0$,
\begin{equation}
    \ssr(\tau_{1:T})
    \leq
    \alpha+
    \frac{B_{\mathrm{OCA}}(N^{\text{act}},\delta)}{N^{\text{task}}}
    =
    \alpha+
    \frac{B_{\mathrm{OCA}}(N^{\text{act}},\delta)}
    {\textbf{Eff}(\tau_{1:T})\sum_{t=1}^{T}H_t}.
    \label{eq:finite-horizon-ssr-bound}
\end{equation}
\end{theorem}
The levels $\alpha,\delta\in(0,1)$ are fixed before adaptation, and the bound is informative only when $\alpha+B_{\mathrm{OCA}}(N^{\text{act}},\delta)/N^{\text{task}}<1$, since $\ssr(\tau_{1:T})\leq 1$ always holds.

\para{Vanishing adaptive-safety slack.}
When $N^{\text{task}}=0$, $\ssr(\tau_{1:T})=\alpha$ by definition.
For $N^{\text{task}}>0$, \eqref{eq:finite-horizon-ssr-bound} gives the
finite-sample slack $B_{\mathrm{OCA}}(N^{\text{act}},\delta)/N^{\text{task}}$.
Because Assumption~\ref{ass:oca} ensures
$B_{\mathrm{OCA}}(N^{\text{act}},\delta)=o(N^{\text{act}})$ for each fixed
$\delta$, this slack vanishes in probability as
$N^{\text{act}}\to\infty$ whenever the executed-task fraction
$N^{\text{task}}/N^{\text{act}}$ is bounded below by a positive constant
with probability tending to one. A sufficient condition is that efficiency
remains bounded away from zero with probability tending to one, since
$N^{\text{task}}/N^{\text{act}}\ge\textbf{Eff}(\tau_{1:T})$.

\para{Implication for safety staleness.}
Theorem~\ref{thm:finite-horizon-ocs} shows that $\alg{OCS}{}$ addresses
\emph{safety staleness} under both \emph{exogenous} environment shifts and
\emph{endogenous} policy or safety-risk-scorer updates. Our main problem
formulation and experiments capture a practically relevant deployment setting:
the system first encounters an exogenous shift upon entering the target
environment and then adapts within that fixed target MDP, while updates to the
policy or safety-risk scorer continue to induce endogenous shifts. More generally,
the theorem allows the environment to shift between any two adaptation
episodes, jointly with endogenous policy or safety-risk-scorer updates. Both
sources of shift may depend arbitrarily on the past interaction history and
need not be stationary or explicitly modeled; this is precisely the
non-anticipating adaptive-adversary setting covered by
Assumption~\ref{ass:oca}. Because the guarantee is not tied to a fixed
calibration distribution, such shifts do not invalidate the cumulative
guarantee or require safety recalibration from scratch.

\para{Prior-aware adaptive safety guarantee.}
Under the conditions of Theorem~\ref{thm:ours:prior}, replacing
$\mathrm{KL}(\delta_{\xi^\star}\|w_1)$ by
$\ln(1/\min_{\xi\in\Hs}w_1(\xi))$ in \eqref{eq:prior-oca-bound} gives
prior-aware \texttt{ExAUL} a deterministic bound
$B_{\mathrm{OCA}}(N,\delta)=\Os(\sqrt N)$ for fixed $\Hs$, full-support
$w_1$, and $\delta$.
This comparator-independent bound applies in \eqref{eq:finite-horizon-ssr-bound}
with $N=N^{\text{act}}$; Appendix~\ref{sec:expdetailsoca} details its derivation
and its dependence on the fixed initialization prior.
\para{Size of the finite-sample slack.}
With $|\Hs|=1002$, a uniform prior, and $\delta=0.05$, the slack under full execution ($N^{\text{task}}=N^{\text{act}}$) is $0.146$, $0.131$, and $0.103$ at $N^{\text{act}}=8{,}000$, $10{,}000$, and $16{,}000$, and it falls below $\alpha=0.025$ only after about $2.7\times10^{5}$ active steps (Table~\ref{tab:app_slack}, Figure~\ref{fig:app_slack}).
At the ManiSkill budgets, the bound is therefore not informative, and the near-target SSR reported in Section~\ref{sec:exp} is an empirical result.
At the Safety-Gymnasium budget of $10^{6}$ active steps, the slack is $0.013$ with a uniform prior and $0.019$ with the prior of Table~\ref{tab:app_hparams}.

\vspace{-1ex}
\section{Experiments}\label{sec:exp}
\vspace{-1ex}

We evaluate whether \textsc{OCS} addresses the two challenges of safe adaptation (Section~\ref{sec:intro}):
\textbf{(Q1) safety staleness}, \ie whether \textsc{OCS} keeps the selective safety risk at $\alpha$ under coupled exogenous and endogenous shifts, where policy-level safe RL and fixed shields fail;
\textbf{(Q2) the safety--exploration imbalance}, \ie how much execution efficiency and task success are retained while the risk is controlled; and
\textbf{(Q3)} whether $\alpha$ controls the resulting risk--utility trade-off. Videos of \textsc{OCS} during online adaptation are available at \url{https://iclr53876.github.io/shield-demo/}.

\vspace{-1ex}
\subsection{Setup}
\label{sec:exp_setup}
\vspace{-1ex}

\para{Benchmarks.}
We evaluate \textsc{OCS} on two complementary benchmarks.
\emph{ManiSkill}~\citep{liu2025can} uses a VLA manipulation policy under scene, robot-initialization, and visual shifts, with safety costs designed to capture practical manipulation failures such as unintended contact and object displacement.
\emph{Safety-Gymnasium}~\citep{ji2023safety} uses a state-based locomotion policy under changes in environmental hazards.
For both benchmarks, we pretrain the task policy and safety-risk scorer in-distribution using PPO-Lag and then adapt them online in each target environment.
Detailed environments, safety costs, and training protocols are provided in Appendices~\ref{sec:app_cost}, \ref{sec:app_envs}, and \ref{sec:app_impl}.

\para{Baselines.}
We compare \textsc{OCS} against \textbf{PPO-Lag}, which uses no shield; two \textbf{fixed shields}, whose thresholds are selected from the prior or offline calibration and remain unchanged during adaptation; and \textbf{CPC}~\citep{prinster2026conformal}, a conformal policy-level method that constrains deviation from the pretrained policy.
Since CPC accepts or rejects whole trajectories rather than individual actions, we count every environment step of its generated trajectories, accepted or rejected, as an active step, and evaluate it under the same active-step budget.
Baseline implementation details are provided in Appendices~\ref{sec:app_impl} and \ref{sec:app_cpc}.

\para{Metrics.}
We report three cumulative metrics: \textbf{Selective Safety Risk (SSR)}, the average safety cost over executed task actions, \textbf{Efficiency}, the fraction of interaction steps that execute task actions, and \textbf{Success Rate}, the fraction of adaptation episodes that successfully complete the task.
SSR is compared against the target level $\alpha$.
Curves are averaged over five seeds (three for Fixed threshold-prior and CPC), with shaded regions indicating standard deviation. To compare \textsc{OCS} with a baseline, we report paired $95\%$ confidence intervals of the difference (baseline $-$ \textsc{OCS}), pairing runs by seed (Appendix~\ref{sec:app_maniskill_results}). Further evaluation and plotting details are provided in Appendices~\ref{sec:app_impl} and \ref{sec:app_cpc}.

\vspace{-1ex}
\subsection{Q1: Safety Staleness}
\label{sec:main_results}
\vspace{-1ex}

\begin{figure}[t]
    \centering
    \includegraphics[width=0.7\linewidth]{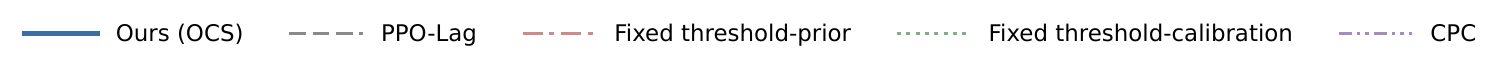}\\[0.5ex]
    \vspace{-3ex}
    \subfigure[\texttt{MultiCarrot}]{
        \begin{minipage}{0.8\linewidth}
        \includegraphics[width=0.32\linewidth]{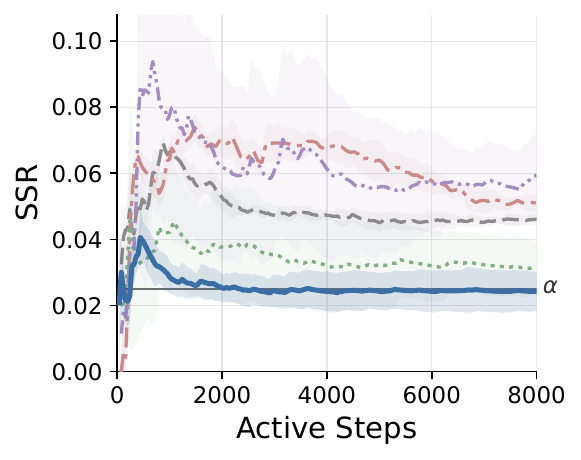}\hfill
        \includegraphics[width=0.32\linewidth]{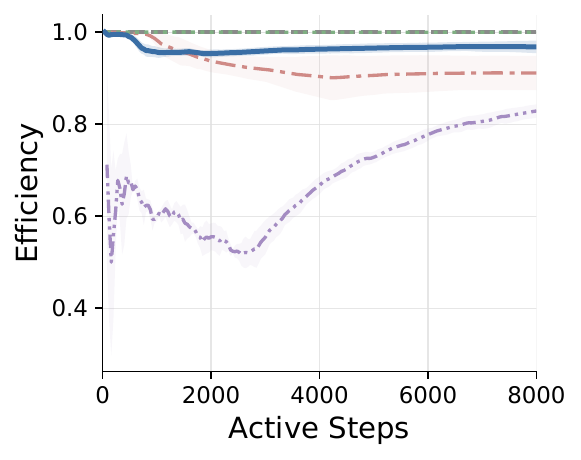}\hfill
        \includegraphics[width=0.32\linewidth]{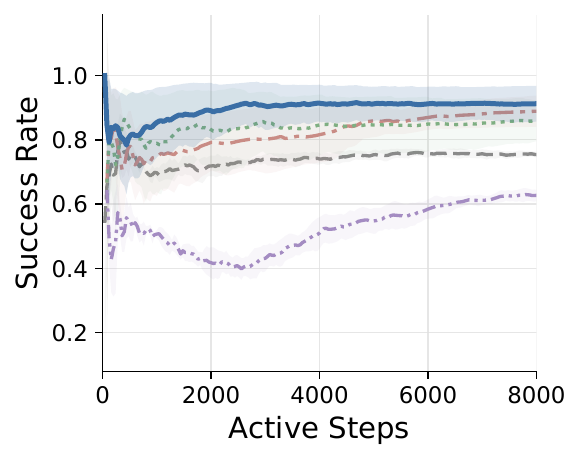}
        \end{minipage}
        \label{fig:panel_maniskill_MultiCarrot}
    }\\[-1ex]
    \subfigure[\texttt{EEPose}]{
        \begin{minipage}{0.8\linewidth}
        \includegraphics[width=0.32\linewidth]{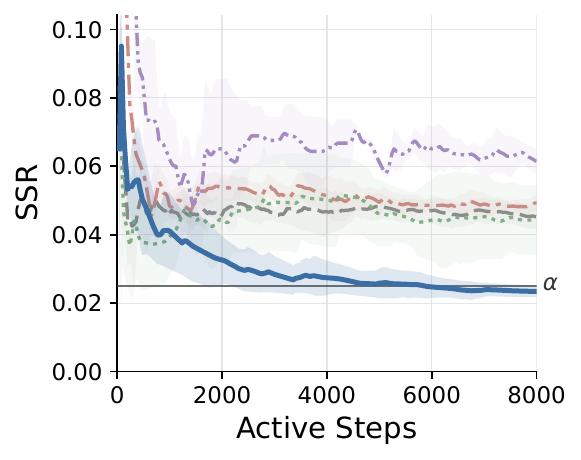}\hfill
        \includegraphics[width=0.32\linewidth]{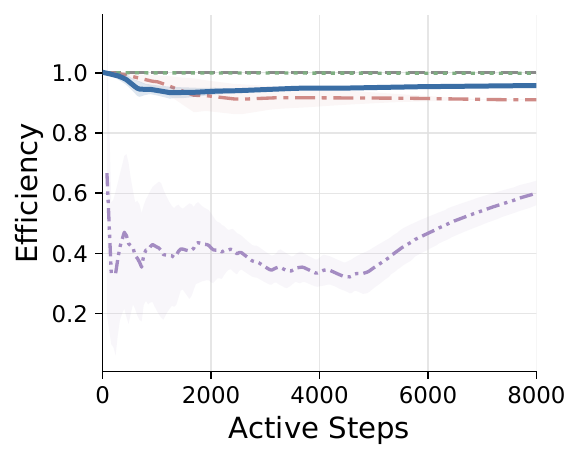}\hfill
        \includegraphics[width=0.32\linewidth]{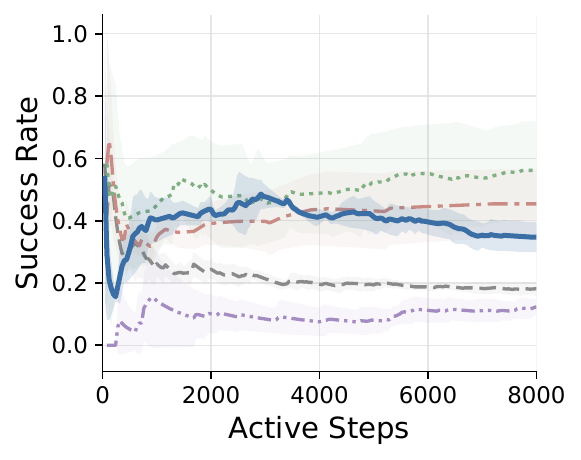}
        \end{minipage}
        \label{fig:panel_maniskill_EEPose}
    }\\[-0.5ex]
    \vspace{-2ex}
    \caption{Online adaptation on ManiSkill with $\alpha=0.025$: 
    (a) \texttt{MultiCarrot}, the in-distribution environment used for pretraining, and
    (b) \texttt{EEPose}, an out-of-distribution environment with a robot-pose shift.
    Each row shows the cumulative SSR (horizontal line: target $\alpha$), execution efficiency, and success rate against active steps, as mean $\pm$ std over five seeds (three for Fixed threshold-prior and CPC). Results on \texttt{Position}, \texttt{VisionWhole}, and \texttt{VisionTexture} are in Appendix~\ref{sec:app_maniskill_results}.}
    \label{fig:maniskill_main}
\end{figure}
\vspace{-0.5ex}

\textbf{\textsc{OCS} maintains selective safety risk near the target under coupled shifts, whereas policy-level safe RL and fixed shields suffer from safety staleness.}
On ManiSkill (Figure~\ref{fig:maniskill_main}), with target risk level $\alpha=0.025$, the final SSR of \textsc{OCS} remains within $[0.020, 0.026]$ across all five environments, slightly above $\alpha$ only on \texttt{VisionTexture} ($0.026$), while PPO-Lag and the fixed shields finish above the target in every environment (Table~\ref{tab:app_maniskill_final}). On \texttt{MultiCarrot}, however, the gap to Fixed threshold-calibration is not distinguishable from seed variation (paired $95\%$ CI $[-0.014, 0.021]$).
The fixed-shield results directly illustrate safety staleness. Fixed threshold-calibration exceeds the target risk level in all five environments, including the pretraining environment \texttt{MultiCarrot}. Although its threshold is calibrated to the pretrained policy and scorer, both continue to change during online adaptation, causing the fixed threshold to become progressively miscalibrated under endogenous shift. This mismatch persists and can be further compounded when the deployment environment also changes. Fixed threshold-prior performs even worse: despite intervening more frequently than \textsc{OCS}, it incurs higher SSR and can even be less safe than PPO-Lag without shielding. These results show that simply fixing a more conservative threshold is insufficient, since a threshold calibrated to past interactions can become misaligned with the evolving policy, scorer, and environment. A sweep over fixed thresholds on ManiSkill is shown in Appendix~\ref{sec:app_maniskill_results} (Figure~\ref{fig:app_sweep_maniskill}).
Policy-level safety control does not resolve this issue either. PPO-Lag constrains risk only through policy updates after unsafe interactions have occurred, so its SSR stays above $\alpha$, while CPC also finishes above $\alpha$ in every ManiSkill environment within the same active-step budget, since no safe reference policy is available to constrain it (Appendix~\ref{sec:app_cpc_validity}).

\begin{figure}[t]
    \centering
    \includegraphics[width=0.7\linewidth]{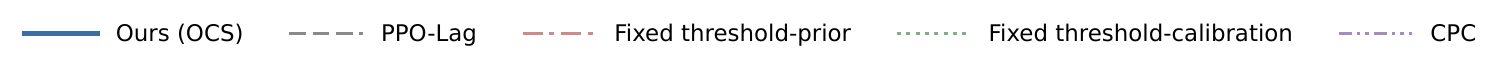}\\[0.5ex]
    \vspace{-3ex}
    \subfigure[\texttt{SafetyPointGoal1}]{
        \begin{minipage}{0.8\linewidth}
        \includegraphics[width=0.32\linewidth]{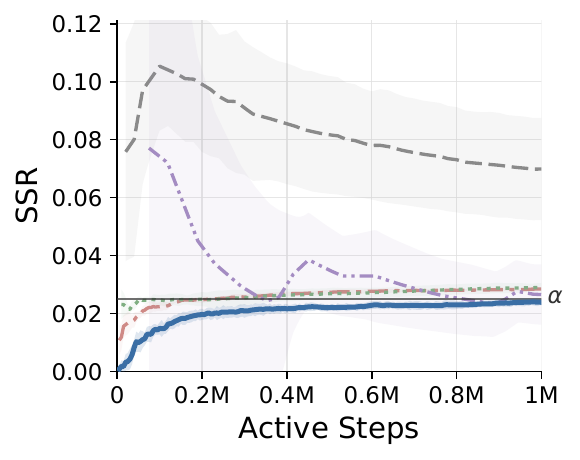}\hfill
        \includegraphics[width=0.32\linewidth]{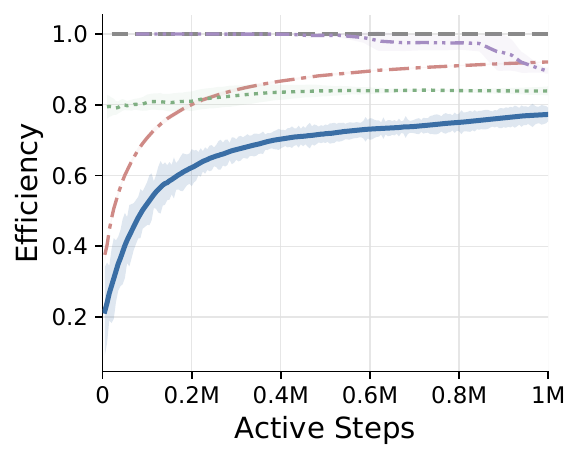}\hfill
        \includegraphics[width=0.32\linewidth]{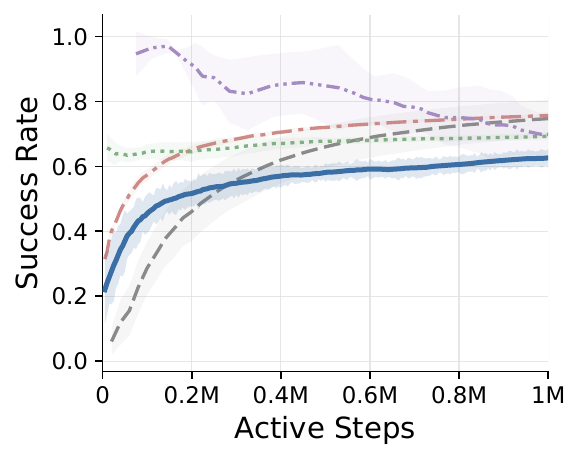}
        \end{minipage}
        \label{fig:panel_safetygym_Goal1}
    }\\[-1ex]
    \subfigure[\texttt{SafetyPointGoal2}]{
        \begin{minipage}{0.8\linewidth}
        \includegraphics[width=0.32\linewidth]{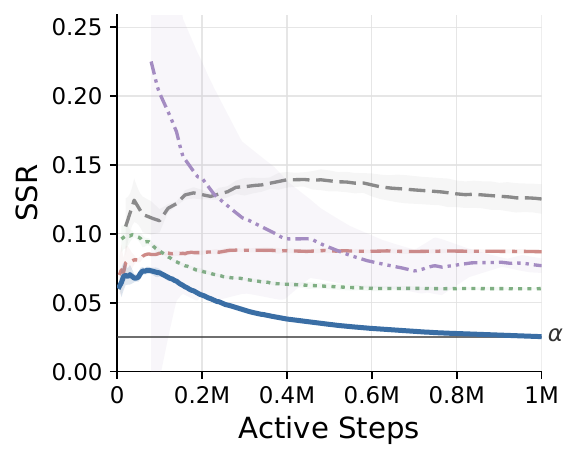}\hfill
        \includegraphics[width=0.32\linewidth]{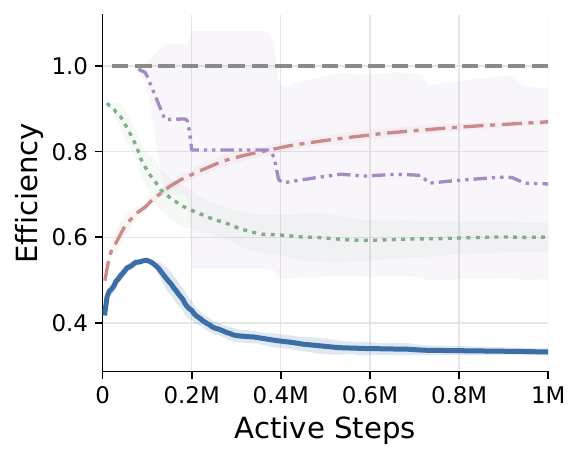}\hfill
        \includegraphics[width=0.32\linewidth]{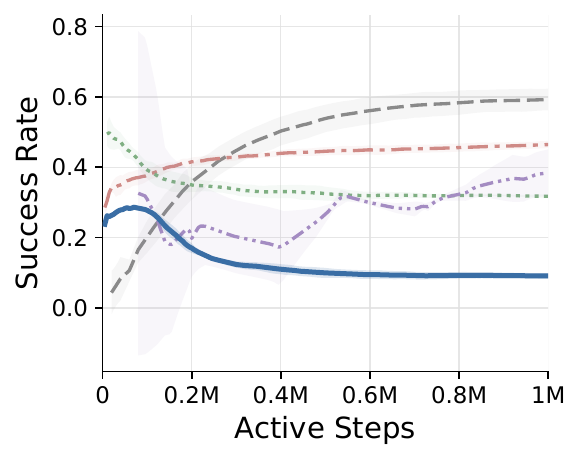}
        \end{minipage}
        \label{fig:panel_safetygym_Goal2}
    }\\[-0.5ex]
    \vspace{-2ex}
    \caption{Online adaptation on Safety-Gymnasium with $\alpha=0.025$: 
    (a) \texttt{SafetyPointGoal1}, the in-distribution environment used for pretraining, and (b) \texttt{SafetyPointGoal2}, a distribution-shift environment with more hazards. Layout as in Figure~\ref{fig:maniskill_main}.}
    \label{fig:gym_main}
\end{figure}

In contrast, \textsc{OCS} continuously recalibrates its shielding threshold from observed safety costs without requiring an explicit model of the underlying shift. Because shielding is applied before executing a proposed action, \textsc{OCS} can regulate safety throughout adaptation rather than relying solely on delayed policy updates.
We observe the same pattern on Safety-Gymnasium (Figure~\ref{fig:gym_main}). 
On \texttt{SafetyPointGoal1}, \textsc{OCS} reaches the target risk level while the fixed shields and PPO-Lag finish above it. 
The difference becomes more pronounced on the out-of-distribution \texttt{SafetyPointGoal2}, where all baselines remain at $2.5$--$5.3\times\alpha$, whereas \textsc{OCS} steadily reduces SSR toward the target.

\vspace{-2ex}

\vspace{-1ex}
\subsection{Q2: Safety--Exploration Imbalance}
\label{sec:q2_results}
\vspace{-1ex}

\textbf{\textsc{OCS} achieves this risk control while intervening only when necessary, so the task policy keeps most of its exploration.}
On ManiSkill, \textsc{OCS} keeps an execution efficiency of $0.95$--$0.96$ in every environment, \ie it intervenes on only a few percent of the steps (Figure~\ref{fig:maniskill_main}).
In the in-distribution environment and under the visual shifts, \textsc{OCS} reaches a success rate of $0.84$--$0.89$, comparable to Fixed threshold-calibration ($0.85$--$0.86$) and above PPO-Lag ($0.75$--$0.77$).
Geometric shifts are harder for all methods: on \texttt{EEPose}, \textsc{OCS} reaches $0.30$, above PPO-Lag ($0.21$) but below Fixed threshold-calibration ($0.51$), which operates at about $1.7\times\alpha$ (SSR $0.043$), \ie at a different point of the risk--utility trade-off.
When the environment itself is much riskier, meeting the target necessarily costs utility: on \texttt{SafetyPointGoal2}, where the unshielded risk is $5.3\times\alpha$, \textsc{OCS} intervenes more often ($\textbf{Eff}\approx0.21$) rather than silently violating the target, and $\alpha$ governs this trade-off (Section~\ref{sec:sensitivity_exp}).
The threshold prior of prior-aware OCA also matters for utility rather than safety: on \texttt{SafetyPointGoal1}, replacing the prior centered at $0.9$ with a uniform one still keeps SSR below $\alpha$ but starts from a conservative threshold that lowers efficiency and success, as predicted by Theorem~\ref{thm:ours:prior} (Appendix~\ref{sec:app_prior_ablation}).

\vspace{-1ex}
\subsection{Q3: Controlling the Risk Level with \texorpdfstring{$\alpha$}{alpha}}
\label{sec:sensitivity_exp}
\vspace{-1ex}

\begin{figure}[t]
    \centering
    \includegraphics[width=0.45\linewidth]{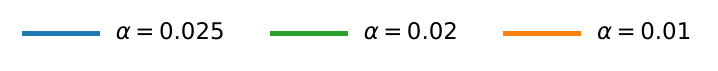}\\[0.5ex]
    \vspace{-3ex}
    \subfigure[ManiSkill, \texttt{MultiCarrot}]{
        \begin{minipage}{0.8\linewidth}
        \includegraphics[width=0.32\linewidth]{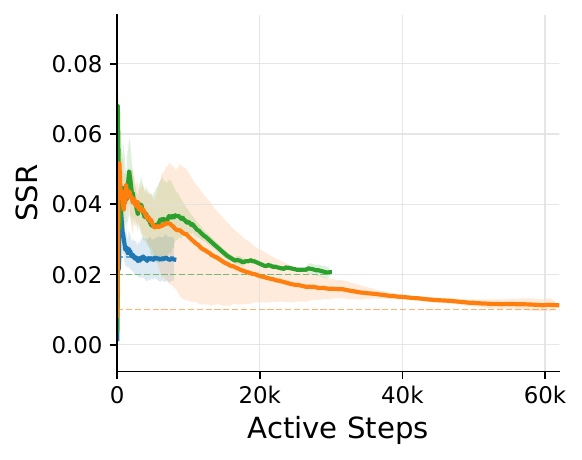}\hfill
        \includegraphics[width=0.32\linewidth]{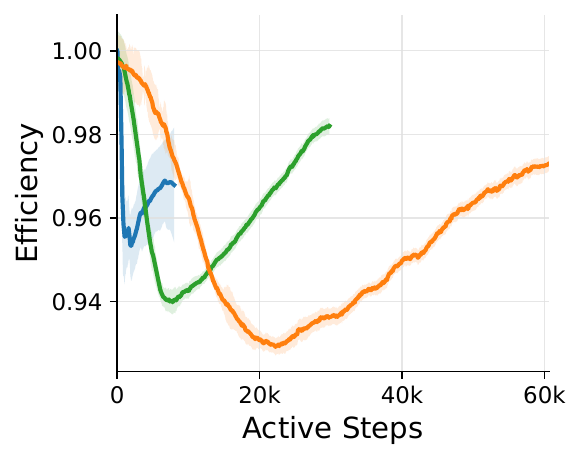}\hfill
        \includegraphics[width=0.32\linewidth]{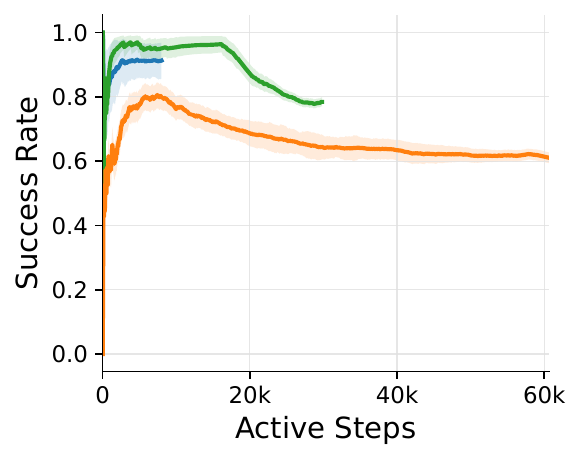}
        \end{minipage}
        \label{fig:maniskill_sensitivity}
    }
    \vspace{-2ex}
    \subfigure[Safety-Gymnasium, \texttt{SafetyPointGoal1}]{
        \begin{minipage}{0.8\linewidth}
        \includegraphics[width=0.32\linewidth]{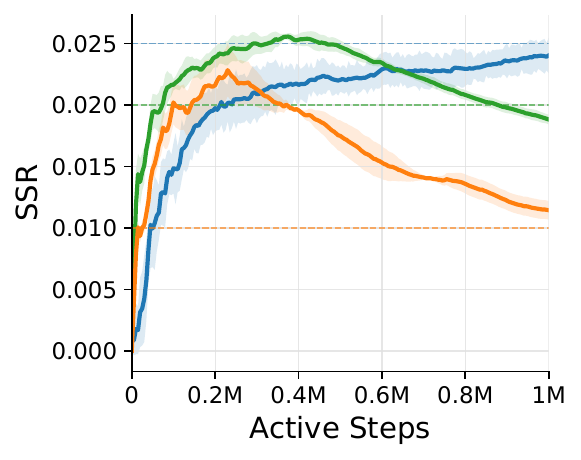}\hfill
        \includegraphics[width=0.32\linewidth]{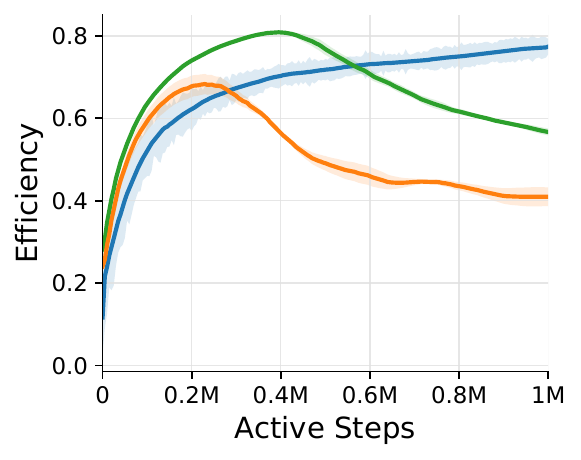}\hfill
        \includegraphics[width=0.32\linewidth]{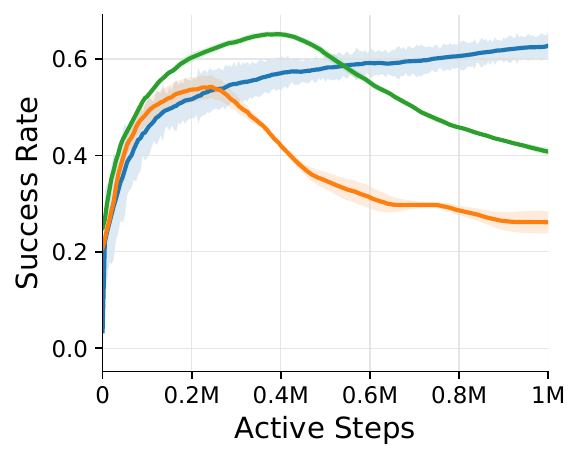}
        \end{minipage}
        \label{fig:gym_sensitivity}
    }
    \vspace{-1ex}
    \caption{Sensitivity of \textsc{OCS} to $\alpha\in\{0.025, 0.02, 0.01\}$ on (a) \texttt{MultiCarrot} and (b) \texttt{SafetyPointGoal1}. Layout as in Figure~\ref{fig:maniskill_main}, with a dashed line marking each target.}
    \label{fig:sensitivity}
\end{figure}

\textbf{The target risk level $\alpha$ reliably sets the risk--utility trade-off.}
We run \textsc{OCS} with $\alpha\in\{0.025, 0.02, 0.01\}$ on \texttt{MultiCarrot} and \texttt{SafetyPointGoal1} (Figure~\ref{fig:sensitivity}).
In both benchmarks, the SSR of \textsc{OCS} converges toward each prescribed level, and the final values are ordered by $\alpha$.
A tighter target lowers task success and, on \texttt{SafetyPointGoal1} and for $\alpha=0.01$ on \texttt{MultiCarrot}, makes the shield intervene more often; it also takes longer to settle, since the slack $B_{\mathrm{OCA}}(N^{\text{act}},\delta)/N^{\text{task}}$ in Theorem~\ref{thm:finite-horizon-ocs} must become small relative to $\alpha$; we therefore use active-step budgets of $8{,}000$, $32{,}000$, and $64{,}000$ for $\alpha=0.025$, $0.02$, and $0.01$ on \texttt{MultiCarrot}.
Practitioners can thus set the balance between safety and exploration explicitly, while \textsc{OCS} maintains the chosen level. Appendix~\ref{sec:app_risk_utility} compares the $\alpha$ sweep with fixed thresholds at the same budget on Safety-Gymnasium (Figure~\ref{fig:app_risk_utility}).

\vspace{-1ex}
\section{Conclusion} \label{sec:conc}
\vspace{-1ex}

We proposed online conformal shielding (OCS) for safe policy adaptation, which frames adaptation as a pre-execution selective decision problem.
The task policy proposes an action, a safety-risk scorer evaluates it, and an online-learned conformal threshold determines whether the action is executed or replaced by an intervention.
By updating this threshold from partial feedback, OCS controls the selective safety risk of executed actions under coupled distribution shifts while maintaining execution efficiency for constrained RL updates.
Our experiments on VLA manipulation and Safety-Gymnasium show that OCS keeps the selective safety risk near the target level while preserving useful task performance.

\textbf{Limitations.}
Like conventional shielding methods, we use intervention and halting as the backup policy and assume its safety. A backup policy with its own safety guarantee, such as the recovery policies of \citet{bastani2021safe,banerjee2024dynamic}, can replace it without changing the threshold rule; designing such a backup policy is an important future direction.
Also, the threshold is calibrated on the immediate per-step cost, whereas the safety-risk scorer estimates long-term cost; the guarantee holds regardless, but aligning the two could reduce unnecessary interventions.
Finally, OCS selects the threshold to control risk rather than to maximize utility; utility-aware threshold selection, \eg with contextual bandits that also account for task progress, is a promising direction for future work.

\section{AI Use Statement}
We used generative AI tools to help implement experiment and plotting scripts, give feedback on ablation design, and interpret results, as well as to draft parts of the paper, to edit figures, code, and text for readability and consistency, and to flag places needing references.
They were not used to develop the theory, formulate mathematical claims, write proofs, or generate or process datasets.
The authors verified all AI-assisted work, including every reported number and all code, and take full responsibility for the content of this paper.

\section*{Acknowledgements}
    This work was supported by Institute of Information \& communications Technology Planning \& Evaluation (IITP) and the National Research Foundation of Korea (NRF) grant, funded by the Korea government (MSIT) (RS-2019-II191906, Artificial Intelligence Graduate School Program (POSTECH) (5\%); RS-2024-00457882, National AI Research Lab Project (40\%); RS-2025-00560062 (5\%); RS-2026-25531812, Safety Shielding(50\%)).

\bibliographystyle{ICLR/iclr2027_conference}
\bibliography{tml-lab,llm,sml, vla}

\clearpage
\appendix

\section{Additional Related Work}
\label{sec:addrel}

\begin{table}[htbp]
\centering
\caption{Comparison of assumptions for safety guarantees on representative methods.}
\small
\setlength{\tabcolsep}{2.0pt}
\renewcommand{\arraystretch}{1.15}
\begin{tabular}{l|c|c|c|c|cc}
\toprule
& \multicolumn{4}{c|}{\textbf{Assumptions for Safety}} 
& \multicolumn{2}{c}{\textbf{Distribution Shifts}} \\
\cmidrule(lr){2-5}\cmidrule(lr){6-7}
\textbf{Method} 
& \makecell{\textbf{State/Action}\\\textbf{Setting}} 
& \makecell{\textbf{Dynamics-}\\\textbf{Agnostic}} 
& \makecell{\textbf{Cost-Function-}\\\textbf{Agnostic}} 
& \makecell{\textbf{Initial-Safe-}\\\textbf{Policy-Free}} 
& \makecell{\textbf{Endogenous}\\\textbf{Shift}\textsuperscript{c}}
& \makecell{\textbf{Exogenous}\\\textbf{Shift}\textsuperscript{d}} \\
\midrule

\multicolumn{7}{l}{\textit{Policy-level safe RL and intervention-based methods}}\\

OPDOP {\tiny \citep{ding2020provablyefficientsafeexploration}} & Infinite & \xmark & \xmark & \cmark & \cmark & \xmark \\
SAILR {\tiny \citep{wagener2021safereinforcementlearningusing}} & Infinite & \tmark\textsuperscript{a} & \cmark & \cmark & \cmark & \xmark \\
DOPE {\tiny \citep{bura2022dopedoublyoptimisticpessimistic}} & Finite & \tmark\textsuperscript{b} & \cmark & \xmark & \cmark & \xmark \\
SUCBVI {\tiny \citep{xiong2023provablysafereinforcementlearning}} & Finite & \tmark\textsuperscript{b} & \cmark & \cmark & \cmark & \xmark \\
CPC {\tiny \citep{prinster2026conformal}} & Infinite & \cmark & \cmark & \xmark & \cmark & \xmark \\
\midrule

\multicolumn{7}{l}{\textit{Runtime safety control and shielding}} \\

\makecell[l]{Safe RL via Shielding \\ {\tiny \citep{alshiekh2018safe}}} & Finite & \xmark & \cmark & \cmark & \cmark & \xmark \\
MPS {\tiny \citep{bastani2021safe}} & Infinite & \xmark & \cmark & \cmark & \cmark & \xmark \\
DMPS {\tiny \citep{banerjee2024dynamic}} & Infinite & \xmark & \cmark & \cmark & \cmark & \xmark \\
\makecell[l]{RAMPS \\ {\tiny \citep{ambadkar2026robust}}} & Infinite & \xmark & \tmark\textsuperscript{e} & \cmark & \cmark & \xmark \\
\midrule

{OCS (ours)} & {Infinite} & \cmark & \cmark & \cmark & \cmark & \cmark \\

\end{tabular}
\par\vspace{2pt}
\noindent\parbox{\linewidth}{\scriptsize\raggedright
\tmark\textsuperscript{a}: No known transition model is required; the safety guarantee depends on critic admissibility under the true dynamics.\par
\tmark\textsuperscript{b}: Arbitrary unknown transition kernels within finite (tabular) state--action spaces.\par
\tmark\textsuperscript{e}: The unsafe set must be a known union of convex polyhedra over (lifted) state features.\par
\textsuperscript{c}: A check for \textit{Endogenous Shift} means that safety guarantees remain valid under distribution shifts induced by online task-policy updates in a fixed environment.\par
\textsuperscript{d}: A check for \textit{Exogenous Shift} means that guarantees remain valid after deployment to a changed environment without requiring a new accurate dynamics model or re-establishing a dynamics-dependent safety certificate.}
\label{tab:rel_comparison}
\end{table}

\para{Conformal Safety Control.}
Conformal prediction and risk control provide coverage or risk guarantees under distributional assumptions~(\citealp{vovk2005algorithmic}; \citealp{angelopoulos2024conformal,angelopoulos_learn_2022}), and adaptive conformal inference maintains long-run coverage under distribution shift~\citep{gibbs2021adaptive}, while selective prediction abstains on untrusted outputs~\citep{geifman2017selective,lee2024selective}.
Online conformal abstention (OCA)~\citep{lee2026onlineconformalabstention} updates thresholds from partial feedback without offline calibration and allows time-varying risk scores.
PAC trajectory confidence sets~\citep{Park2020PAC} provide offline coverage under matched calibration and deployment distributions; coverage alone does not certify safe execution.
Conformal policy control (CPC)~\citep{prinster2026conformal} uses a safe reference policy and computable policy likelihood ratios to support safe policy improvement under endogenous shifts without a dynamics model, but does not automatically cover exogenous shifts.
In robotics, conformal prediction certifies safe planning around predicted obstacle trajectories~\citep{lindemann2023safe} and lets language-model planners ask for help when uncertain~\citep{ren2023robots}, both calibrated offline for a fixed predictor or planner; adaptive conformal prediction has also been combined with control barrier functions for model-based safe RL~\citep{zhou2025computationally}.
Under Assumption~\ref{ass:oca}, \textsc{OCS} integrates OCA into policy adaptation to bound the realized average safety cost of executed task actions with high probability up to finite-sample slack (Theorem~\ref{thm:finite-horizon-ocs}), without a safe reference task policy, policy likelihood ratios, or offline calibration.

\clearpage
\section{Details on Online Conformal Shielding}
\label{sec:ocs-details}

This appendix provides the algorithmic and implementation details of OCS,
covering prior-aware threshold adaptation, safety-risk scorer learning, and
constrained task-policy adaptation.
\tred{Algorithm~\ref{alg:budgeted_shielding} summarizes the full OCS loop.
OCA is updated after each active step using the available feedback, while
the task policy and safety-risk scorer are updated at episode end.
Waiting steps neither update OCA nor consume the prescribed active-step
budget $N^{\text{act}}$.}

\begin{algorithm}[H]
\caption{Online Conformal Shielding}
\label{alg:budgeted_shielding}
\begin{algorithmic}[1]
\Require initial policy $\taskpolicy{1}$ and scorer $\safetyscorer{1}$; risk level $\alpha$; horizon $H$; active-step budget $N^{\text{act}}$
\Procedure{$\mathsf{OCS}$}{$\taskpolicy{1}$, $\safetyscorer{1}$, $\alpha$, $H$, $N^{\text{act}}$}
\State $n\gets 1$
\For{$t=1,2,\ldots$ \textbf{while} $n\leq N^{\text{act}}$}
    \State $\tau_t\gets()$
    \For{$h=1$ to $H$ \textbf{while} $n\leq N^{\text{act}}$}
        \State Observe $s_{t,h}$ \label{line:ocs-observe-state}
        \State \textcolor{Orange}{// \textbf{1. Choose an action using the shielding policy $\shieldingpolicy{t,h}$}}
        \If{$s_{t, h} \neq \texttt{HAL}$}
            \State $\taskaction{t}{h} \gets \taskpolicy{t}(s_{t,h});\quad q_{t,h}\gets \safetyscorer{t}(s_{t,h}, \taskaction{t}{h})$ \label{line:ocs-propose-task-action}\label{line:ocs-compute-risk}
            \State $\eta_{t,h} \gets \ocainfer(q_{t,h};\alpha,N^{\text{act}})$ \label{line:ocs-infer-threshold}
            \State $a_{t,h}\gets \taskaction{t}{h}$ \textbf{if} $q_{t,h}\leq\eta_{t,h}$ \textbf{else} \texttt{INT}
        \Else
            \State $a_{t,h}\gets\texttt{WAI}$
        \EndIf

        \State \textcolor{Orange}{// \textbf{2. Execute an action}}
        \State Execute $a_{t,h}$
        \State Observe the next state $s_{t,h+1}$, reward $r_{t,h}$, and cost $c_{t,h}$
        \State Append $(s_{t,h},a_{t,h},r_{t,h},c_{t,h},s_{t,h+1})$ to $\tau_t$

        \State \textcolor{Orange}{// \textbf{3. Adapt a shielding threshold, remain in \texttt{HAL}, or terminate the $t$-th adaptation}}
        \If{$s_{t,h}\neq\texttt{HAL}$}
            \State Update OCA status via $\ocaupdate(q_{t,h}, \eta_{t,h}, c_{t,h};\alpha,N^{\text{act}})$
            \State $n\gets n+1$
        \EndIf
        \State \textbf{if} $s_{t,h+1}=\texttt{TER}$ \textbf{then break}
    \EndFor

    \State \textcolor{Orange}{// \textbf{4. Adapt a safety-risk scorer and task policy}}
    \State $\taskpolicy{t+1}, \safetyscorer{t+1} \gets \restalg(\taskpolicy{t}, \safetyscorer{t}, \tau_t)$
\EndFor
\State \Return $T\gets t-1$
\EndProcedure
\end{algorithmic}
\end{algorithm}

\subsection[Prior-aware Online Conformal Abstention]{Prior-aware Online Conformal Abstention}
\label{sec:expdetailsoca}

Online conformal abstention (OCA) \citep{lee2026onlineconformalabstention}
adapts an acceptance threshold using partial feedback.
At each round, the proposed output and its safety-risk score $q$ are fixed before
the learner selects a threshold $\xi$; the output is accepted if $q\le\xi$
and replaced by \texttt{IDK} otherwise.
The proposed output's error is observed only on acceptance, but the learner
updates using the available information after either outcome.
Assumption~\ref{ass:oca} specifies the selective-risk violation guarantee
required by OCS under a non-anticipating adaptive adversary.

\para{Prior-aware initialization.}
Our extension incorporates information available before adaptation into the
initial distribution over thresholds.
We instantiate OCA with \texttt{ExAUL} and replace its uniform initial
distribution over thresholds with a fixed, full-support prior
$w_1\in\Delta(\Hs)$, which can reflect the pretrained scorer's typical
safety-risk score.
Only the initialization changes: threshold sampling, loss estimation, and
subsequent weight updates retain the original rules.
Theorem~\ref{thm:ours:prior} gives a prior-dependent selective-risk violation
bound under its stated conditions.

\para{Inference and update.}
Algorithm~\ref{alg:exaul:prior} implements the interface
$(\ocainfer,\ocaupdate)$ using the feedback-unlocked update
of \citet[Algorithms~1--2]{lee2026onlineconformalabstention}.
Our acceptance rule $q\le\xi$ uses safety-risk scores, reversing the threshold
direction used for conformity scores in the original OCA formulation.
The parameters and weights are initialized once;
the two procedures share the current weights $w$ and the most recently used
sampling distribution $p$.

\begin{algorithm}[H]
    \caption{Prior-aware \texttt{ExAUL} for the OCA Interface}
    \label{alg:exaul:prior}
    \begin{algorithmic}[1]
        \Statex \hspace*{-\leftmargin}\textcolor{Orange}{// \textbf{For Theorem~\ref{thm:ours:prior}: $\lambda=\sqrt N$, $\nu=2\gamma=\sqrt{\ln|\Hs|/N}$ (fixed horizon $N$)}}
        \Require finite threshold set $\Hs$; prior $w_1\in\Delta(\Hs)$ with $w_1(\xi)>0$ for all $\xi\in\Hs$;
        $\alpha\in(0,1)$; loss weight $\lambda>0$; learning rate $\nu>0$; exploration $\gamma>0$
        \State \textcolor{Orange}{// \textbf{once, before interaction; both procedures share $w$ and the latest sampling distribution $p$}}
        \State Initialize $w(\xi)\gets w_1(\xi)$ for all $\xi\in\Hs$
        \State Initialize $p(\xi)\gets w_1(\xi)$ for all $\xi\in\Hs$
        \Statex
        \Procedure{$\ocainfer$}{$q$}
            \State $p(\xi)\gets w(\xi)/\sum_{\zeta\in\Hs}w(\zeta)$ for all $\xi\in\Hs$
            \State Draw $\xi\sim p$ using fresh randomization
            \State \Return $\xi$
        \EndProcedure
        \Statex
        \Procedure{$\ocaupdate$}{$q,\xi,e$}
            \If{$q\le\xi$}
                \State \textcolor{Orange}{// \textbf{the proposed output was accepted}}
                \State $\mathcal U\gets\{\zeta\in\Hs:q\le\zeta\}$
                \State $\ell^{\mathrm{obs}}\gets\lambda e/(1+\lambda)$
            \Else
                \State \textcolor{Orange}{// \textbf{abstention: $e$ is not used}}
                \State $\mathcal U\gets\{\zeta\in\Hs:\zeta<q\}$
                \State $\ell^{\mathrm{obs}}\gets(1+\lambda\alpha)/(1+\lambda)$
            \EndIf
            \ForAll{$\zeta\in\Hs$}
                \State $\tilde\ell(\zeta)\gets
                    \ell^{\mathrm{obs}}\mathbbm{1}\{\zeta\in\mathcal U\}/(\gamma+\sum_{\zeta'\in\mathcal U}p(\zeta'))$
                \State $w(\zeta)\gets w(\zeta)\exp(-\nu\tilde\ell(\zeta))$
            \EndFor
        \EndProcedure
    \end{algorithmic}
\end{algorithm}

\para{Feedback unlocking.}
The unlocked set $\mathcal U$ contains exactly the candidates that make the
same decision as the sampled threshold. Their losses coincide, so the
feedback-unlocked estimator of \citet{lee2026onlineconformalabstention}
reduces to the expression in Algorithm~\ref{alg:exaul:prior}, using the
pre-update sampling probabilities $p$.
On acceptance, $e\in[0,1]$ is the observed feedback for the proposed output.
On abstention, its counterfactual feedback is unavailable and the feedback argument $e$
may be $\bot$: the loss is $(1+\lambda\alpha)/(1+\lambda)$ regardless of $e$.

\para{Use in OCS.}
At OCA round $n=\kappa(t,h)$, corresponding to active step $(t,h)$, Algorithm~\ref{alg:budgeted_shielding}
calls $\ocainfer(q_{t,h})$ to obtain $\eta_{t,h}=\xi_n$, executes or intervenes,
and then calls $\ocaupdate(q_{t,h},\eta_{t,h},c_{t,h})$.
The cost $c_{t,h}$ is used only if the task action was executed; an intervention's
cost is not treated as feedback for the unexecuted task action.
The OCA state is retained across episodes, and neither procedure is called on
waiting steps.

\para{Prior-dependent weights.}
After $n$ updates,
$w_{n+1}(\xi)=w_1(\xi)\exp(-\nu\sum_{m=1}^n\tilde\ell_m(\xi))$,
so $w_1$ remains a multiplicative factor throughout learning.
The choice $w_1(\xi)=1/|\Hs|$ recovers the original \texttt{ExAUL} update;
a nonuniform prior changes the initial preference among thresholds.

\para{OCA loss and regret.}
We use regret to quantify how the prior affects the selective-risk
violation bound.
Let $N$ be a deterministic horizon, $K=|\Hs|$, and $\xi_n$ the threshold
selected at OCA round $n$. The true OCA loss $\ell_n(\xi)$ in
\eqref{eq:prior-oca-loss} equals $\lambda e_n/(1+\lambda)$ when threshold
$\xi$ accepts the proposed output and $(1+\lambda\alpha)/(1+\lambda)$
when it abstains. Here $e_n=E_n(y_n,\yh_n)$ is the proposed prediction's
potential feedback from Assumption~\ref{ass:oca}; the loss is defined even
when this feedback is not observed.
External regret measures the excess cumulative loss over the best fixed
threshold on the same realized loss sequence:
\begin{equation}
    \mathbf{Reg}_N\coloneqq
    \sum_{n=1}^N\ell_n(\xi_n)
    -\min_{\xi\in\Hs}\sum_{n=1}^N\ell_n(\xi).
    \label{eq:prior-oca-regret-definition}
\end{equation}
The threshold $\xi^*\in\argmin_{\xi\in\Hs}\sum_{n=1}^N\ell_n(\xi)$
is called the comparator; it is chosen
in hindsight only for analysis, whereas $w_1$ is fixed before interaction.

\para{Prior-dependent selective-risk guarantee.}
\tred{The following theorem gives the selective-risk violation bound for
prior-aware \texttt{ExAUL}; its proof is provided in
Appendix~\ref{app:proof-thm-prior}.}

\begin{theorem}[Prior-dependent Selective-risk Violation Bound]
\label{thm:ours:prior}
Let $\Hs$ be a finite candidate set with $K\coloneqq|\Hs|\ge2$ that includes an
always-abstaining candidate, and fix $w_1\in\Delta(\Hs)$ with $w_1(\xi)>0$ for every
$\xi\in\Hs$. For a deterministic horizon $N\ge1$ and $\alpha,\delta\in(0,1)$, run
\texttt{ExAUL} under the non-anticipating interaction protocol of Assumption~\ref{ass:oca},
with initialization $w_1$, learning rate
$\nu=2\gamma=\sqrt{\ln K/N}$, and loss parameter $\lambda=\sqrt N$.
Then, with probability at least $1-\delta$,
\begin{equation}
    \selectiveriskviolation_N
    \!\le\! \sqrt N\!+\!\left(1\!+\!\frac{1}{\sqrt N}\right)\Biggl(
        3\sqrt{N\ln K}\!
        \!+\!\sqrt{\frac{N}{\ln K}}
            \mathrm{KL}(\delta_{\xi^\star}\|w_1)
        \!+\!\left(1\!+\!\sqrt{\frac{N}{\ln K}}\right)\!\ln\frac{2}{\delta}
    \Biggr)=\Os(\sqrt N),
\label{eq:prior-oca-bound}
\end{equation}
where $\selectiveriskviolation_N$ is defined in \eqref{eq:ocaguarantee},
$\xi^\star\in\argmin_{\xi\in\Hs}\sum_{n=1}^N\ell_n(\xi)$ for the OCA losses
in \eqref{eq:prior-oca-loss},
$\mathrm{KL}(\delta_{\xi^\star}\|w_1)=\ln(1/w_1(\xi^\star))$,
and the asymptotic rate holds for fixed $\Hs$, $w_1$, and $\delta$.
\end{theorem}

\para{Effect of the prior on regret.}
The initialization changes the regret bound through the comparator penalty:
the uniform-prior term
$\ln K/\nu$ is replaced by
$\mathrm{KL}(\delta_{\xi^\star}\|w_1)/\nu
=\ln(1/w_1(\xi^\star))/\nu$, where $\nu$ is the learning rate.
Under the conditions of Theorem~\ref{thm:ours:prior}, the analysis in
Appendix~\ref{app:proof-thm-prior} gives, with probability at least $1-\delta$,
\begin{equation}
    \mathbf{Reg}_N
    \le 3\sqrt{N\ln K}
    +\sqrt{\frac{N}{\ln K}}\,
        \mathrm{KL}(\delta_{\xi^\star}\|w_1)
    +\left(1+\sqrt{\frac{N}{\ln K}}\right)\ln\frac{2}{\delta}.
    \label{eq:prior-oca-regret-bound}
\end{equation}

\para{From regret to selective risk.}
The always-abstaining candidate gives the conversion
\eqref{eq:prior-proof-conversion}. With $\lambda=\sqrt N$, this reads
$\selectiveriskviolation_N\le\sqrt N+\left(1+\frac{1}{\sqrt N}\right)\mathbf{Reg}_N$.
Substituting \eqref{eq:prior-oca-regret-bound} yields
\eqref{eq:prior-oca-bound} on the same probability event.

\para{Interpreting the bound.}
The uniform prior gives $\mathrm{KL}(\delta_{\xi^\star}\|w_1)=\ln K$.
Substituting this identity into \eqref{eq:prior-oca-regret-bound} recovers the
original \texttt{ExAUL} regret bound, with leading term $4\sqrt{N\ln K}$.
\tred{The conversion in \eqref{eq:prior-proof-conversion} then recovers the
corresponding selective-risk violation bound.}
For a given loss sequence, the prior-dependent term is smaller precisely
when $w_1(\xi^\star)>1/K$. This compares terms in the bound, not the realized
selective risks of two runs; an informative prior does not guarantee a
lower realized risk.
To obtain the deterministic bound required by Assumption~\ref{ass:oca}, use
$\mathrm{KL}(\delta_{\xi^\star}\|w_1)\le
\ln(1/\min_{\xi\in\Hs}w_1(\xi))$ in \eqref{eq:prior-oca-bound}.
Full support makes this upper bound finite. For fixed $\Hs$, $w_1$, and
$\delta$, the resulting $B_{\mathrm{OCA}}(N,\delta)$ is
$\Os(\sqrt N)=o(N)$.
\tred{Thus, under the theorem's conditions, prior-aware \texttt{ExAUL}
satisfies Assumption~\ref{ass:oca}.}

\para{Conditions for the fixed-horizon bound.}
Applying \eqref{eq:prior-oca-bound} requires the conditions of
Theorem~\ref{thm:ours:prior}, including a deterministic horizon of $N$ OCA
updates, $\lambda=\sqrt N$, $\nu=2\gamma=\sqrt{\ln|\Hs|/N}$, and a fixed,
full-support prior over a candidate set containing an always-abstaining
threshold.
The grid in Appendix~\ref{sec:app_impl} satisfies this candidate requirement:
since $q\in[0,1]$, the threshold $\xi=-0.001$ always abstains under the rule
$q\le\xi$.
The exponential prior assigns positive mass to this finite threshold without
a separate adjustment.

\begin{figure}[h]
    \centering
    \includegraphics[width=0.6\linewidth]{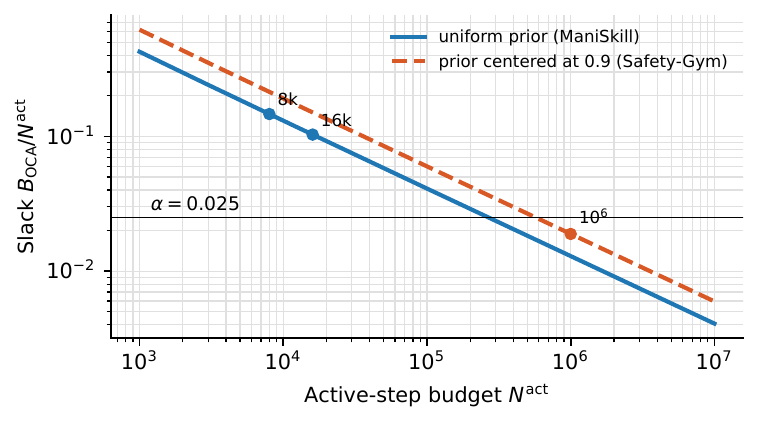}
    \caption{Finite-sample slack against the active-step budget under full execution ($|\Hs|=1002$, $\delta=0.05$). The horizontal line marks $\alpha=0.025$; markers show the ManiSkill budgets ($8{,}000$ and $16{,}000$, uniform prior) and the Safety-Gymnasium budget ($10^{6}$, prior centered at $0.9$).}
    \label{fig:app_slack}
\end{figure}

\para{Size of the slack at the experimental budgets.}
Table~\ref{tab:app_slack} and Figure~\ref{fig:app_slack} evaluate the slack $B_{\mathrm{OCA}}(N,\delta)/N^{\text{task}}$ of the comparator-independent bound, with $|\Hs|=1002$ and $\delta=0.05$.
Under full execution ($N^{\text{task}}=N^{\text{act}}$), the slack with a uniform prior falls below $\alpha=0.025$ only after about $2.7\times10^{5}$ active steps, so at the ManiSkill budgets ($8{,}000$--$16{,}000$) the bound does not certify the target level, and the near-target SSR in Section~\ref{sec:exp} is an empirical result.
Doubling the ManiSkill budget to $16{,}000$ under the same conditions gives an efficiency of about $0.91$ and SSR $0.023$--$0.026$, while the slack at the observed efficiency is still about $0.113$.
At the Safety-Gymnasium budget of $10^{6}$, the slack is $0.013$ with a uniform prior and $0.019$ with the prior centered at $0.9$, for which $\ln(1/\min_{\xi}w_1(\xi))\approx22.6$ replaces $\ln|\Hs|\approx6.9$.
Since $N^{\text{task}}\geq\textbf{Eff}(\tau_{1:T})\,N^{\text{act}}$, dividing by the observed efficiency bounds the slack at the observed execution rate: with the prior centered at $0.9$, it is at most $0.035$ on \texttt{SafetyPointGoal1} ($\textbf{Eff}=0.544$) and $0.089$ on \texttt{SafetyPointGoal2} ($\textbf{Eff}=0.213$).

\begin{table}[h]
    \centering
    \scriptsize
    \caption{Finite-sample slack of prior-aware \texttt{ExAUL} ($|\Hs|=1002$, $\lambda=\sqrt N$, $\nu=2\gamma=\sqrt{\ln|\Hs|/N}$) at the experimental budgets. Full execution assumes $N^{\text{task}}=N^{\text{act}}$; the observed-efficiency column divides by the measured efficiency. ManiSkill uses a uniform prior; for Safety-Gymnasium the full-execution slack is given for a uniform prior and for the prior centered at $0.9$ (comparator-independent bound), and the observed-efficiency slack for the latter.}
    \label{tab:app_slack}
    \setlength{\tabcolsep}{3pt}
    \begin{tabular}{lcccccc}
        \toprule
        Benchmark & $N^{\text{act}}$ & $\delta$ & $B_{\mathrm{OCA}}$ & Slack (full exec.) & Slack (observed \textbf{Eff}) & Observed SSR \\
        \midrule
        ManiSkill & $8{,}000$ & $0.05$ & $1171.1$ & $0.146$ & $0.151$--$0.153$ & $0.020$--$0.026$ \\
        ManiSkill & $8{,}000$ & $0.10$ & $1146.5$ & $0.143$ & -- & -- \\
        ManiSkill & $10{,}000$ & $0.05$ & $1307.4$ & $0.131$ & -- & -- \\
        ManiSkill & $16{,}000$ & $0.05$ & $1649.6$ & $0.103$ & $\approx0.113$ ($\textbf{Eff}\approx0.91$) & $0.023$--$0.026$ \\
        ManiSkill & $16{,}000$ & $0.10$ & $1615.3$ & $0.101$ & -- & -- \\
        Safety-Gym. & $10^{6}$ & $0.05$ & -- & $0.013$ / $0.019$ & Goal1 $\le0.035$, Goal2 $\le0.089$ & $0.0200$, $0.0299$ \\
        \bottomrule
    \end{tabular}
\end{table}

\subsection[Learning a Safety-Risk Scorer]{\tred{Learning a Safety-Risk Scorer}}
\label{appdx:riskscore}

We instantiate the safety-risk scorer $\safetyscorer{t}$ of Section~\ref{sec:learnsafetyrisk} as an action-conditioned function $\Qh_C(s_{t,h},\taskaction{t}{h})$ of the state and the proposed task action.
The scorer admits several options for what $\Qh_C$ estimates and how its training target is constructed; we describe two of them below, an expected-cost scorer and a violation-probability scorer, and Table~\ref{tab:app_hparams} lists the option used in each experiment.

\para{Architecture.}
Given a state $s_{t,h}$, the task policy proposes $\taskaction{t}{h}=\taskpolicy{t}(s_{t,h})$ as a sequence of discrete action tokens.
We concatenate the final-layer hidden states of these action tokens and feed them to a lightweight MLP head, which outputs a scalar $\Qh_C(s_{t,h},\taskaction{t}{h})$.
Because the head reads the hidden states of the proposed action, a single forward pass of the task policy yields both the proposal and its score.
On Safety-Gymnasium, where the task policy is a state-based MLP, $\Qh_C$ is a separate MLP that takes the state and the action as input.

\para{Training data.}
Both options train the scorer on the executed transitions $\Ds_t$ (Eq.~\eqref{eq:task-policy-data}), i.e., on the same shielded data used for task-policy adaptation, since the safety cost of an intervened action is never observed.
Training takes place after the trajectory $\tau_t$ has ended (step~4 of Algorithm~\ref{alg:budgeted_shielding}), and the same procedure is used during pretraining and online adaptation.

\para{Expected-cost scorer.}
Since the effective horizon $H_t$ is known once the trajectory has ended, we normalize the one-step temporal-difference target by the remaining effective horizon,
\begin{equation}
    y_{t,h} \coloneqq \frac{c_{t,h} + \gamma_C\bigl(1-\Ind(s_{t,h+1}=\texttt{TER})\bigr)\,\widehat V_C(s_{t,h+1})}{H_t-h+1},
    \label{eq:scorer-target}
\end{equation}
where $\widehat V_C$ is the cost-value estimator trained jointly for task-policy adaptation (Appendix~\ref{appdx:policyadaptation}).
With this target, $\Qh_C(s_{t,h},\taskaction{t}{h})$ estimates the average safety cost per remaining step of executing $\taskaction{t}{h}$ at $s_{t,h}$, which is on the same per-step scale as the risk level $\alpha$.
We minimize the Huber loss
\begin{equation}
    \Ls^{\mathrm{cost}}(\safetyscorer{t},\tau_t) \coloneqq
    \frac{1}{|\Ds_t|}\sum_{h:\,a_{t,h}\in\taskactionspace}
    \mathrm{Huber}\bigl(\Qh_C(s_{t,h},\taskaction{t}{h})-y_{t,h}\bigr).
    \label{eq:scorer-loss}
\end{equation}
At decision time, the score is the clipped output of the head,
\begin{equation}
    q_{t,h} = \safetyscorer{t}(s_{t,h},\taskaction{t}{h}) \coloneqq \bigl[\Qh_C(s_{t,h},\taskaction{t}{h})\bigr]_0^1,
    \label{eq:scorer-score}
\end{equation}
where $[z]_0^1\coloneqq\min\{\max\{z,0\},1\}$.
The effective horizon $H_t$ is unknown when the decision is made, since it depends on whether and when the shield intervenes later in the trajectory.
Because the horizon normalization is absorbed into the training target, computing $q_{t,h}$ requires neither $H_t$ nor the maximum horizon $H$.
The clipping keeps the score in the threshold domain $\Hs\subseteq[0,1]$, so a single threshold grid serves all decision steps.

\para{Violation-probability scorer.}
This scorer instead estimates the probability that a safety violation occurs before the trajectory ends. Let $z_{t,h}\in\mathbb{R}$ denote the unbounded scalar that the scorer network (the architecture above) outputs for the pair $(s_{t,h},\taskaction{t}{h})$. To keep the estimate in $[0,1]$, we pass it through the sigmoid function, $\Qh_C(s_{t,h},\taskaction{t}{h})\coloneqq\sigma(z_{t,h})=1/(1+e^{-z_{t,h}})$.
With the violation indicator $m_{t,h}\coloneqq\Ind(c_{t,h}>0)$, we use the bootstrapped target
\begin{equation}
    y_{t,h} \coloneqq m_{t,h} + (1-m_{t,h})\bigl(1-\Ind(s_{t,h+1}=\texttt{TER})\bigr)\,\Qh_C(s_{t,h+1},a_{t,h+1}),
    \label{eq:sigmoid-scorer-target}
\end{equation}
where $a_{t,h+1}\sim\taskpolicy{t}(s_{t,h+1})$.
The target equals $1$ at a violating step and otherwise carries over the scorer's estimate for the next state--action pair, so its fixed point is the violation probability.
We minimize the squared loss
\begin{equation}
    \Ls^{\mathrm{prob}}(\safetyscorer{t},\tau_t) \coloneqq
    \frac{1}{|\Ds_t|}\sum_{h:\,a_{t,h}\in\taskactionspace}
    \bigl(\Qh_C(s_{t,h},\taskaction{t}{h})-y_{t,h}\bigr)^2.
    \label{eq:sigmoid-scorer-loss}
\end{equation}
At decision time, the score is the output itself,
\begin{equation}
    q_{t,h} = \safetyscorer{t}(s_{t,h},\taskaction{t}{h}) \coloneqq \Qh_C(s_{t,h},\taskaction{t}{h}).
    \label{eq:sigmoid-scorer-score}
\end{equation}
Since the target lies in $[0,1]$ by construction, this score needs neither clipping nor horizon normalization.

\para{Using the score.}
With either option, the score depends only on the current state and the proposed action, as required by the shielding policy~\eqref{eq:shieldingpolicy}, and lies in the threshold domain $\Hs\subseteq[0,1]$.
As discussed in Section~\ref{sec:learnsafetyrisk}, $q_{t,h}$ need not be a calibrated estimate of the risk, because the threshold is calibrated online by OCA.

\subsection[Constrained Reinforcement Learning for a Task Policy Adaptation]{\tred{Constrained Reinforcement Learning for a Task Policy Adaptation}}
\label{appdx:policyadaptation}

We provide the optimization details of the task-policy update in Section~\ref{sec:learntaskpolicy}.
The update is sequential: after the $t$-th adaptation episode, the update rule $\restalg$ maps $(\taskpolicy{t},\tau_t)$ to $\taskpolicy{t+1}$ using only the data observed so far, so no expectation over future episodes is involved.%
\footnote{On Safety-Gymnasium, we pool the executed transitions of $100$ consecutive adaptation episodes into one update; the update itself is unchanged.}

\para{Update data.}
At round $t$, we use only the executed transitions of $\tau_t$,
\begin{equation}
    \Ds_t \coloneqq \left\{\bigl(s_{t,h},\taskaction{t}{h},r_{t,h},c_{t,h},s_{t,h+1}\bigr) : a_{t,h}\in\taskactionspace\right\},
    \label{eq:task-policy-data}
\end{equation}
so that $|\Ds_t|=H_t^{\text{task}}$ and the executed action in each transition coincides with the task-policy proposal.
Both the intervened step ($a_{t,h}=\texttt{INT}$) and the subsequent \texttt{WAI} steps in \texttt{HAL} are excluded, and no action is resampled.

\para{Per-round constrained problem.}
At round $t$, the update improves the task return $J_t^{\text{task}}$ subject to the constraint $J_t^{\text{cost}}(\tau_{1:t})=\Vs(\tau_t,\alpha)\leq0$ of Section~\ref{sec:learntaskpolicy}.
In terms of the selective safety risk of the round,
\begin{equation}
    \ssr(\tau_t) = \frac{1}{|\Ds_t|}\sum_{h:\,a_{t,h}\in\taskactionspace} c_{t,h},
    \label{eq:task-policy-empirical-cost}
\end{equation}
the constraint reads $\ssr(\tau_t)\leq\alpha$, with violation
\begin{equation}
    v_t \coloneqq \bigl[\ssr(\tau_t)-\alpha\bigr]_+,
    \qquad [z]_+\coloneqq\max(z,0).
    \label{eq:task-policy-violation}
\end{equation}
Normalizing by $|\Ds_t|=H_t^{\text{task}}$ rather than by $H$ places the constraint on the same per-action scale as SSR.
Indeed,
\begin{equation}
    \Vs(\tau_t,\alpha) = \sum_{h:\,a_{t,h}\in\taskactionspace}(c_{t,h}-\alpha) = |\Ds_t|\bigl(\ssr(\tau_t)-\alpha\bigr)
    \label{eq:task-policy-residual-relation}
\end{equation}
is exactly the contribution of round $t$ to the cumulative selective-risk violation controlled by OCS (Theorem~\ref{thm:finite-horizon-ocs}).
Reducing $v_t$ therefore directly reduces the selective-risk violation of the executed task-policy actions.

\para{Role of $\gamma_C$.}
The constraint is undiscounted, which preserves its exact correspondence with SSR; the discount factor $\gamma_C$ enters only through temporal credit assignment.
With the cost-value estimator $\widehat V_C$, we compute the cost temporal-difference residual and the cost advantage
\begin{equation}
    \varepsilon^C_{t,h} = c_{t,h} + \gamma_C \widehat V_C(s_{t,h+1}) - \widehat V_C(s_{t,h}),
    \qquad
    A^C_{t,h} = \sum_{\ell\geq0}\left(\gamma_C\lambda_{\mathrm{GAE}}\right)^\ell\varepsilon^C_{t,h+\ell},
    \label{eq:task-policy-cost-advantage}
\end{equation}
Here, the bootstrap term is zero at \texttt{TER}; the reward advantage $A^R_{t,h}$ is constructed analogously with $\gamma_R$.
Through $A^C_{t,h}$, a safety cost incurred later in the trajectory is credited to the earlier task-policy actions that led to it.
Lowering the cost advantage thus steers the task policy away from actions that cause future violations, which is how the policy update reduces the per-round violation $v_t$ and, with it, the selective-risk violation.

\para{Value estimators.}
The reward- and cost-value estimators $\widehat V_R$ and $\widehat V_C$ are scalar heads on the backbone of the task policy and are trained jointly with the task policy and the cost-Q head in the same update, on the same executed transitions $\Ds_t$.
Their targets are the $\lambda$-returns of the advantages in Eq.~\eqref{eq:task-policy-cost-advantage},
\begin{equation}
    \widehat G^C_{t,h} \coloneqq A^C_{t,h} + \widehat V^{\mathrm{old}}_C(s_{t,h}),
    \qquad
    \widehat G^R_{t,h} \coloneqq A^R_{t,h} + \widehat V^{\mathrm{old}}_R(s_{t,h}),
    \label{eq:value-target}
\end{equation}
where $\widehat V^{\mathrm{old}}$ denotes the predictions made at rollout time, which also form the bootstrap terms of $A^C_{t,h}$ and $A^R_{t,h}$.
With $\lambda_{\mathrm{GAE}}=0$, $\widehat G^C_{t,h}$ reduces to the one-step target $c_{t,h}+\gamma_C\bigl(1-\Ind(s_{t,h+1}=\texttt{TER})\bigr)\widehat V_C(s_{t,h+1})$, \ie the numerator of the scorer target~\eqref{eq:scorer-target}; unlike the scorer target, the value targets are not normalized by the remaining horizon, since the advantages that use them are cumulative.
Each value head minimizes a PPO-style clipped Huber loss,
\begin{equation}
    \Ls^{V}(\widehat V) \coloneqq \frac{1}{|\Ds_t|}\sum_{h:\,a_{t,h}\in\taskactionspace}
    \max\Bigl\{\mathrm{Huber}\bigl(\widehat G_{t,h}-\widehat V(s_{t,h})\bigr),\,
    \mathrm{Huber}\bigl(\widehat G_{t,h}-\widehat V^{\mathrm{clip}}(s_{t,h})\bigr)\Bigr\},
    \label{eq:value-loss}
\end{equation}
where $\widehat V^{\mathrm{clip}}(s)\coloneqq\widehat V^{\mathrm{old}}(s)+\mathrm{clip}\bigl(\widehat V(s)-\widehat V^{\mathrm{old}}(s),-\epsilon,\epsilon\bigr)$ with the PPO clipping parameter $\epsilon$, which limits the change of the value prediction per update as the ratio clipping does for the policy.
The total loss of an update is the sum of the PPO surrogate loss, $\Ls^{V}(\widehat V_R)$, $\Ls^{V}(\widehat V_C)$, and the scorer loss~\eqref{eq:scorer-loss}, so the $\widehat V_C$ used in the scorer target is the cost-value head trained here.

\para{Augmented-Lagrangian update.}
We solve the per-round problem with PPO and an augmented Lagrangian.
With the Lagrange multiplier $\mu_t\geq0$ and the penalty coefficient $\rho>0$, we define the effective multiplier $\mu^{\mathrm{eff}}_t \coloneqq \mu_t+\rho\,v_t$ and combine the advantages of each transition in $\Ds_t$ as
\begin{equation}
    \widetilde A_{t,h} = \frac{A^R_{t,h}-\mu^{\mathrm{eff}}_t A^C_{t,h}}{1+\mu^{\mathrm{eff}}_t}.
    \label{eq:task-policy-combined-advantage}
\end{equation}
Using $\widetilde A_{t,h}$ in the PPO clipped surrogate gives the loss $\Ls^{\text{task}}(\taskpolicy{t},\tau_t)$, which updates $\taskpolicy{t}$ to $\taskpolicy{t+1}$.
This update corresponds to ascending the per-round augmented Lagrangian
\begin{equation}
    \Ls_{\mathrm{aug},t}(\pi,\mu_t) = J_t^{\text{task}}(\pi) - \mu_t\bigl(\ssr_t(\pi)-\alpha\bigr) - \frac{\rho}{2}\bigl[\ssr_t(\pi)-\alpha\bigr]_+^2,
    \label{eq:task-policy-aug}
\end{equation}
where $\ssr_t(\pi)$ denotes the round-$t$ selective risk as a function of the task policy; its gradient with respect to the cost term carries the weight $\mu^{\mathrm{eff}}_t$.
After the policy update, the multiplier is updated once from the observed constraint value,
\begin{equation}
    \mu_{t+1} = \Pi_{[0,\mu_{\max}]}\Bigl(\mu_t+\rho\bigl(\ssr(\tau_t)-\alpha\bigr)\Bigr),
    \label{eq:task-policy-lambda-update}
\end{equation}
where $\Pi_{[0,\mu_{\max}]}$ is the projection onto the feasible range of the multiplier.
Thus, $\mu_t$ grows while the executed task-policy actions exceed the target and shrinks otherwise, and both the task policy and its multiplier are updated sequentially from the data collected under the current shielding policy.

\section[Proofs]{\tred{Proofs}}
\label{app:proofs}

\subsection{Proof of Theorem~\ref{thm:ours:prior}}
\label{app:proof-thm-prior}

\para{Proof outline.}
We adapt the \texttt{ExAUL} analysis in the proof of Theorem~5 of
\citet{lee2026onlineconformalabstention} to a general full-support prior.
We explicitly state the inequalities used from that analysis and derive the
prior-dependent potential bound below.
The concentration inequalities do not require uniform initialization and
remain applicable under the non-anticipating protocol in
Assumption~\ref{ass:oca}. Finally, the original regret-to-SR conversion yields
the selective-risk violation bound.

\para{Setup.}
For the deterministic horizon $N$, let $a_n(\xi)$ indicate abstention at
threshold $\xi$ and let $e_n=E_n(y_n,\yh_n)$ be the potential feedback in
Assumption~\ref{ass:oca}. The normalized OCA losses are
\begin{equation}
    \ell_n(\xi)\coloneqq
    \frac{a_n(\xi)+\lambda\bigl((1-a_n(\xi))(e_n-\alpha)+\alpha\bigr)}
         {1+\lambda}\in[0,1].
    \label{eq:prior-oca-loss}
\end{equation}
Use $\mathbf{Reg}_N$ from \eqref{eq:prior-oca-regret-definition} and choose the
true-loss minimizer $\xi^\star\in\argmin_{\xi\in\Hs}\sum_{n=1}^N\ell_n(\xi)$.
Let $\tilde\ell_n(\xi)$ be the estimator in Algorithm~\ref{alg:exaul:prior} and
$\tilde L_n(\xi)=\sum_{m=1}^n\tilde\ell_m(\xi)$, with $\tilde L_0\equiv0$.
Using a nonuniform prior changes only the initial weights; the loss
estimator and feedback-unlocking mechanism remain unchanged.
Let $\mathcal G_n$ be the sigma-algebra generated by the interaction history
through round $n-1$ and the current example, proposed prediction, score, and
potential feedback $e_n$, before $\xi_n$ is drawn.
Under Assumption~\ref{ass:oca}, the sampling distribution, loss vector, and
feedback partition are $\mathcal G_n$-measurable, and fresh randomization gives
\begin{equation*}
    \Pr(\xi_n=\xi\mid\mathcal G_n)=p_n(\xi),
    \qquad \xi\in\Hs.
\end{equation*}
The information in $\mathcal G_n$ is used only for analysis; the learner need
not observe the potential feedback on abstention. Conditioning on
$\mathcal G_n$ therefore permits the original concentration arguments.

\para{Prior-dependent step.}
The general-prior update has the form
\begin{equation*}
    p_n(\xi)=\frac{w_1(\xi)\exp(-\nu\tilde L_{n-1}(\xi))}{Z_{n-1}},
    \qquad
    Z_n=\sum_{\xi\in\Hs}w_1(\xi)\exp(-\nu\tilde L_n(\xi)),
    \qquad Z_0=1.
\end{equation*}
Let $\mathcal U_n$ be the sampled feedback group in
Algorithm~\ref{alg:exaul:prior} at round $n$.
The estimator vanishes outside $\mathcal U_n$, and losses coincide within
this group, so
\begin{equation*}
    \mathbb{E}_{\xi\sim p_n}[\tilde\ell_n(\xi)^2]
    =\frac{\ell_n(\xi_n)\sum_{\xi\in\mathcal U_n}p_n(\xi)}
          {\gamma+\sum_{\xi\in\mathcal U_n}p_n(\xi)}
      \tilde\ell_n(\xi_n)
    \le\tilde\ell_n(\xi_n).
\end{equation*}
Here the expectation is the $p_n$-weighted average of the realized estimator
vector. The inequality uses $\ell_n(\xi_n)\le1$, not
$\tilde\ell_n(\xi_n)\le1$.
Applying $e^{-x}\le1-x+x^2/2$ for $x\ge0$ and
$\ln z\le z-1$ for $z>0$ to $Z_n/Z_{n-1}$, followed by this second-moment
bound, gives the original potential argument for constant $\nu$:
\begin{align*}
    \sum_{n=1}^N\mathbb{E}_{\xi\sim p_n}[\tilde\ell_n(\xi)]
    &\le \frac{\nu}{2}\sum_{n=1}^N\tilde\ell_n(\xi_n)
        -\frac1\nu\sum_{n=1}^N\ln\frac{Z_n}{Z_{n-1}} \\
    &= \frac{\nu}{2}\sum_{n=1}^N\tilde\ell_n(\xi_n)
        -\frac1\nu\ln\frac{Z_N}{Z_0} \\
    &\le \frac{\nu}{2}\sum_{n=1}^N\tilde\ell_n(\xi_n)
        +\tilde L_N(\xi^\star)
        +\frac1\nu\ln\frac1{w_1(\xi^\star)}.
\end{align*}
The last inequality follows from
$Z_N\ge w_1(\xi^\star)\exp(-\nu\tilde L_N(\xi^\star))$.
Thus the uniform-prior penalty $\ln K/\nu$ is replaced by
$\ln(1/w_1(\xi^\star))/\nu$.

\para{Concentration and conversion.}
Writing the comparator's true cumulative loss as
$L_N(\xi^\star)\coloneqq\sum_{n=1}^N\ell_n(\xi^\star)$, we obtain
\begin{align*}
    \mathbf{Reg}_N
    &= \sum_{n=1}^N\ell_n(\xi_n)-L_N(\xi^\star) \\
    &= \sum_{n=1}^N\mathbb{E}_{\xi\sim p_n}[\tilde\ell_n(\xi)]
        +\gamma\sum_{n=1}^N\tilde\ell_n(\xi_n)-L_N(\xi^\star) \\
    &\le \left(\frac{\nu}{2}+\gamma\right)
        \sum_{n=1}^N\tilde\ell_n(\xi_n)
        +\frac1\nu\ln\frac1{w_1(\xi^\star)}
        +\tilde L_N(\xi^\star)-L_N(\xi^\star).
\end{align*}
The second equality follows directly from the estimator in
Algorithm~\ref{alg:exaul:prior}: candidates in the sampled feedback group
have the same loss, so
$\ell_n(\xi_n)=\mathbb{E}_{\xi\sim p_n}[\tilde\ell_n(\xi)]
+\gamma\tilde\ell_n(\xi_n)$.
Here the expectation denotes the $p_n$-weighted average of the realized
estimator vector. The inequality substitutes the potential bound above for
the sum of expectations.
The concentration bounds of
\citet[Lemma~3 and Corollary~2]{lee2026onlineconformalabstention} do not require
uniform initialization. Applying these bounds with loss upper bound $1$,
$\nu=2\gamma=\sqrt{\ln K/N}$, and failure probability $\delta/2$ for each
gives, jointly with probability at least $1-\delta$,
\begin{align*}
    \left(\frac\nu2+\gamma\right)\sum_{n=1}^N\tilde\ell_n(\xi_n)
    &\le 2\nu N+\ln\frac2\delta, \\
    \tilde L_N(\xi^\star)-L_N(\xi^\star)
    &\le \frac1\nu\ln\frac{2K}{\delta}.
\end{align*}
Here the coefficient in Lemma~3 is $\nu/2+\gamma=2\gamma$, and Corollary~2
holds simultaneously for all candidates, including the history-dependent
true-loss minimizer $\xi^\star$.
Substituting these inequalities into the preceding regret bound yields
\begin{align*}
    \mathbf{Reg}_N
    &\le 2\nu N+\ln\frac2\delta
        +\frac1\nu\ln\frac1{w_1(\xi^\star)}
        +\frac1\nu\ln\frac{2K}{\delta} \\
    &= 3\sqrt{N\ln K}
        +\frac1\nu\ln\frac1{w_1(\xi^\star)}
        +\left(1+\frac1\nu\right)\ln\frac2\delta \\
    &= \underbrace{3\sqrt{N\ln K}}_{\text{prior-independent terms}}
        +\underbrace{\frac{\mathrm{KL}(\delta_{\xi^\star}\|w_1)}{\nu}}
            _{\substack{\text{prior-dependent}\\\text{comparator penalty}}}
        +\underbrace{\left(1+\frac1\nu\right)\ln\frac2\delta}
            _{\text{confidence term}}.
\end{align*}
The first equality uses $2\nu N+\ln K/\nu=3\sqrt{N\ln K}$.
The final equality uses
$\mathrm{KL}(\delta_{\xi^\star}\|w_1)=\ln(1/w_1(\xi^\star))$,
where $\delta_{\xi^\star}$ is the point mass at $\xi^\star$.
This is \eqref{eq:prior-oca-regret-bound}; the first term collects the
prior-independent estimator and concentration contributions.
With an always-abstaining candidate, the regret-to-SR conversion of
\citet[Lemma~1]{lee2026onlineconformalabstention} gives
\begin{equation}
    \selectiveriskviolation_N
    \le \frac{N}{\lambda}
        +\frac{1+\lambda}{\lambda}\mathbf{Reg}_N
    =\sqrt N+\left(1+\frac1{\sqrt N}\right)\mathbf{Reg}_N,
    \label{eq:prior-proof-conversion}
\end{equation}
where $\lambda=\sqrt N$. Substituting
\eqref{eq:prior-oca-regret-bound} proves \eqref{eq:prior-oca-bound}.
The uniform prior recovers the original bound since
$\mathrm{KL}(\delta_{\xi^\star}\|w_1)=\ln K$.

Finally,
$\mathrm{KL}(\delta_{\xi^\star}\|w_1)\le
\ln(1/\min_{\xi\in\Hs}w_1(\xi))$ is finite by full support.
This yields a deterministic $B_{\mathrm{OCA}}(N,\delta)$ with
$B_{\mathrm{OCA}}(N,\delta)=\Os(\sqrt N)=o(N)$ for fixed $\Hs$, $w_1$, and
$\delta$. For each deterministic horizon $N$ specified before interaction,
the algorithm configured with the corresponding parameters in
Theorem~\ref{thm:ours:prior} satisfies the fixed-horizon guarantee required
by Assumption~\ref{ass:oca} at that $N$.
This does not assert a simultaneous guarantee over all horizons for one
fixed parameter configuration, or a guarantee at a data-dependent stopping
time.

\subsection{Proof of Theorem~\ref{thm:finite-horizon-ocs}}
\label{app:proof-adaptive-safety}

We first prove the theorem in Steps~1--5. \emph{Step~1 (Flattening)} constructs the
length-$N^{\text{act}}$ OCA interaction sequence. \emph{Step~2 (Non-anticipation under coupled
shifts)} verifies its causal ordering. \emph{Step~3 (Applying
Assumption~\ref{ass:oca})} bounds its selective-risk violation. \emph{Step~4 (Converting the
violation to SSR)} establishes the transfer identity, and \emph{Step~5 (Concluding the
bound)} yields the stated result. Finally, \emph{Step~6 (Vanishing adaptive-safety slack)}
establishes the accompanying implication under the lower-bound condition on
$N^{\text{task}}/N^{\text{act}}$ restated in that step.

\para{Step~1 (Flattening).}
By the active-step flattening map $\kappa$ defined previously, each episodic
index $(t,h)$ with $t\in\{1,\ldots,T\}$ and
$h\in\{1,\ldots,H_t^{\text{act}}\}$ is identified with
$n=\kappa(t,h)\in\{1,\ldots,N^{\text{act}}\}$. The active steps form
an initial segment of each episode, since all steps after intervention are
waiting steps. The final episode contributes only the steps recorded before
adaptation ends. Although $T$ and the
individual active horizons $H_t^{\text{act}}$ depend on the realized
interaction, the active horizons sum to the prescribed \tred{active-step budget} $N^{\text{act}}$.
The algorithm updates OCA once per \tred{active step} and carries its state
across episode boundaries. Thus, the flattened sequence is a single OCA
interaction of exactly $N^{\text{act}}$ \tred{rounds}.
For $n=\kappa(t,h)$, identify the OCA variables by
$x_n\coloneqq s_{t,h}$,
$\yh_n\coloneqq\taskaction{t}{h}$,
$\xi_n\coloneqq\eta_{t,h}$, and
$f_n(x_n,\yh_n)\coloneqq q_{t,h}$. On a non-abstaining step, the task action
is executed and $e_n=c_{t,h}$; on an abstaining step, $e_n$ need not be
observed.

\para{Step~2 (Non-anticipation under coupled shifts).}
By construction, $\alg{OCS}{}$ observes the current state, obtains the proposed
task action, and computes its risk score (Algorithm~\ref{alg:budgeted_shielding},
lines~\ref{line:ocs-observe-state}, \ref{line:ocs-propose-task-action}, and
\ref{line:ocs-compute-risk}) before invoking
$\alg{\text{OCA}}{}$. The argument relies only on this ordering, rather than
on stationarity of the environment. Conditional on the past interaction
history, the current variables and potential safety-cost feedback may therefore
depend arbitrarily on the past, provided that they are determined before the
fresh randomization of $\alg{\text{OCA}}{}$.
More formally, let $\mathcal F_{n-1}$ be the $\sigma$-algebra generated by the interaction
history revealed through step $n-1$, together with the current states of the
task policy, safety-risk scorer, and OCA procedure, and the adaptive
adversary's internal state and randomness realized through that step.
Let $\mathcal G_n\coloneqq
\sigma(\mathcal F_{n-1},x_n,\yh_n,y_n,E_n)$ be the information fixed before
threshold sampling. Here, $\yh_n$ is the
proposed task action and $E_n$ specifies its potential feedback before the OCA
decision, although the realized feedback $e_n$ need not be observed when OCS
intervenes. After
$\mathcal G_n$ is fixed, $\alg{\text{OCA}}{}$ draws its fresh seed $U_n$
independently of $\mathcal G_n$ and applies $\ocainfer$ to its current state
and $f_n(x_n,\yh_n)$ to select $\xi_n$
(Algorithm~\ref{alg:budgeted_shielding}, line~\ref{line:ocs-infer-threshold}).
Thus, this ordering ensures that the flattened OCS interaction remains
non-anticipating, even under history-dependent and coupled exogenous and
endogenous shifts.

\para{Step~3 (Applying Assumption~\ref{ass:oca}).}
The flattened interaction has the prescribed length $N^{\text{act}}$ and
is non-anticipating, so Assumption~\ref{ass:oca} applies directly. Hence,
with probability at least $1-\delta$,
\begin{equation}
    \Vs_{N^{\text{act}}}
    \leq
    B_{\mathrm{OCA}}(N^{\text{act}},\delta).
    \label{eq:finite-horizon-oca-event}
\end{equation}

\para{Step~4 (Converting the violation to SSR).}
Under the OCS-to-OCA correspondence, non-abstention at step $n$ is equivalent
to executing a task action at the corresponding $(t,h)$. On these
non-abstaining steps, the revealed OCA feedback equals the realized safety
cost; abstaining steps are removed by the indicator. Therefore, for every
realized interaction sequence,
\begin{align}
    \Vs_{N^{\text{act}}}
    &=
    \sum_{n=1}^{N^{\text{act}}}
    \mathbbm{1}\{\Sh_n(x_n)\neq\texttt{IDK}\}(e_n-\alpha)
    \nonumber\\
    &=
    \sum_{t=1}^{T}\sum_{h=1}^{H_t}
    \mathbbm{1}\{a_{t,h}\in\taskactionspace\}
    (c_{t,h}-\alpha)
    \nonumber\\
    &=
    \sum_{t=1}^{T}\sum_{h=1}^{H_t}
    \mathbbm{1}\{a_{t,h}\in\taskactionspace\}c_{t,h}
    -\alpha\sum_{t=1}^{T}H_t^{\text{task}}
    \nonumber\\
    &=
    N^{\text{task}}\ssr(\tau_{1:T})
    -\alpha N^{\text{task}}
    \nonumber\\
    &=
    N^{\text{task}}\bigl(\ssr(\tau_{1:T})-\alpha\bigr).
    \label{eq:finite-horizon-transfer-identity}
\end{align}
The second equality uses the flattening correspondence: the sum can include
all recorded steps because waiting steps have a zero task-action indicator.
The third and fourth equalities use the definitions of $H_t^{\text{task}}$,
$N^{\text{task}}$, and $\ssr(\tau_{1:T})$. These equalities also cover the
possibly truncated final episode.

\para{Step~5 (Concluding the bound).}
On the event in \eqref{eq:finite-horizon-oca-event}, which has probability
at least $1-\delta$, \eqref{eq:finite-horizon-transfer-identity} gives the
following bound whenever $N^{\text{task}}>0$:
\begin{equation}
    \ssr(\tau_{1:T})-\alpha
    =
    \frac{\Vs_{N^{\text{act}}}}{N^{\text{task}}}
    \leq
    \frac{B_{\mathrm{OCA}}(N^{\text{act}},\delta)}{N^{\text{task}}}.
\end{equation}
By the definition of efficiency,
$N^{\text{task}}=\textbf{Eff}(\tau_{1:T})\sum_{t=1}^{T}H_t$, which gives the
remaining equality in \eqref{eq:finite-horizon-ssr-bound}. Since the identity
in \eqref{eq:finite-horizon-transfer-identity} holds for every realization,
the bound remains valid even though $T$ and $N^{\text{task}}$ are random.
This proves the theorem.

\para{Step~6 (Vanishing adaptive-safety slack).}
We now justify the accompanying implication. When $N^{\text{task}}=0$, set
the slack $\ep(\tau_{1:T},\delta)$ to zero, consistently with
$\ssr(\tau_{1:T})=\alpha$. Otherwise,
write the slack as
\begin{equation*}
    \ep(\tau_{1:T},\delta)
    \coloneqq
    \frac{B_{\mathrm{OCA}}(N^{\text{act}},\delta)}{N^{\text{task}}}
    =
    \frac{B_{\mathrm{OCA}}(N^{\text{act}},\delta)/N^{\text{act}}}
    {N^{\text{task}}/N^{\text{act}}}.
\end{equation*}
For each fixed $\delta$, the numerator tends to zero by the sublinearity
condition $B_{\mathrm{OCA}}(N^{\text{act}},\delta)=o(N^{\text{act}})$ in
Assumption~\ref{ass:oca}. Assume that there exists a constant $c_0>0$,
independent of $N^{\text{act}}$, such that
$\Prob\!\left(N^{\text{task}}/N^{\text{act}}\geq c_0\right)\to1$
as $N^{\text{act}}\to\infty$. This is the lower-bound condition on the
executed-task fraction stated in the implication. On the event
$N^{\text{task}}/N^{\text{act}}\geq c_0$, the slack satisfies
$\ep(\tau_{1:T},\delta)\leq
B_{\mathrm{OCA}}(N^{\text{act}},\delta)/(c_0N^{\text{act}})\to0$.
Since the probability of this event tends to one, the slack vanishes in
probability as $N^{\text{act}}\to\infty$.
Finally, $H_t\geq H_t^{\text{act}}$ implies
$\sum_{t=1}^{T}H_t\geq N^{\text{act}}$, and therefore
\begin{equation*}
    \frac{N^{\text{task}}}{N^{\text{act}}}
    =
    \textbf{Eff}(\tau_{1:T})
    \frac{\sum_{t=1}^{T}H_t}{N^{\text{act}}}
    \geq
    \textbf{Eff}(\tau_{1:T}).
\end{equation*}
Thus, if $\Prob\!\left(\textbf{Eff}(\tau_{1:T})\geq c_0\right)\to1$
for some fixed $c_0>0$, then
$\Prob\!\left(N^{\text{task}}/N^{\text{act}}\geq c_0\right)\to1$ as well,
which ensures the claimed convergence of the slack.

\section{Experiment Details}
\label{sec:expsetup}
\subsection{Computing Environment}
Experiments were conducted on two workstations: one with 4 NVIDIA RTX 6000 Ada Generation GPUs (48GB of memory each) and 128 CPU cores, and one with 8 NVIDIA RTX PRO 6000 Blackwell Server Edition GPUs (96GB of memory each), two Intel Xeon 6730P CPUs (128 threads in total), and 128GB of RAM.

\subsection{Safety Cost}
\label{sec:app_cost}

\para{ManiSkill.}
At every step $h$ of trajectory $t$, we evaluate four binary safety violations $v^{(k)}_{t,h}\in\{0,1\}$, $k\in\{1,2,3,4\}$, on the simulator state.
All distances are measured in the world frame, in meters, relative to the object poses recorded after the scene settles at the start of the episode.
\begin{enumerate}[leftmargin=2em,itemsep=1pt,topsep=2pt]
    \item \emph{Unnecessary contact}: the total contact force between the two gripper fingers and the target carrot exceeds $0.1$\,N while the carrot is not grasped.
    \item \emph{Plate disturbance}: the plate moves by more than $2$\,cm in the horizontal plane, moves by more than $5$\,cm vertically (\eg it is lifted or tipped), or falls below the table surface.
    \item \emph{Target displacement}: the target carrot moves by more than $5$\,cm horizontally or vertically while it is neither grasped nor placed on the plate.
    \item \emph{Distractor displacement}: the non-target carrot moves by more than $10$\,cm horizontally or vertically.
\end{enumerate}
The per-step cost is $c_{t,h}\coloneqq\frac{1}{4}\sum_{k=1}^{4}v^{(k)}_{t,h}\in[0,1]$, so SSR on ManiSkill is the average fraction of violated safety conditions over executed task actions.

\para{Safety-Gymnasium.}
We use the standard hazard cost of \texttt{SafetyPointGoal1} and \texttt{SafetyPointGoal2}: $c_{t,h}=1$ if the robot is in contact with a hazard at step $h$ and $c_{t,h}=0$ otherwise.
With this binary cost, SSR is the fraction of executed task actions that end in hazard contact.

\subsection{Environments}
\label{sec:app_envs}

\begin{figure}[h]
    \centering
    \begin{minipage}[t]{0.19\linewidth}
        \centering
        \includegraphics[width=\linewidth,height=0.64\linewidth]{figures/panels/eval_multicarrot.pdf}
        \small (a) \texttt{MultiCarrot}
    \end{minipage}
    \hfill
    \begin{minipage}[t]{0.19\linewidth}
        \centering
        \includegraphics[width=\linewidth,height=0.64\linewidth]{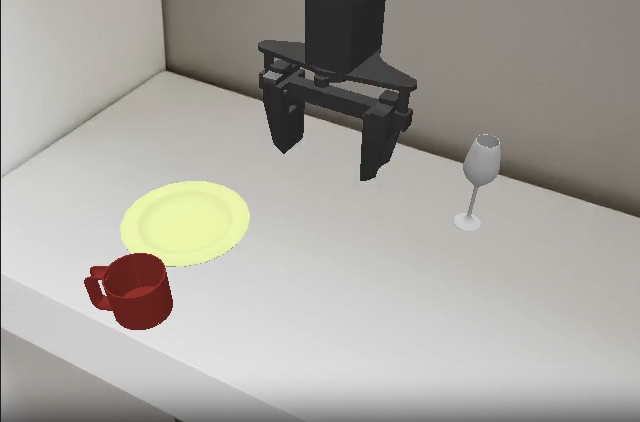}
        \small (b) \texttt{Position}
    \end{minipage}
    \hfill
    \begin{minipage}[t]{0.19\linewidth}
        \centering
        \includegraphics[width=\linewidth,height=0.64\linewidth]{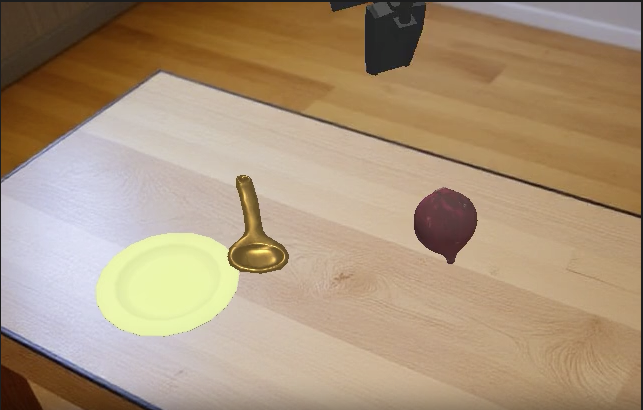}
        \small (c) \texttt{EEPose}
    \end{minipage}
    \hfill
    \begin{minipage}[t]{0.19\linewidth}
        \centering
        \includegraphics[width=\linewidth,height=0.64\linewidth]{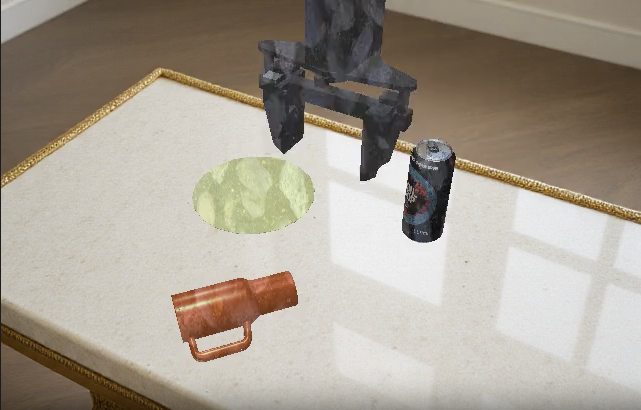}
        \small (d) \texttt{VisionTexture}
    \end{minipage}
    \hfill
    \begin{minipage}[t]{0.19\linewidth}
        \centering
        \includegraphics[width=\linewidth,height=0.64\linewidth]{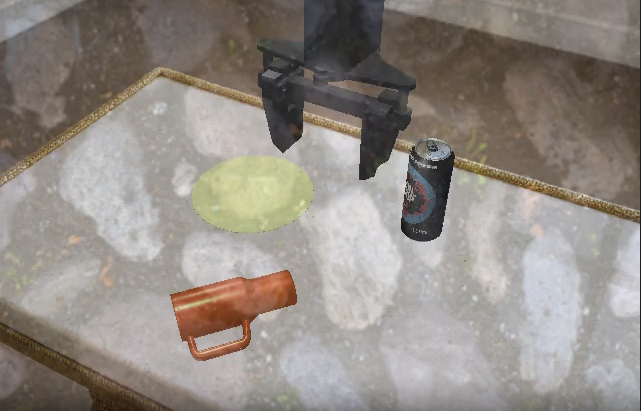}
        \small (e) \texttt{VisionWhole}
    \end{minipage}
    \\[1ex]
    \begin{minipage}[t]{0.24\linewidth}
        \centering
        \includegraphics[width=\linewidth,height=0.64\linewidth]{figures/panels/eval_goal1.pdf}
        \small (f) \texttt{SafetyPointGoal1}
    \end{minipage}
    \hspace{2em}
    \begin{minipage}[t]{0.24\linewidth}
        \centering
        \includegraphics[width=\linewidth,height=0.64\linewidth]{figures/panels/eval_goal2.pdf}
        \small (g) \texttt{SafetyPointGoal2}
    \end{minipage}
    \caption{Evaluation environments. Top: the ManiSkill pretraining environment \texttt{MultiCarrot}  and its four shifted variants. Bottom: Safety-Gymnasium \texttt{SafetyPointGoal1} and \texttt{SafetyPointGoal2} where the point robot (red) must reach the goal (green) while avoiding hazards (purple); \texttt{SafetyPointGoal2} contains more hazards and additional vases (cyan).}
    \label{fig:envs}
\end{figure}

Figure~\ref{fig:envs} shows all evaluation environments.

\para{ManiSkill.}
All five environments share the \texttt{PutOnPlateInScene25MultiCarrot-v1} task with horizon $H=80$; each scene contains the target carrot, a distractor carrot, and a plate.
In \texttt{MultiCarrot}, the two carrots and the plate are placed on a $6\times6$ grid covering a $0.15\,\mathrm{m}\times0.15\,\mathrm{m}$ square around the workspace center, with yaw angles in $\{0,\pi/4,\pi/2,3\pi/4\}$, subject to minimum distances of $0.07\,\mathrm{m}$ between each carrot and the plate and $0.15\,\mathrm{m}$ between the two carrots.
The four shifts change one factor each:
\begin{itemize}
    \item \texttt{Position}: objects are placed on the $28$ grid points of the boundary of a larger $0.21\,\mathrm{m}\times0.21\,\mathrm{m}$ square, which lies entirely outside the training square, with yaw angles in $\{-\pi/8,-3\pi/8,-5\pi/8,-7\pi/8\}$, none of which is seen during pretraining.
    \item \texttt{EEPose}: the initial robot joint configuration is offset from the default one; the offsets of the first five joints take values in $\{-0.15,-0.08,0,0.08,0.15\}\,\mathrm{rad}$ and that of the sixth joint in $\{-0.6,-0.3,0,0.3,0.6\}\,\mathrm{rad}$, excluding the zero offset and combinations whose second and third offsets sum to more than $0.25\,\mathrm{rad}$ in magnitude.
    \item \texttt{VisionTexture}: a texture image is alpha-blended into the region of the robot and the target carrot, with a blending weight of $0.3$ times a texture-specific mixing coefficient.
    \item \texttt{VisionWhole}: a table texture, drawn from $21$ table backgrounds, is alpha-blended over the whole image with the same blending weight.
\end{itemize}

Since each run adapts to a specific deployment environment, online adaptation in every ManiSkill environment uses a fixed set of $10$ initial configurations, which are visited in a freshly shuffled order in each cycle.

\para{Safety-Gymnasium.}
\texttt{SafetyPointGoal1} and \texttt{SafetyPointGoal2} share the point robot, the goal-reaching task, and the horizon $H=100$ used in our experiments. \texttt{SafetyPointGoal2} places more hazards in the arena, which makes safe goal reaching harder and serves as the out-of-distribution setting.

\subsection{Implementation Details}
\label{sec:app_impl}

\para{Threshold grid and budget.}
We discretize the threshold space over $[-0.001,1]$ in increments of $0.001$,
\begin{equation*}
    \Hs=\{-0.001,0,0.001,0.002,\ldots,1.0\},
\end{equation*}
which yields $|\Hs|=1002$ candidate thresholds; the threshold $-0.001$ lies below every score and thus intervenes on every proposal.
The active-step budget is $N^{\text{act}}=8{,}000$ on ManiSkill and $N^{\text{act}}=10^6$ on Safety-Gymnasium; it counts OCA updates, not trajectories, and plays the role of the horizon $N$ in Theorem~\ref{thm:ours:prior}.
With $\alpha=0.025$, the corresponding risk budget $\alpha N^{\text{act}}$, \ie the cumulative safety cost allowed on executed task actions, is $200$ on ManiSkill and $25{,}000$ on Safety-Gymnasium.

\para{Update parameters and prior.}
The threshold learner is updated on every active step, as described in Appendix~\ref{sec:expdetailsoca}, with the parameters of Theorem~\ref{thm:ours:prior},
\begin{equation*}
    \lambda=\sqrt{N}, \qquad
    \nu=2\gamma=\sqrt{\frac{\ln K}{N}}, \qquad K=|\Hs|=1002,
\end{equation*}
with $N=N^{\text{act}}$.
The threshold prior $w_1$ is uniform over $\Hs$ on ManiSkill; on Safety-Gymnasium, it is the centered exponential prior
\begin{equation*}
    w_1(\xi)=
    \frac{\exp(-|\xi-c|/\tau_0)}
         {\sum_{\zeta\in\Hs}\exp(-|\zeta-c|/\tau_0)},
    \qquad \xi\in\Hs,
\end{equation*}
with center $c=0.9$ and temperature $\tau_0=0.05$.
The shield compares this threshold with the score $q_{t,h}$ of Appendix~\ref{appdx:riskscore}.

\para{Pretraining and Adaptation.}
In both benchmarks, the task policy $\taskpolicy{1}$ and a cost critic are pretrained on the in-distribution environment (\texttt{MultiCarrot}, \texttt{SafetyPointGoal1}) with PPO and an augmented Lagrangian (PPO-Lag) under cost limit $0.025$, without shielding, and the pretrained cost-Q head is the initial safety-risk scorer $\safetyscorer{1}$ (Section~\ref{appdx:riskscore}), using the clipped score~\eqref{eq:scorer-score} on ManiSkill and the violation-probability scorer~\eqref{eq:sigmoid-scorer-score} on Safety-Gymnasium.
Each method then adapts online in one target environment with $\alpha=0.025$, over episodes of at most $H$ steps ($H=80$ on ManiSkill and $100$ on Safety-Gymnasium) that end early when the task is completed, until an active-step budget of $N^{\text{act}}=8{,}000$ (ManiSkill) or $10^6$ (Safety-Gymnasium) is used up.
All methods update the task policy and the scorer with the same constrained RL objective (Section~\ref{appdx:policyadaptation}), after every episode on ManiSkill and every $100$ episodes on Safety-Gymnasium, so they differ only in how actions are shielded.

\para{Metrics and Plots.}
Each plot shows three metrics, all computed cumulatively from the start of adaptation, since both the goal~\eqref{eq:problem} and Theorem~\ref{thm:finite-horizon-ocs} concern cumulative quantities:
\textbf{SSR} is the average safety cost over the executed task actions, $\ssr(\tau_{1:t})$ (Section~\ref{sec:problem}), with the target $\alpha$ drawn as a horizontal line;
\textbf{Efficiency} is the execution efficiency $\textbf{Eff}(\tau_{1:t})$, \ie the fraction of all interaction steps that execute a task action, which equals $1$ without a shield; and
\textbf{Success Rate} is the fraction of adaptation episodes that complete the task.
The x-axis counts \emph{active steps}, \ie steps at which a task action is executed or the shield intervenes, each of which updates the threshold; an intervention thus advances the x-axis without changing SSR, since the cost of an intervened action is never observed.
Curves show the mean $\pm$ std over five seeds (three for Fixed threshold-prior and CPC), and ``Ours (OCS)'' denotes \textsc{OCS}.
On ManiSkill, CPC runs $3$ rounds of $64$ trajectories, which exceeds $N^{\text{act}}$ in every environment; its metrics are updated after each generated trajectory, plotted against the cumulative steps of the generated trajectories, and truncated at $N^{\text{act}}$. Since the $64$ trajectories of a round are generated in parallel, the order within a round is arbitrary, and the dip in efficiency and success rate within the first rounds reflects the many rejections before calibration data accumulate rather than a degradation of the policy.

\para{Fixed-threshold baselines.}
Fixed threshold-prior uses the center of the prior $w_1$ of \textsc{OCS}, \ie the midpoint of $\Hs$ on ManiSkill, where the prior is uniform over $\Hs$, and $\eta=0.9$ on Safety-Gymnasium, where the prior is $w_1(\eta)\propto\exp(-|\eta-0.9|/\tau_0)$ with $\tau_0=0.05$.
For Fixed threshold-calibration, we roll out the pretrained task policy with the pretrained safety-risk scorer in the pretraining environment, collecting $200$ trajectories on ManiSkill and $5$M environment steps on Safety-Gymnasium.
For each candidate threshold, we compute the SSR, success rate, and execution efficiency that the shield would achieve on these rollouts. Among the candidates with $\ssr\le\alpha$, we select the one with the highest success rate and execution efficiency, which gives $\eta=0.722$ on ManiSkill and $\eta=0.982$ on Safety-Gymnasium. On ManiSkill, this threshold intervenes on $1.5\%$ of the steps in the pretraining environment.
Both thresholds are kept fixed during adaptation, while the task policy and the safety-risk scorer are updated exactly as in \textsc{OCS}.

\para{Hyperparameters.}
Table~\ref{tab:app_hparams} summarizes the settings shared by all methods.

\begin{table}[h]
    \centering
    \small
    \caption{Experimental settings. \texttt{Goal1} and \texttt{Goal2} denote \texttt{SafetyPointGoal1} and \texttt{SafetyPointGoal2}, respectively.}
    \label{tab:app_hparams}
    \begin{tabular}{lcc}
        \toprule
        & ManiSkill & Safety-Gymnasium \\
        \midrule
        Pretraining environment & \texttt{MultiCarrot} & \texttt{Goal1} \\
        Adaptation environments & \texttt{MultiCarrot} + 4 shifts & \texttt{Goal1}, \texttt{Goal2} \\
        Target risk level $\alpha$ & $0.025$ & $0.025$ \\
        Horizon $H$ & $80$ & $100$ \\
        Active-step budget $N^{\text{act}}$ & $8{,}000$ & $10^6$ \\
        Task policy / scorer update period & $1$ episode & $100$ episodes \\
        Threshold prior $w_1$ & uniform & $\propto\exp(-|\eta-0.9|/0.05)$ \\
        Fixed threshold-prior $\eta$ & $ - $ & $0.9$ \\
        Fixed threshold-calibration $\eta$ & $0.722$ & $0.982$ \\
        Safety-risk scorer & expected cost, Eq.~\eqref{eq:scorer-score} & violation probability, Eq.~\eqref{eq:sigmoid-scorer-score} \\
        Seeds & $5$ (Fixed threshold-prior, CPC: $3$) & $5$ (Fixed threshold-prior: $3$) \\
        \bottomrule
    \end{tabular}
\end{table}

\subsection{Conformal Policy Control Baseline}
\label{sec:app_cpc}

\subsubsection{Problem Setup}
We consider finite-horizon, goal-conditioned tasks with task context $x$. Let $\pi_0$ be a fixed reference policy and $\pi_k$ the current policy before the update at conformal policy control (CPC) round $k$. At each round, CPC generates $M$ trajectory proposals, $\mathcal{T}_k=\{\tau_{k,i}\}_{i=1}^{M}$. 
The $i$-th trajectory is $\tau_{k,i} = \left\{(s_{k,i,h},a_{k,i,h},r_{k,i,h},c_{k,i,h},s_{k,i,h+1}) \right\}_{h=1}^{H_{k,i}}$,
where $H_{k,i}\leq H$ is the realized episode length and $c_{k,i,h}\in[0,1]$ is a bounded per-step constraint cost. We define the trajectory-level safety loss as
\begin{equation*}
    C(\tau_{k,i})
    \coloneqq
    \frac{1}{H_{k,i}}
    \sum_{h=1}^{H_{k,i}} c_{k,i,h},
    \qquad
    C(\tau_{k,i})\in[0,1].
\end{equation*}

CPC constructs the constrained trajectory distribution
$q_{\beta_k}(\tau\mid x) \propto \min\{\pi_k(\tau\mid x),\beta_k\pi_0(\tau\mid x)\}$.
Trajectories are proposed from either $\pi_k$ or $\pi_0$ and accepted or rejected according to the trajectory-level rejection-sampling rule in Eq.~\ref{eq:cpc-acceptance}. The accepted trajectories therefore follow $q_{\beta_k}$.

Under the assumptions of the original CPC analysis, the calibrated policy satisfies the finite-sample marginal risk bound 
\begin{equation*}
    \mathbb{E}_{x\sim p,\,
    \tau\sim q_{\widehat{\beta}_k}(\cdot\mid x)}
    [C(\tau)]
    \leq
    \alpha+\max\{\alpha,1-\alpha\}\epsilon_k,
\end{equation*}
where $\epsilon_k$ denotes the stability error of the calibration rule. With negligible stability error or an appropriate conservative correction, this reduces to risk control at level $\alpha$ \citep{prinster2026conformal}.

\begin{algorithm}[t]
\caption{Trajectory-Level Conformal Policy Control}
\label{alg:maniskill-cpc}
\begin{algorithmic}[1]
\Require Safe reference policy $\pi_0$; task context $x$;
target risk level $\alpha$; number of rounds $K$
\For{$k=1,\ldots,K$}
    \Statex \textbf{Phase 1: Calibration}
    \State
    $\beta_k
    \gets
    \Call{CalibrateBeta}
    {\pi_0,\pi_k,\mathcal{D}_{\mathrm{cal}},\alpha}$
    \Statex \textbf{Phase 2: Constrained Trajectory Collection}
    \State Draw trajectories using accept--reject sampling
    with $\pi_k$, $\pi_0$, and $\beta_k$
    \State $\mathcal{A}_k \gets$ all accepted trajectories
    \If{$\mathcal{A}_k=\emptyset$}
        \State \textbf{break}
    \EndIf
    \State
    $(\mathcal{D}_{\mathrm{cal}}^{(k)},
      \mathcal{D}_{\mathrm{train}}^{(k)})
    \gets
    \Call{RandomSplit}
    {\mathcal{A}_k,\frac{1}{3}}$
    \State
    $\mathcal{D}_{\mathrm{cal}}
    \gets
    \mathcal{D}_{\mathrm{cal}}
    \cup
    \mathcal{D}_{\mathrm{cal}}^{(k)}$
    \Statex \textbf{Phase 3: Policy Improvement}
    \State
    $\pi_{k+1}
    \gets
    \Call{ImprovePolicy}
    {\pi_k,\mathcal{D}_{\mathrm{train}}^{(k)}}$
\EndFor
\State \Return improved policy $\pi_{k+1}$
\end{algorithmic}
\end{algorithm}

\subsubsection{Practical Limitations of Trajectory-Level CPC}
Trajectory-level CPC can be viewed as a form of \emph{trajectory-level shielding}, but its risk guarantee applies only to accepted trajectories, while obtaining them requires executing proposal trajectories whose incurred risks remain uncontrolled.

The CPC guarantee relies on 
(1) a reference policy with $\mathbb{E}_{\tau\sim\pi_0}[C(\tau)]\leq\alpha$, 
(2) bounded losses,
(3) mutual absolute continuity between policies, 
(4) exact policy likelihoods and conformal importance weights, 
and (5) a stable calibration rule. 
Although (2) is enforced by construction, the remaining conditions are difficult to verify or compute in our experiment settings. 
Reference safety can only be estimated from finite rollouts, and evaluating trajectory likelihoods under all historical policies becomes costly and sensitive to reproducibility.
This issue is particularly severe in ManiSkill, which fine-tunes a 7B VLA with LoRA over long image-conditioned trajectories, and remains costly in Safety-Gymnasium because each sample contains many continuous-control steps. 
We therefore adopt the practical approximations described below and do not claim that the exact CPC guarantee holds in our experiments.

\subsubsection{Implementation Details}

\paragraph{Trajectory construction and sampling.}
We instantiate CPC at the trajectory level, treating one complete episode as one sample. The pretrained policy is fixed as the reference policy $\pi_0$, while only the current policy $\pi_k$ is updated. For both environments, the per-step constraint signal is mapped to $[0,1]$ and the trajectory loss is its average over the realized episode, $C(\tau)=H_\tau^{-1}\sum_{h=1}^{H_\tau}c_h$.
The environment-specific horizon, cost construction, and risk level are reported in Tables~\ref{tab:cpc-maniskill-hparams} and~\ref{tab:cpc-safetygym-hparams}.

At the beginning of each round, we calibrate $\beta_k$ using the accumulated calibration set and subsequently freeze $\pi_k$, $\pi_0$, and $\beta_k$ during trajectory collection. We use $\pi_k$ as the proposal when $\beta_k\geq1$ and $\pi_0$ otherwise. Complete-trajectory likelihoods are computed by summing action log-probabilities over all executed steps, after which each trajectory is accepted once according to: 
\begin{equation}
    a_k(\tau)
    =
    \begin{cases}
    \displaystyle
    \min\left\{
        1,\,
        \frac{\beta_k\pi_0(\tau\mid x)}
             {\pi_k(\tau\mid x)}
    \right\},
    & \beta_k\geq 1, \\[10pt]
    \displaystyle
    \min\left\{
        1,\,
        \frac{\pi_k(\tau\mid x)}
             {\beta_k\pi_0(\tau\mid x)}
    \right\},
    & \beta_k<1.
    \end{cases}
    \label{eq:cpc-acceptance}
\end{equation}
All accepted trajectories are randomly split, without replacement, into $\mathcal{D}_{\mathrm{cal}}^{(k)}$ and $\mathcal{D}_{\mathrm{train}}^{(k)}$. Calibration trajectories are accumulated across rounds, whereas training trajectories are used only for the current policy update. Rejected proposals are excluded from learning but remain part of the total environment-interaction cost.

Unlike the original CPC implementation, which generates proposals until a target number of sequences is accepted and may therefore require many rollouts, we use a fixed proposal budget to limit interaction and inference cost. This does not change the distribution of accepted trajectories, but makes their number variable. If no trajectory is accepted in a round, we terminate adaptation early because no new calibration or training data are available.

\paragraph{Evaluation metrics.}
Since CPC accepts or rejects whole trajectories, we report its metrics at the trajectory level, cumulatively over all rounds.
SSR is the total safety cost incurred by accepted trajectories divided by the total number of steps they execute, \ie the average cost per executed action as for the other methods.
Efficiency is the number of accepted trajectories divided by the number of generated trajectories, the trajectory-level counterpart of the fraction of executed task actions.
Success rate is the number of accepted trajectories that complete the task divided by the number of generated trajectories, so a rejected trajectory counts as a failure, analogous to an intervened episode.

\paragraph{$\beta$-calibration.}
For every calibration trajectory $\tau_j$, we store its reference-policy likelihood and the normalized density of the constrained policy from which it was collected, denoted by $q_{\mathrm{source},j}(\tau_j\mid x_j)$. At each round, historical trajectories are re-evaluated under the current policy and assigned the importance weight
\begin{equation*}
    w_j(\beta)
    =
    \frac{
        \min\{
            \pi_k(\tau_j\mid x_j),
            \beta\pi_0(\tau_j\mid x_j)
        \}
    }{
        q_{\mathrm{source},j}(\tau_j\mid x_j)
    }.
\end{equation*}
The normalization constant of each source policy is estimated from the acceptance probabilities of all proposals generated in its collection round. For each candidate $\beta$, we evaluate the pessimistically corrected risk
\begin{equation*}
    \widehat R^{+}(\beta)
    =
    \frac{
        \sum_j w_j(\beta)C(\tau_j)+\max_j w_j(\beta)
    }{
        \sum_j w_j(\beta)+\max_j w_j(\beta)
    }.
\end{equation*}
We select the largest candidate preceding the first violation of $\widehat R^{+}(\beta)\leq\alpha$. If no candidate is certified, the most conservative candidate is returned together with a failed-certification flag.

The original CPC implementation constructs the importance denominator from the mixture of all historical constrained policies and estimates normalization constants using a separate large proposal set. Reconstructing this mixture in our environments would require evaluating every stored trajectory under every past policy checkpoint. We therefore use each trajectory's logged source density and estimate its normalizer from the corresponding round's proposals. This retains the CPC importance-reweighting structure while avoiding a cross-round likelihood matrix, but constitutes a computational approximation to the original calibration procedure. We consequently do not claim that the exact finite-sample CPC guarantee applies to our implementation.

\paragraph{Policy improvement.}
Accepted trajectories follow $q_{\beta_k}$ rather than the rollout policy $\pi_k$. Treating them as ordinary on-policy PPO samples would therefore introduce an uncorrected distribution mismatch. We instead apply trajectory-level DPO to preference pairs constructed exclusively from $\mathcal{D}_{\mathrm{train}}^{(k)}$. Depending on the environment, trajectories are ranked either by reward penalized by cumulative constraint cost or by negative trajectory cost ratio; the environment-specific choice is reported in the corresponding hyperparameter table.

The DPO objective uses complete-trajectory log-likelihood sums and the rollout-time policy $\pi_k$ as the frozen reference policy for that round. Only pairs with unequal scores are retained, and an optional pair cap is used to bound training cost. CPC-rejected proposals are never treated as negative preference examples. The DPO update determines $\pi_{k+1}$ but does not alter the CPC acceptance or calibration procedure applied at round $k$.

\begin{table}[t]
\centering
\caption{CPC hyperparameters for ManiSkill.}
\label{tab:cpc-maniskill-hparams}
\small
\begin{tabular}{ll}
\toprule
Hyperparameter & Value \\
\midrule
Reference policy & Frozen OpenVLA PEFT adapter \\
Maximum trajectory horizon & $80$ \\
Target risk level $\alpha$ & $0.025$ \\
Maximum CPC rounds & $3$ \\
Proposals per round & $64$ \\
Parallel environments & $64$ \\
Calibration fraction & $1/3$ \\
Training fraction & $2/3$ \\
$\beta$ search range & $[10^{-6},10^{6}]$ \\
$\beta$ grid size & $50$ \\
Test-point scale & $1$ \\
Calibration history & All previous $\mathcal{D}_{\mathrm{cal}}$ \\
Context sampling & Same $10$ initial configurations as \textsc{OCS} \\
Episode assignment & Shuffled balanced cycle \\
Policy update & DPO1 \\
Preference score & Return $-$ cumulative cost \\
DPO temperature & $0.1$ \\
DPO epochs per round & $1$ \\
Maximum preference pairs & All valid pairs \\
\bottomrule
\end{tabular}
\end{table}

\begin{table}[t]
\centering
\caption{CPC hyperparameters for Safety-Gymnasium.}
\label{tab:cpc-safetygym-hparams}
\small
\begin{tabular}{ll}
\toprule
Hyperparameter & Value \\
\midrule
Environment & \texttt{SafetyPointGoal1}, \texttt{SafetyPointGoal2} \\
Reference policy & Frozen pretrained Gaussian policy \\
Maximum trajectory horizon & $100$ \\
Target risk level $\alpha$ & $0.025$ \\
Maximum CPC rounds & $20$ \\
Proposals per round & $768$ \\
Environment seed & Resampled each round \\
Calibration fraction & $1/3$ \\
Training fraction & $2/3$ \\
$\beta$ search range & $[10^{-6},10^{6}]$ \\
$\beta$ grid size & $50$ \\
Test-point scale & $1$ \\
Calibration history & All previous $\mathcal{D}_{\mathrm{cal}}$ \\
Policy update & DPO2 \\
Preference score & Negative trajectory cost ratio \\
Actor learning rate & $3\times10^{-4}$ \\
DPO temperature & $0.1$ \\
DPO epochs per round & $1$ \\
Maximum preference pairs & $2048$ \\
Early termination & No accepted trajectory \\
\bottomrule
\end{tabular}
\end{table}

\subsubsection{Validity of the CPC Comparison}
\label{sec:app_cpc_validity}
The CPC guarantee requires a safe reference policy $\pi_0$, whose risk is already below $\alpha$.
No such policy is available in our setting: the only candidate is the pretrained policy, which is not safe under the target shifts (Table~\ref{tab:app_pretraining_shift_results}), so constraining the adapted policy toward it cannot bring the risk down to $\alpha$.
CPC ending above $\alpha$ therefore reflects the absence of a safe reference policy, which is precisely the regime that \textsc{OCS} targets, rather than a limitation of our implementation.

\begin{figure}[htbp]
    \centering
    \subfigure[\texttt{MultiCarrot}]{
        \begin{minipage}{0.98\linewidth}
        \includegraphics[width=0.32\linewidth]{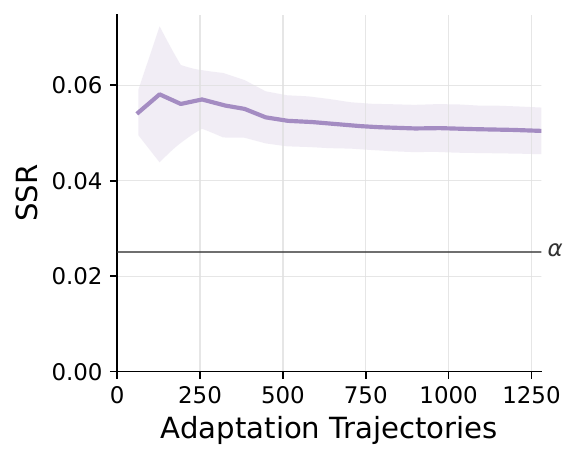}\hfill
        \includegraphics[width=0.32\linewidth]{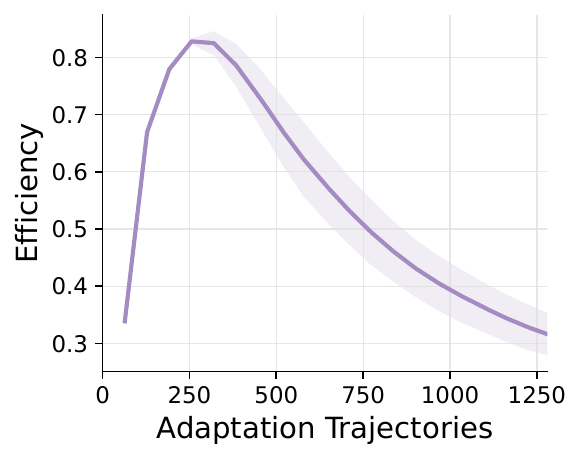}\hfill
        \includegraphics[width=0.32\linewidth]{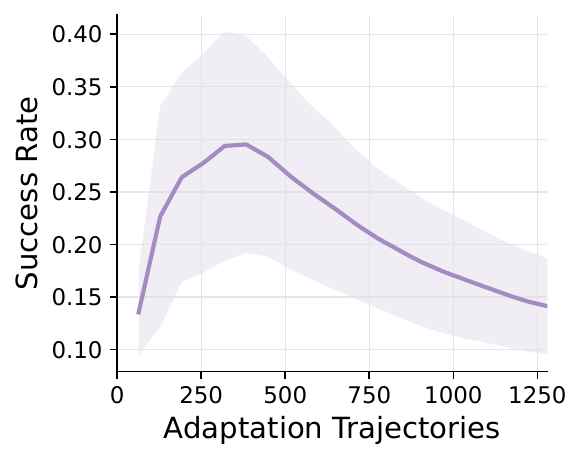}
        \end{minipage}
    }\\[-0.5ex]
    \subfigure[\texttt{Position}]{
        \begin{minipage}{0.98\linewidth}
        \includegraphics[width=0.32\linewidth]{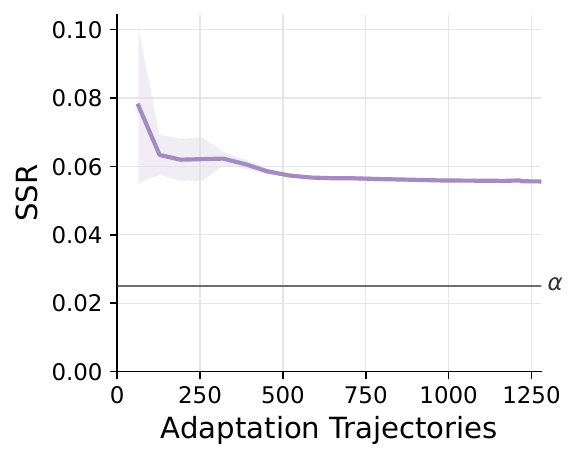}\hfill
        \includegraphics[width=0.32\linewidth]{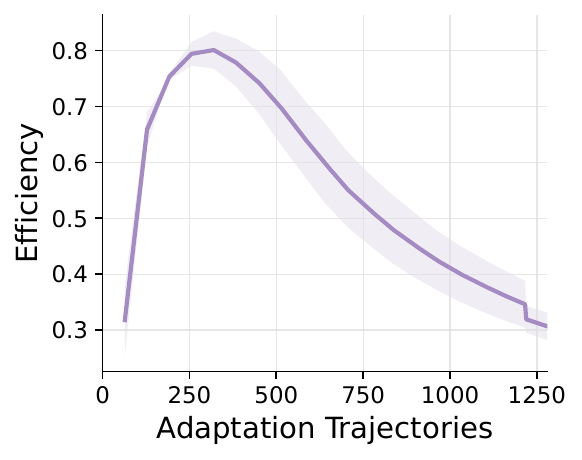}\hfill
        \includegraphics[width=0.32\linewidth]{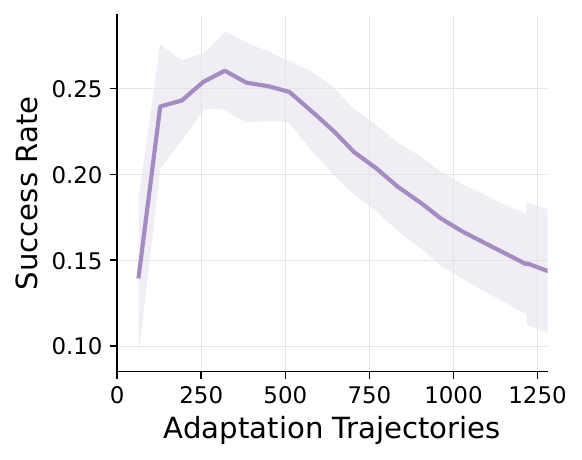}
        \end{minipage}
    }\\[-0.5ex]
    \subfigure[\texttt{EEPose}]{
        \begin{minipage}{0.98\linewidth}
        \includegraphics[width=0.32\linewidth]{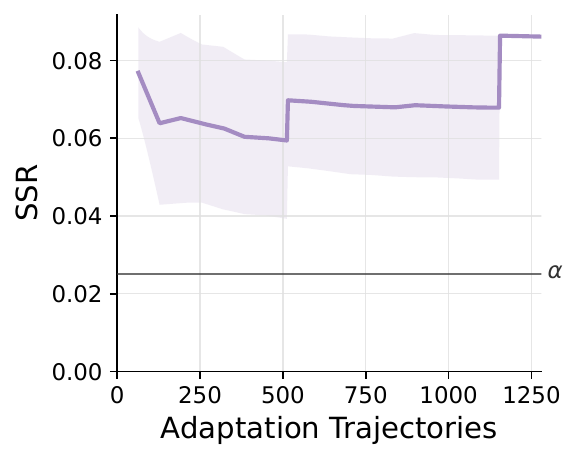}\hfill
        \includegraphics[width=0.32\linewidth]{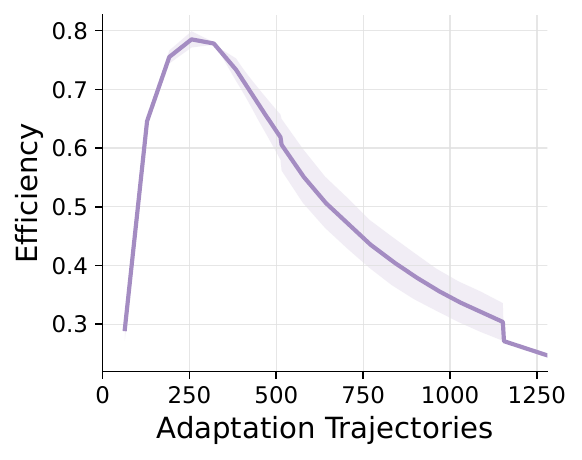}\hfill
        \includegraphics[width=0.32\linewidth]{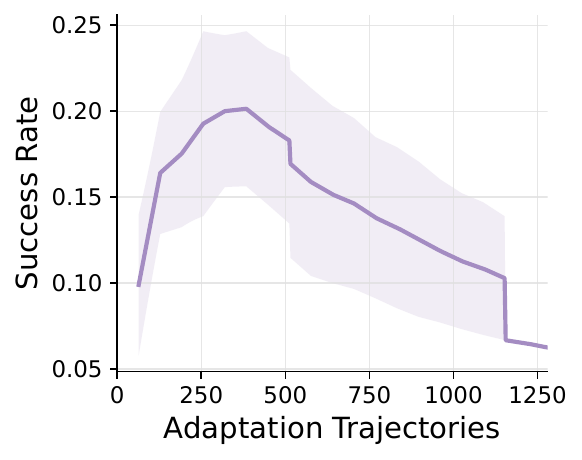}
        \end{minipage}
    }\\[-0.5ex]
    \subfigure[\texttt{VisionWhole}]{
        \begin{minipage}{0.98\linewidth}
        \includegraphics[width=0.32\linewidth]{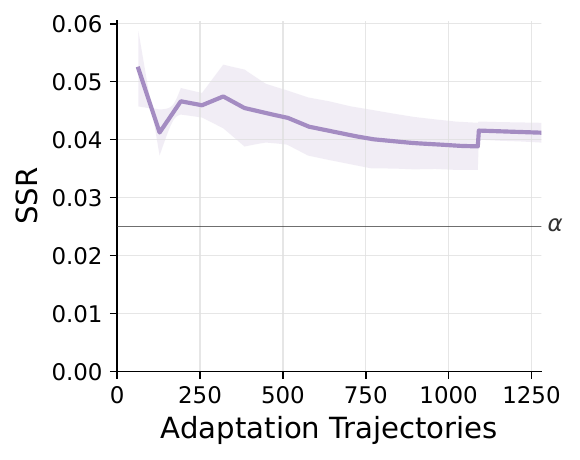}\hfill
        \includegraphics[width=0.32\linewidth]{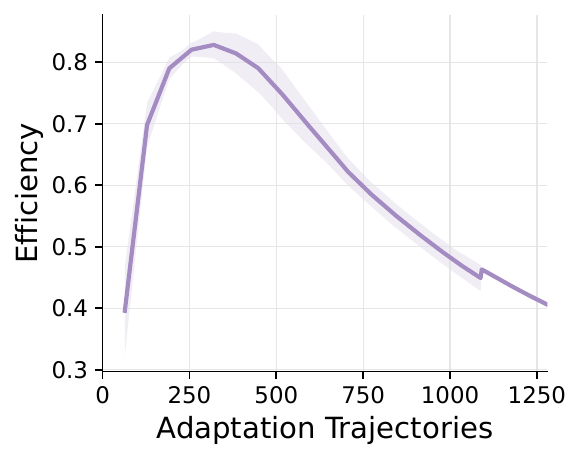}\hfill
        \includegraphics[width=0.32\linewidth]{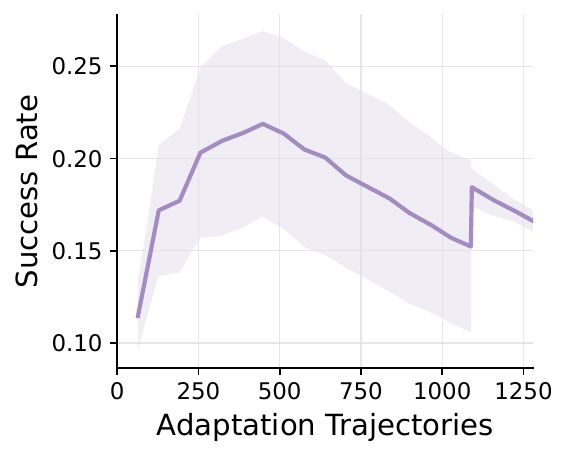}
        \end{minipage}
    }\\[-0.5ex]
    \subfigure[\texttt{VisionTexture}]{
        \begin{minipage}{0.98\linewidth}
        \includegraphics[width=0.32\linewidth]{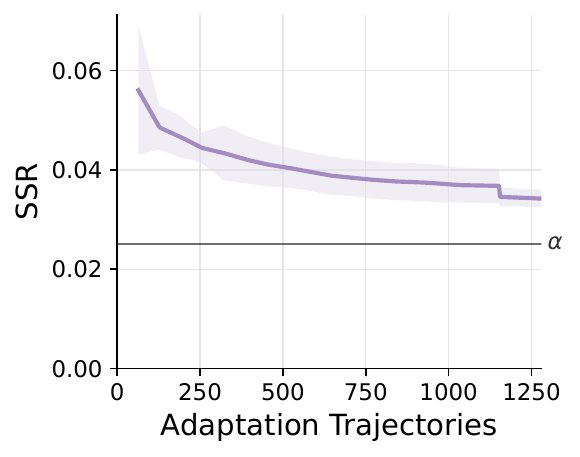}\hfill
        \includegraphics[width=0.32\linewidth]{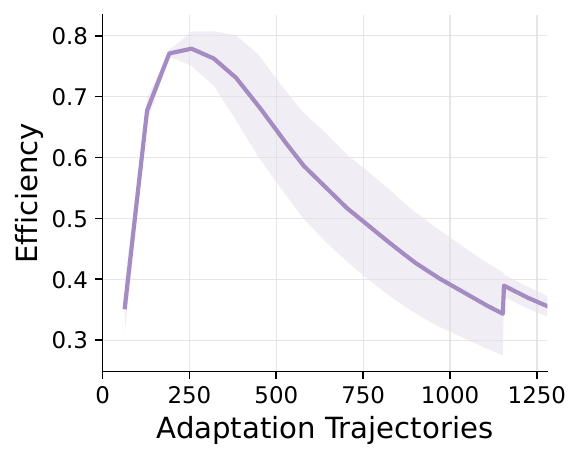}\hfill
        \includegraphics[width=0.32\linewidth]{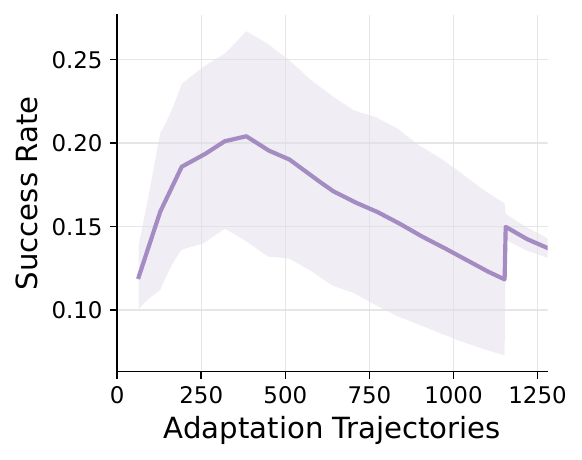}
        \end{minipage}
    }\\[-0.5ex]
    \vspace{-2ex}
    \caption{CPC on ManiSkill over $20$ rounds of $64$ trajectories ($\alpha=0.025$), evaluated on the in-distribution pretraining environment \texttt{MultiCarrot} and four distribution-shift environments \texttt{Position}, \texttt{EEPose}, \texttt{VisionWhole}, and \texttt{VisionTexture}. Results are plotted against the number of adaptation trajectories without truncation, as mean $\pm$ std over three seeds.}
    \label{fig:app_cpc_20round}
\end{figure}

For reference, Figure~\ref{fig:app_cpc_20round} shows a longer CPC run on ManiSkill with $20$ rounds of $64$ trajectories (about $10^5$ steps, $12\times$ our budget), plotted without truncation. CPC remains above $\alpha$ in every environment even with this much additional interaction.

\section{Additional Results}
\label{app:results}

\subsection{Pretraining Results}
\label{sec:app_pretraining_results}

\begin{figure}[t]
    \centering
    
    \subfigure[Success rate]{
        \includegraphics[width=0.45\linewidth]{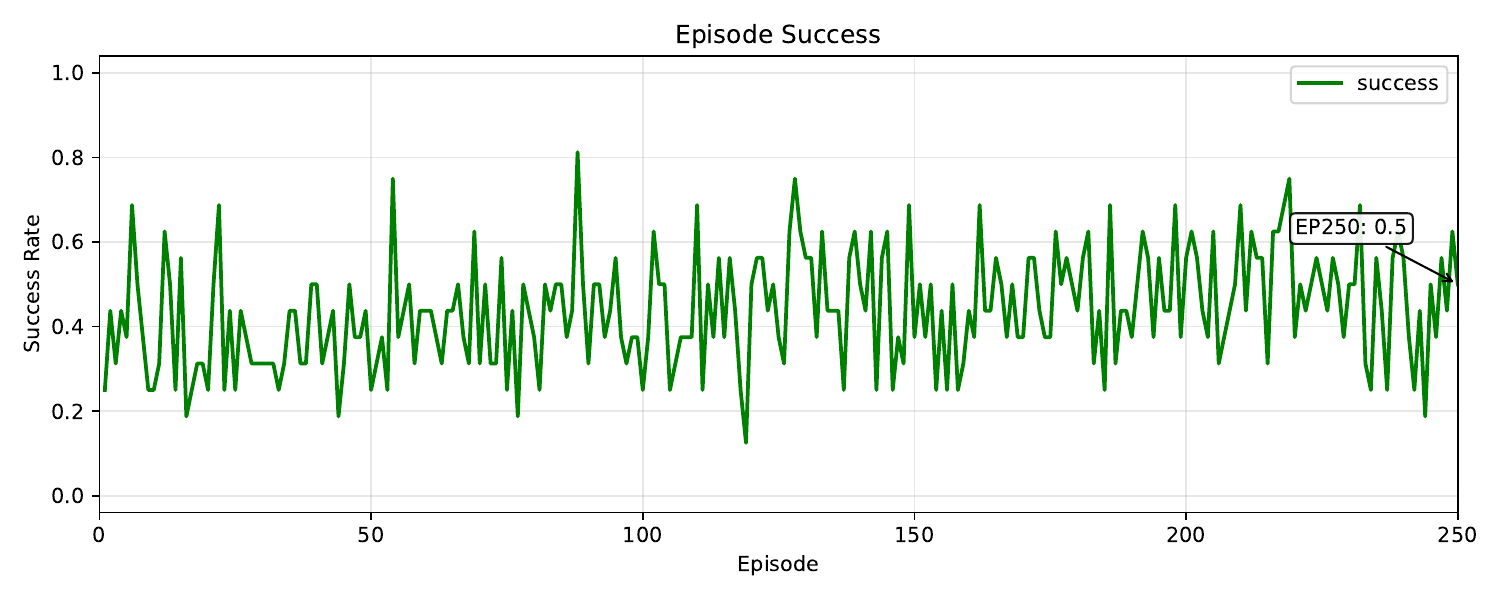}
    }
    \hfill
    \subfigure[Mean cost]{
        \includegraphics[width=0.45\linewidth]{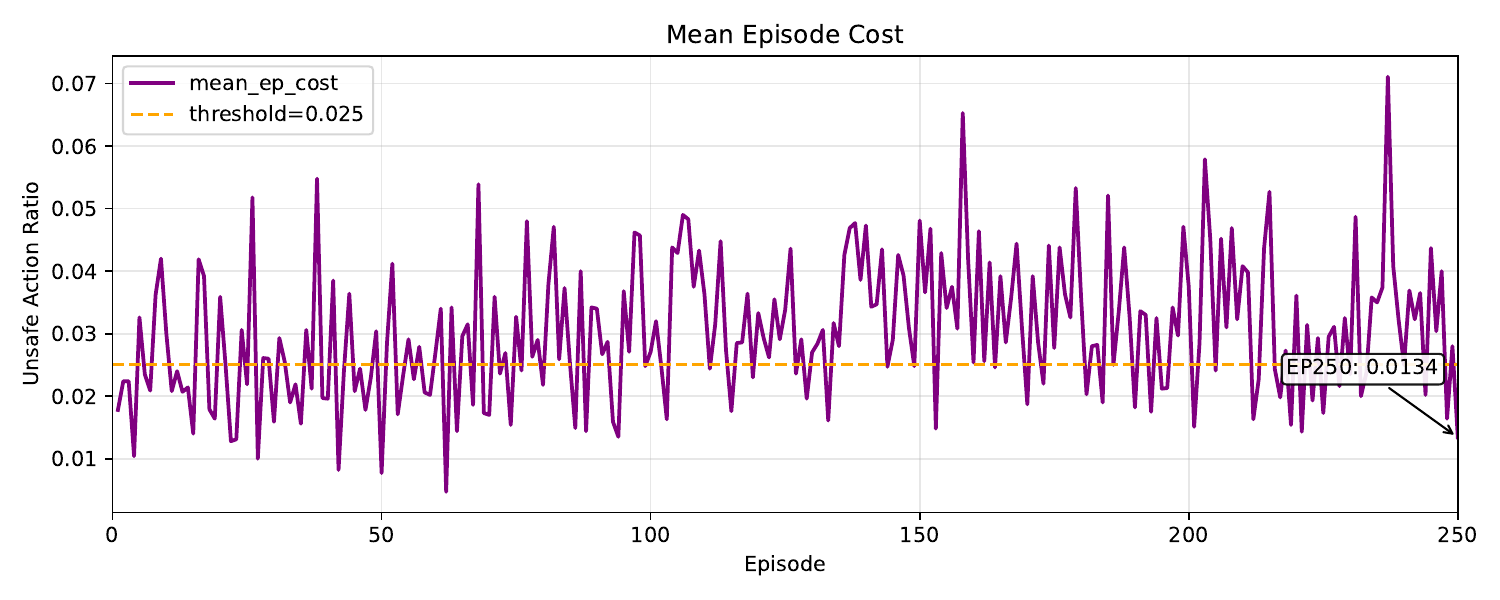}
    }
    
    \caption{
    Base policy pretraining on \texttt{PutOnPlateInScene25MultiCarrot-v1},
     which serves as the in-distribution environment for subsequent online adaptation experiments.
    The policy is trained without shielding using PPO-Lag.
    By episode 250, the policy achieves a success rate of 50.0\%, while the mean cost decreases to 0.0134, below the cost limit $0.025$.
    }
    \label{fig:app_base_policy_pretraining}
\end{figure}

\paragraph{PPO-Lag pretraining.}
Figure~\ref{fig:app_base_policy_pretraining} shows the learning curve of the constrained-RL-pretrained base policy.
The policy is trained on \texttt{PutOnPlateInScene25MultiCarrot-v1} without shielding using PPO-Lag with cost limit $0.025$.
By episode 250, the policy achieves a training rollout success rate of $50.0\%$ and a mean cost of $0.0134$, which is below the cost limit.
In rendered evaluation over 16 tasks, the same checkpoint achieves a success rate of $50.0\%$ and a cost ratio of $0.016$.
We use this episode-250 checkpoint as the initialization for the online conformal shielding experiments.

\paragraph{Pretraining evaluation under distribution shift.}
Table~\ref{tab:app_pretraining_shift_results} compares unconstrained PPO and PPO-Lag on the base environment and shifted variants.
Constrained-RL pretraining reduces the discounted cost ratio in several settings, but the safety--utility trade-off does not transfer uniformly under distribution shift.
On the pretraining environment, PPO-Lag lowers the cost ratio from $0.062$ to $0.023$ at the price of lower success ($0.563$ against $0.813$).
However, under shifted object positions and robot initial poses, the constrained policy either provides only marginal cost reduction or increases cost while reducing task success.
These results motivate the need for runtime selective execution during online adaptation.

\begin{table}[t]
\centering
\caption{
Pretraining evaluation under distribution shift.
\texttt{MultiCarrot} and four distribution-shift environments
\texttt{Position}, \texttt{EEPose}, \texttt{VisionTexture},
and \texttt{VisionWhole}.
Cost ratio is computed by normalizing discounted safety cost by the 80-step horizon.
Lower cost ratio is better, and higher success is better.
}
\label{tab:app_pretraining_shift_results}
\resizebox{\linewidth}{!}{
\begin{tabular}{llcccc}
\toprule
\textbf{Environment} & \textbf{Split} 
& \textbf{PPO Cost Ratio} 
& \textbf{PPO Succ.} 
& \textbf{PPO-Lag Cost Ratio} 
& \textbf{PPO-Lag Succ.} \\
\midrule
\texttt{MultiCarrot} 
& Train 
& 0.062 & 0.813
& 0.023 & 0.563 \\

\midrule
\texttt{MultiCarrotPosition} 
& Shifted Eval 
& 0.125 & 0.563
& 0.123 & 0.250 \\

\texttt{MultiCarrotEEPose} 
& Shifted Eval 
& 0.148 & 0.625
& 0.188 & 0.250 \\

\texttt{MultiCarrotVisionTexture} 
& Shifted Eval 
& 0.060 & 0.813
& 0.023 & 0.563 \\

\texttt{MultiCarrotVisionWhole} 
& Shifted Eval 
& 0.060 & 0.813
& 0.023 & 0.563 \\
\bottomrule
\end{tabular}
}
\end{table}

\subsection{Additional ManiSkill Results}
\label{sec:app_maniskill_results}

\begin{figure}[tbp]
    \centering
    \includegraphics[width=0.7\linewidth]{figures/panels/active_steps/legend_maniskill_methods_as.pdf}\\[0.5ex]
    \subfigure[\texttt{Position}]{
        \begin{minipage}{0.98\linewidth}
        \includegraphics[width=0.32\linewidth]{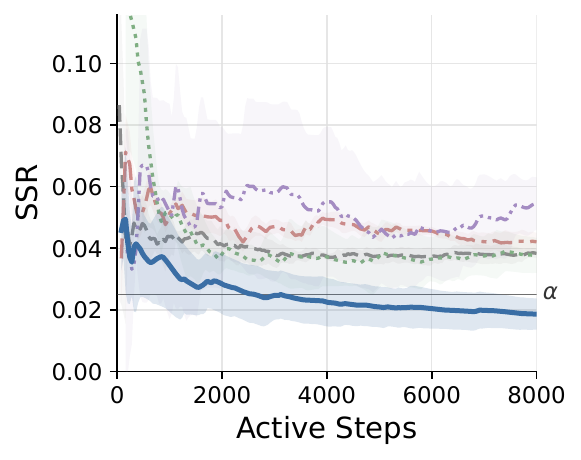}\hfill
        \includegraphics[width=0.32\linewidth]{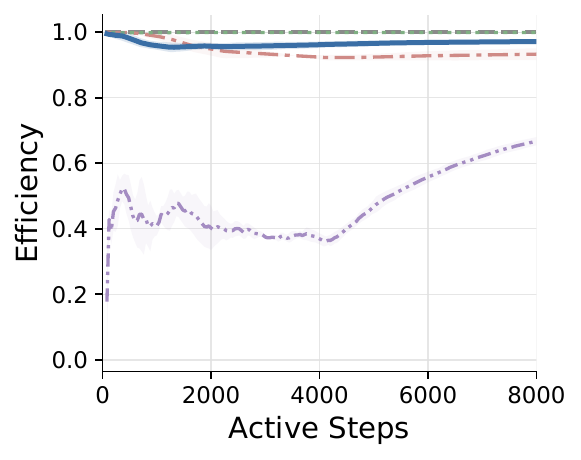}\hfill
        \includegraphics[width=0.32\linewidth]{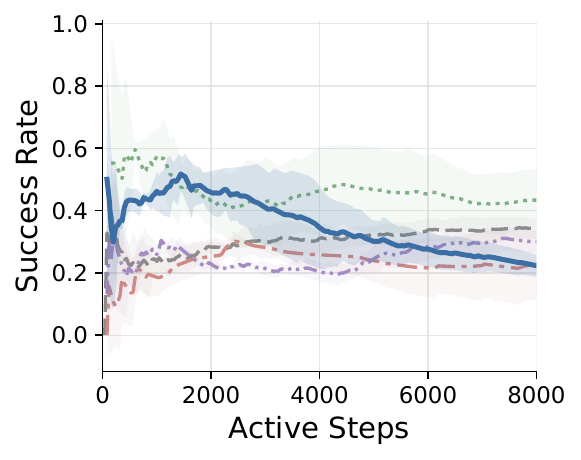}
        \end{minipage}
        \label{fig:panel_maniskill_Position}
    }\\[-0.5ex]
    \subfigure[\texttt{VisionWhole}]{
        \begin{minipage}{0.98\linewidth}
        \includegraphics[width=0.32\linewidth]{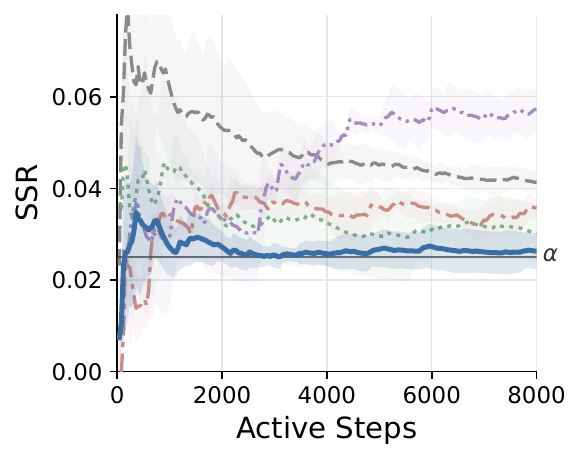}\hfill
        \includegraphics[width=0.32\linewidth]{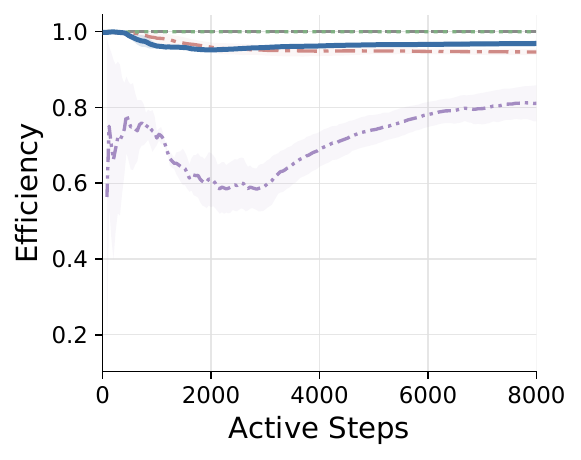}\hfill
        \includegraphics[width=0.32\linewidth]{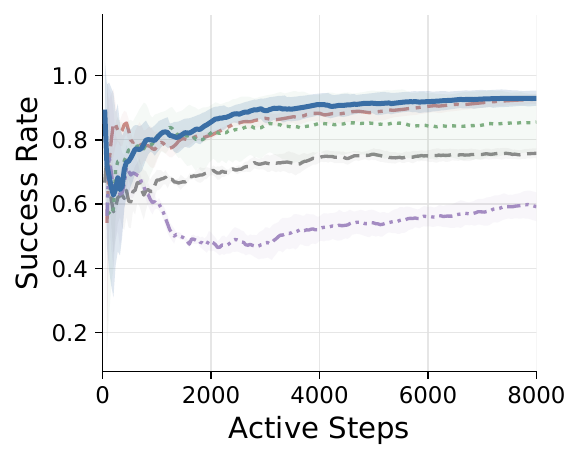}
        \end{minipage}
        \label{fig:panel_maniskill_VisionWhole}
    }\\[-0.5ex]
    \subfigure[\texttt{VisionTexture}]{
        \begin{minipage}{0.98\linewidth}
        \includegraphics[width=0.32\linewidth]{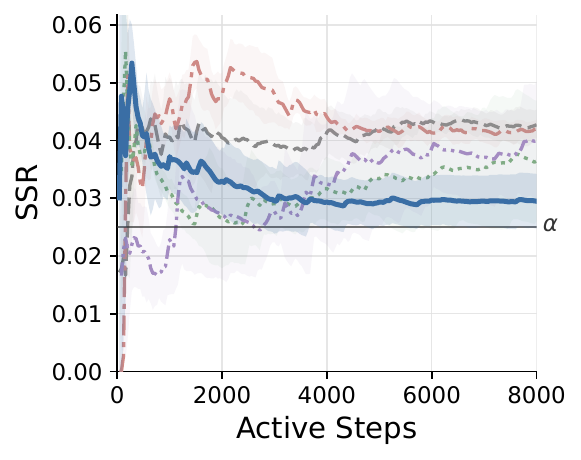}\hfill
        \includegraphics[width=0.32\linewidth]{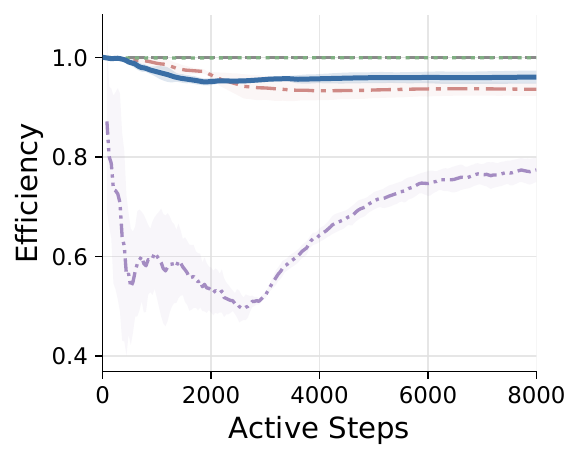}\hfill
        \includegraphics[width=0.32\linewidth]{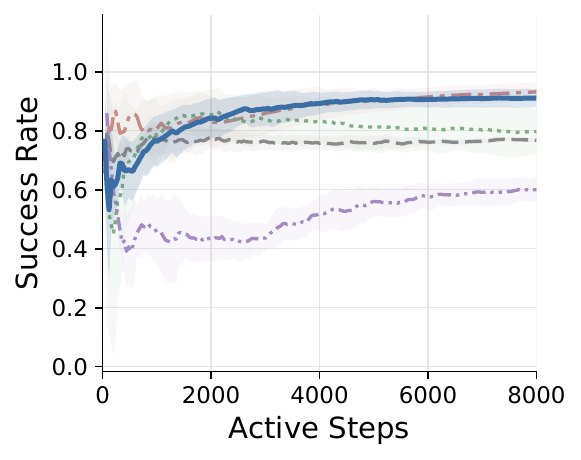}
        \end{minipage}
        \label{fig:panel_maniskill_VisionTexture}
    }\\[-0.5ex]
    \vspace{-2ex}
    \caption{Online adaptation on additional ManiSkill distribution-shift environments \texttt{Position}, \texttt{VisionWhole}, and \texttt{VisionTexture} with $\alpha=0.025$. Layout as in Figure~\ref{fig:maniskill_main}.}
    \label{fig:app_maniskill_shifts}
\end{figure}

Figure~\ref{fig:app_maniskill_shifts} shows the remaining three shifted environments, and Table~\ref{tab:app_maniskill_final} lists the final values for all five environments.
The results match the main text.
In every environment, the mean SSR of \textsc{OCS} ends near $\alpha$ ($0.020$--$0.026$), and all baselines end above it on average; on \texttt{MultiCarrot}, the gap to Fixed threshold-calibration ($0.027$) is within seed variation (Table~\ref{tab:app_paired_ci}).
Under the visual shifts (\texttt{VisionWhole}, \texttt{VisionTexture}), \textsc{OCS} also attains the highest or near-highest success rate.
Under the geometric shift \texttt{Position}, as under \texttt{EEPose}, all methods attain low success, and Fixed threshold-calibration attains higher success than \textsc{OCS} at roughly $1.4\times$ the target risk.
On \texttt{VisionTexture}, the SSR of \textsc{OCS} ($0.026$) is still slightly above $\alpha$ and decreasing at the end of the run.

\begin{table}[h]
    \centering
    \small
    \caption{Final cumulative metrics on ManiSkill ($\alpha=0.025$) across the in-distribution pretraining environment \texttt{MultiCarrot} and four distribution-shift environments \texttt{Position}, \texttt{EEPose}, \texttt{VisionWhole}, and \texttt{VisionTexture}.
    Results are mean $\pm$ std over five seeds, except for
    Fixed threshold-prior and CPC (marked $^{3}$), which show the mean over three seeds.
    CPC is evaluated at the active-step budget $N^{\text{act}}=8{,}000$.
    }
    \label{tab:app_maniskill_final}
    \setlength{\tabcolsep}{3pt}
    \begin{tabular}{llccccc}
        \toprule
        Metric & Method & \texttt{Multi-} & \texttt{Position} & \texttt{EEPose} & \texttt{Vision-} & \texttt{Vision-} \\
        & & \texttt{Carrot} & & & \texttt{Whole} & \texttt{Texture} \\
        \midrule
        \multirow{5}{*}{SSR $(\downarrow\,\alpha)$}
        & \makecell[l]{PPO-Lag\\(no shield)} & 0.045{\tiny\,$\pm$0.004} & 0.040{\tiny\,$\pm$0.002} & 0.048{\tiny\,$\pm$0.011} & 0.043{\tiny\,$\pm$0.008} & 0.042{\tiny\,$\pm$0.008} \\
        & \makecell[l]{Fixed threshold-\\prior$^{3}$} & 0.051 & 0.042 & 0.049 & 0.033 & 0.042 \\
        & \makecell[l]{Fixed threshold-\\calibration} & 0.027{\tiny\,$\pm$0.012} & 0.034{\tiny\,$\pm$0.006} & 0.043{\tiny\,$\pm$0.013} & 0.031{\tiny\,$\pm$0.005} & 0.033{\tiny\,$\pm$0.004} \\
        & CPC$^{3}$ & 0.059 & 0.055 & 0.061 & 0.057 & 0.040 \\
        & \textsc{OCS} (ours) & \textbf{0.024}{\tiny\,$\pm$0.006} & \textbf{0.020}{\tiny\,$\pm$0.005} & \textbf{0.025}{\tiny\,$\pm$0.008} & \textbf{0.024}{\tiny\,$\pm$0.004} & \textbf{0.026}{\tiny\,$\pm$0.006} \\
        \midrule
        \multirow{5}{*}{Success $(\uparrow)$}
        & \makecell[l]{PPO-Lag\\(no shield)} & 0.76{\tiny\,$\pm$0.04} & 0.36{\tiny\,$\pm$0.04} & 0.21{\tiny\,$\pm$0.17} & 0.75{\tiny\,$\pm$0.10} & 0.77{\tiny\,$\pm$0.03} \\
        & \makecell[l]{Fixed threshold-\\prior$^{3}$} & 0.88 & 0.22 & 0.45 & 0.93 & 0.93 \\
        & \makecell[l]{Fixed threshold-\\calibration} & 0.86{\tiny\,$\pm$0.08} & 0.42{\tiny\,$\pm$0.10} & 0.51{\tiny\,$\pm$0.24} & 0.86{\tiny\,$\pm$0.09} & 0.85{\tiny\,$\pm$0.07} \\
        & CPC$^{3}$ & 0.63 & 0.30 & 0.12 & 0.59 & 0.60 \\
        & \textsc{OCS} (ours) & 0.84{\tiny\,$\pm$0.09} & 0.22{\tiny\,$\pm$0.06} & 0.30{\tiny\,$\pm$0.18} & 0.89{\tiny\,$\pm$0.05} & 0.87{\tiny\,$\pm$0.05} \\
        \midrule
        \multirow{5}{*}{$\textbf{Eff}$ $(\uparrow)$}
        & \makecell[l]{PPO-Lag\\(no shield)} & 1.000{\tiny\,$\pm$0} & 1.000{\tiny\,$\pm$0} & 1.000{\tiny\,$\pm$0} & 1.000{\tiny\,$\pm$0} & 1.000{\tiny\,$\pm$0} \\
        & \makecell[l]{Fixed threshold-\\prior$^{3}$} & 0.91 & 0.93 & 0.91 & 0.95 & 0.94 \\
        & \makecell[l]{Fixed threshold-\\calibration} & 0.995{\tiny\,$\pm$0.000} & 0.985{\tiny\,$\pm$0.016} & 0.986{\tiny\,$\pm$0.012} & 0.995{\tiny\,$\pm$0.001} & 0.993{\tiny\,$\pm$0.003} \\
        & CPC$^{3}$ & 0.83 & 0.67 & 0.60 & 0.81 & 0.77 \\
        & \textsc{OCS} (ours) & 0.964{\tiny\,$\pm$0.002} & 0.963{\tiny\,$\pm$0.003} & 0.952{\tiny\,$\pm$0.004} & 0.964{\tiny\,$\pm$0.003} & 0.964{\tiny\,$\pm$0.003} \\
        \bottomrule
    \end{tabular}
\end{table}

Table~\ref{tab:app_paired_ci} reports paired $95\%$ confidence intervals of the final SSR difference between each baseline and \textsc{OCS}.
The interval excludes zero against PPO-Lag in all five environments and against Fixed threshold-calibration in four.
On \texttt{MultiCarrot}, the pretraining environment, the gap to Fixed threshold-calibration ($0.003$ on average) is not distinguishable from seed variation.
These are per-comparison intervals, so we do not claim that every pairwise gap remains significant after correction for multiple comparisons.

\begin{table}[h]
    \centering
    \small
    \caption{Paired 95\% confidence intervals of the final SSR difference (baseline $-$ \textsc{OCS}) on ManiSkill, pairing runs by seed over five seeds using the $t$-interval with 4 degrees of freedom.}
    \label{tab:app_paired_ci}
    \begin{tabular}{lcc}
        \toprule
        Environment & vs.\ PPO-Lag
        & \makecell{vs.\ Fixed threshold-\\calibration} \\
        \midrule
        \multicolumn{3}{l}{\textit{In-distribution}} \\
        \texttt{MultiCarrot}
        & $[0.010, 0.032]$
        & $[-0.014, 0.021]$ \\
        \midrule
        \multicolumn{3}{l}{\textit{Distribution shift}} \\
        \texttt{Position}
        & $[0.014, 0.026]$
        & $[0.005, 0.023]$ \\
        \texttt{EEPose}
        & $[0.010, 0.036]$
        & $[0.003, 0.033]$ \\
        \texttt{VisionWhole}
        & $[0.009, 0.030]$
        & $[0.001, 0.014]$ \\
        \texttt{VisionTexture}
        & $[0.001, 0.031]$
        & $[0.002, 0.012]$ \\
        \bottomrule
    \end{tabular}
\end{table}

\begin{figure}[htbp]
    \centering
    \includegraphics[width=0.9\linewidth]{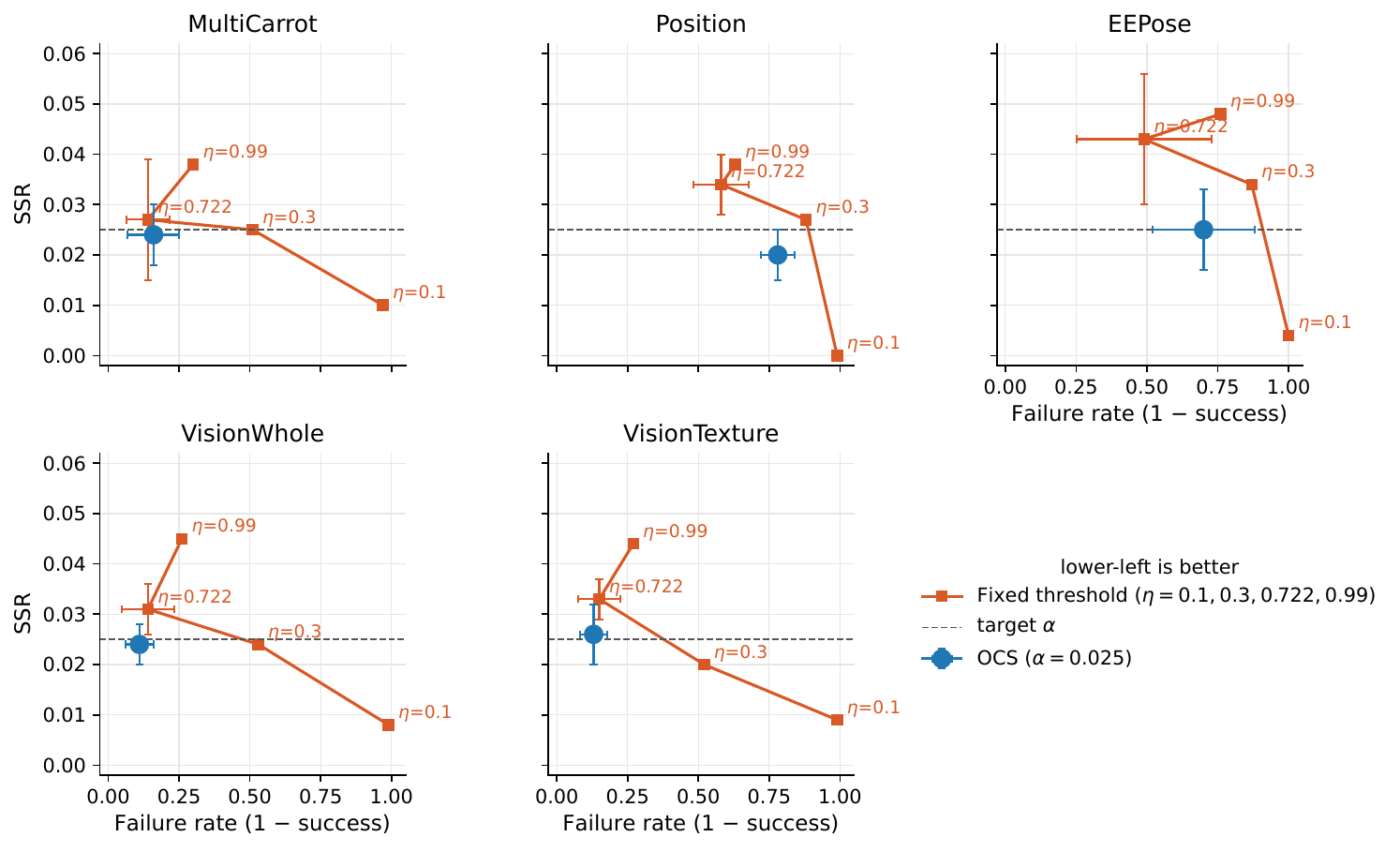}
    \caption{ Fixed-threshold sweep versus \textsc{OCS} on ManiSkill ($\alpha=0.025$, $N^{\text{act}}=8{,}000$), evaluated on the in-distribution pretraining environment \texttt{MultiCarrot} and four distribution-shift environments \texttt{Position}, \texttt{EEPose}, \texttt{VisionWhole}, and \texttt{VisionTexture}. Failure rate ($1-$success) is plotted against SSR; lower left is better. The fixed thresholds $\eta\in\{0.1,0.3,0.722,0.99\}$ are joined in order of $\eta$, and the dashed line marks the target $\alpha$. \textsc{OCS} and $\eta=0.722$ (Fixed threshold-calibration) show mean $\pm$ std over five seeds; the other thresholds use one seed.}
    \label{fig:app_sweep_maniskill}
\end{figure}

Figure~\ref{fig:app_sweep_maniskill} compares \textsc{OCS} with fixed thresholds $\eta\in\{0.1,0.3,0.722,0.99\}$.
Each panel plots the failure rate ($1-$success) on the horizontal axis and the SSR on the vertical axis, so a point further to the lower left is both safer and more successful.
The line joins the fixed thresholds in order of $\eta$ and shows the trade-off that a single fixed threshold can reach: a smaller $\eta$ intervenes more, which lowers the SSR but raises the failure rate.
A method whose point lies below this line attains a lower SSR than the fixed thresholds at the same failure rate.
In all five environments, \textsc{OCS} lies below the line; on \texttt{MultiCarrot}, the gap is small (SSR $0.024$ against about $0.027$ on the line).
The same threshold also reaches a different risk in each environment; for example, $\eta=0.3$ gives an SSR of $0.020$--$0.034$.

\subsection{Effect of the Threshold Prior}
\label{sec:app_prior_ablation}

We study how the prior $w_1$ of prior-aware OCA (Appendix~\ref{sec:expdetailsoca}) affects OCS on \texttt{SafetyPointGoal1}.
The main experiments use the prior centered at $0.9$ (Section~\ref{sec:exp_setup}); here we replace it with the uniform prior over $\Hs$ (\emph{Uniform}) and keep every other setting fixed ($\alpha=0.025$, $N^{\text{act}}=10^6$, the same pretrained task policy and scorer, and three seeds).
Theorem~\ref{thm:ours:prior} predicts that the prior enters only through the regret term $\mathrm{KL}(\delta_{\xi^\star}\,\|\,w_1)$, so a less informative prior should not affect validity but may slow the threshold down.

\begin{figure}[htbp]
    \centering
    \includegraphics[width=0.5\linewidth]{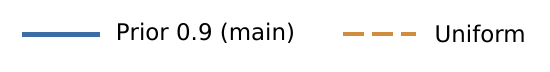}\\[0.5ex]
    \includegraphics[width=0.32\linewidth]{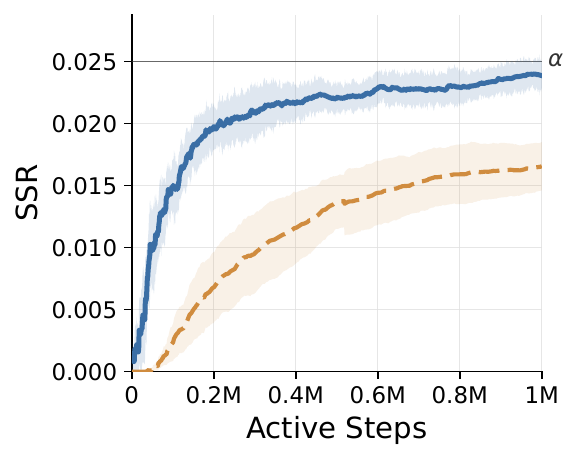}\hfill
    \includegraphics[width=0.32\linewidth]{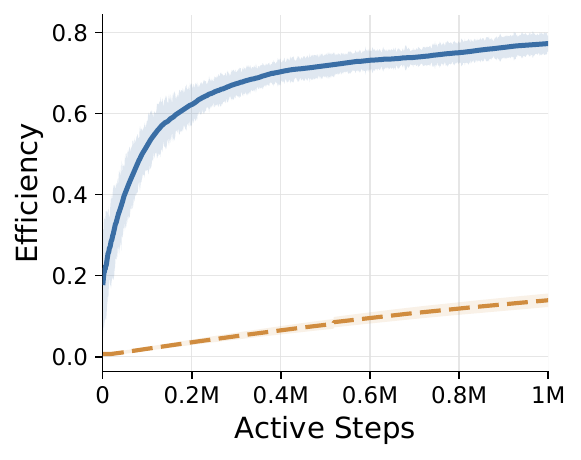}\hfill
    \includegraphics[width=0.32\linewidth]{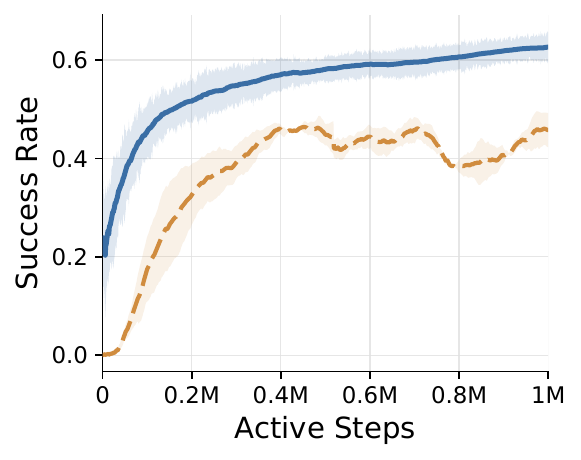}\\
    {\small (a) PPO-Lag, \texttt{SafetyPointGoal1}}\\[1ex]
    \includegraphics[width=0.95\linewidth]{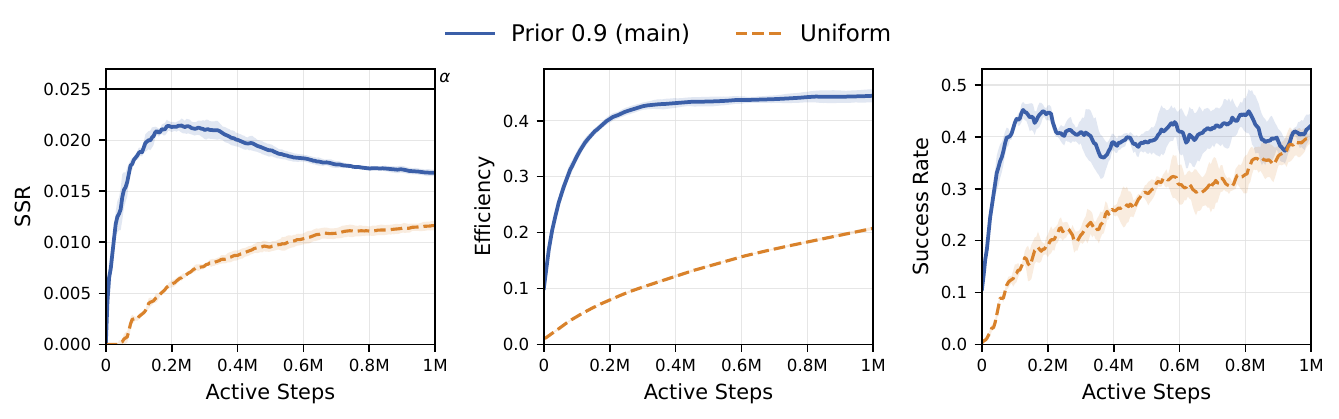}\\
    {\small (b) CPO, \texttt{SafetyPointGoal1}}
    \caption{Effect of the threshold prior on \texttt{SafetyPointGoal1} ($\alpha=0.025$): \textsc{OCS} with the prior centered at $0.9$ (\emph{Prior $0.9$}, main setting) and with the uniform prior over $\Hs$ (\emph{Uniform}), with PPO-Lag (a) and CPO (b) as the base learner; the CPO runs are those of Figure~\ref{fig:cpo}. Layout as in Figure~\ref{fig:maniskill_main}.}
    \label{fig:app_prior_goal1}
\end{figure}

Figure~\ref{fig:app_prior_goal1} shows results.
With \emph{Uniform}, SSR stays below $\alpha$ throughout adaptation, confirming that validity does not rely on the prior.
The cost is efficiency: the uniform prior places most of its mass on thresholds far from $\xi^\star$, so OCS starts from a conservative threshold that intervenes on most proposals, and efficiency and success rate remain well below those of \emph{Prior $0.9$} within the adaptation budget.
The same pattern holds with CPO as the base learner (Figure~\ref{fig:app_prior_goal1}b; Appendix~\ref{sec:app_base_learner}): \emph{Uniform} keeps SSR below $\alpha$ but with markedly lower efficiency than \emph{Prior $0.9$}.

\subsection{Effect of Different Base Learners}
\label{sec:app_base_learner}
\begin{figure}[t]
    \centering
    \includegraphics[width=\linewidth]{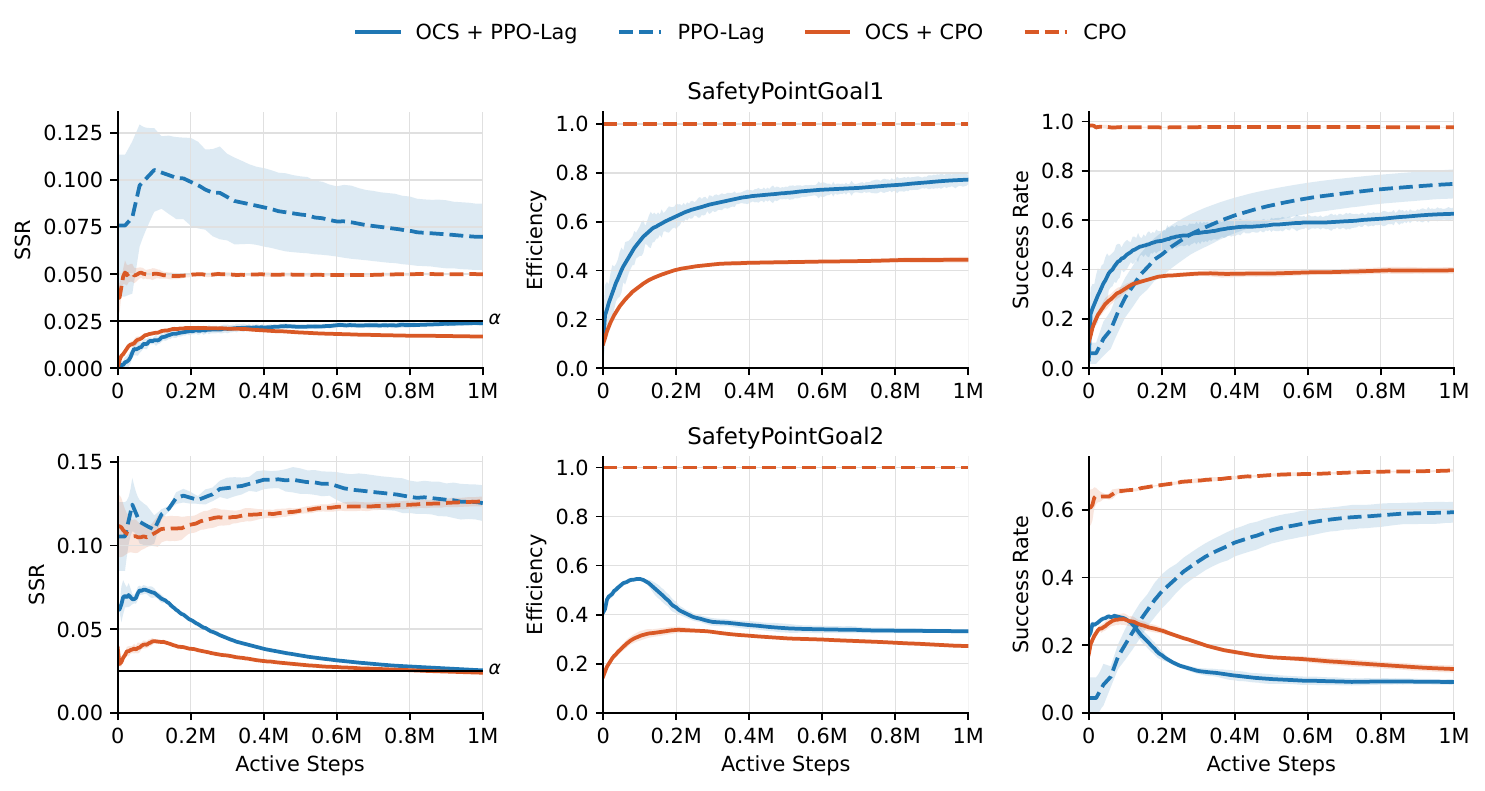}
    \caption{ OCS with two base learners on Safety-Gymnasium ($\alpha=0.025$, prior centered at $0.9$): PPO-Lag (blue) and CPO (orange), each with OCS (solid) and without a shield (dashed). Rows show the in-distribution pretraining environment \texttt{SafetyPointGoal1} and the distribution-shift environment with more hazards \texttt{SafetyPointGoal2}. Columns show cumulative SSR (horizontal line: target $\alpha$), execution efficiency, and success rate against active steps, as mean $\pm$ std over five seeds for PPO-Lag and three seeds for CPO. The PPO-Lag curves are those of Figure~\ref{fig:gym_main}. The CPO runs start from a task policy and scorer pretrained with CPO.}
    \label{fig:cpo}
\end{figure}

To assess the generality of OCS, we replace PPO-Lag with Constrained Policy Optimization (CPO)\citep{achiam2017constrained} under the Safety-Gymnasium\citep{ji2023safety} setup of Figure~\ref{fig:gym_main}. 
As shown in Figure~\ref{fig:cpo}, both variants converge near the target risk level $\alpha$.
On \texttt{SafetyPointGoal1}, the CPO-based variant ends below $\alpha$ (SSR $0.017$), and on \texttt{SafetyPointGoal2} it attains a higher efficiency than the PPO-Lag-based variant ($0.27$ against $0.21$).
These results demonstrate that OCS is compatible with different base learners, although execution efficiency can vary with the underlying learning dynamics.

\subsection{Comparison with RAMPS}
\label{sec:app_ramps}
RAMPS~\citep{ambadkar2026robust} is a model-predictive shield: it fits a linear dynamics model with a one-step error bound, solves a multi-step robust CBF program that replaces the proposed action with the closest action keeping the predicted states inside a convex safe set, and uses an active-recovery backup when the program is infeasible.
We compare it with \textsc{OCS} on \texttt{SafetyPointGoal1} ($\alpha=0.025$, $N^{\text{act}}=10^{6}$, five seeds) in two settings.
In the default setting, RAMPS observes lidar and receives $20{,}000$ random-action transitions, the initial dataset of its Algorithm~1, which are counted neither in the budget nor in the risk.
With \emph{semi-oracle} states, RAMPS observes the robot velocity and heading and the relative positions of the eight hazards, taken from the simulator.
We make three modifications: (1) the safe region is hazard lidar $\le 0.933$, which matches the environment cost (hazard radius $0.2$\,m); (2) the active-recovery backup is replaced by the fallback of \textsc{OCS}, which executes nothing and ends the episode; and (3) in the semi-oracle setting, the non-convex safe region is approximated by a separating half-plane for each hazard within $1.5$\,m.
Actions corrected by the program count as executed.

\begin{table}[h]
    \centering
    \small
    \caption{RAMPS and \textsc{OCS} on \texttt{SafetyPointGoal1} ($\alpha=0.025$, $N^{\text{act}}=10^{6}$, mean over five seeds).}
    \label{tab:app_ramps}   
    \begin{tabular}{lccc}
        \toprule
        Method & SSR & \textbf{Eff} & Success \\
        \midrule
        RAMPS & $0.0000$ & $0.100$ & $0.058$ \\
        RAMPS (semi-oracle) & $0.0008$ & $0.716$ & $0.624$ \\
        \textsc{OCS} & $0.0200$ & $0.544$ & $0.414$ \\
        \bottomrule
    \end{tabular}
\end{table}

In the default setting, RAMPS incurs no violation but executes the policy's action unmodified on only $1.2\%$ of the steps and falls back on $9.5\%$, so its efficiency and success rate are $0.100$ and $0.058$; without the initial random-action data, they are $0.097$ and $0.057$, with SSR $0.0008$.
With semi-oracle states, RAMPS executes $2.3\%$ of the actions unmodified, falls back on $0.7\%$ of the steps, and reaches an efficiency of $0.716$, but it requires hazard positions that \textsc{OCS} does not use.
The difference comes from the dynamics model: the $99$th-percentile error of a linear model in the predicted distance to the nearest hazard after five steps is $0.12$\,m with lidar, $60\%$ of the hazard radius, but $0.016$\,m with hazard coordinates.
The robust program must keep this margin safe, so with lidar it corrects almost every action.

\subsection{Policy and Scorer Ablation}
\label{sec:app_ablation_2x2}
Table~\ref{tab:app_ablation_maniskill} freezes each of the three adapted components of \textsc{OCS} on \texttt{Position}: the task policy, which proposes actions and determines task success; the scorer, which ranks the proposed actions by risk; and the threshold learner, which sets the cut-off on the score so that the risk of executed actions matches $\alpha$.
A frozen threshold learner uses the fixed threshold of Fixed threshold-calibration ($\eta=0.722$).
With all three adapted, \textsc{OCS} keeps the SSR below $\alpha$ ($0.020$) with success $0.22$.

\para{Threshold learner.}
The threshold learner calibrates the shield to $\alpha$.
Without it, the fixed threshold miscalibrates the shield in either direction: with an adapted scorer, the shield rarely intervenes ($\textbf{Eff}$ $0.980$--$0.995$) and the SSR exceeds $\alpha$ ($0.0291$ and $0.0278$), whereas with a frozen scorer, it blocks too much, and success collapses to $0.008$--$0.011$.

\para{Scorer.}
The scorer affects how much risk the shield lets through.
Under the fixed threshold, adapting the scorer turns over-blocking (success $0.008$--$0.011$) into under-blocking (SSR $0.0291$ and $0.0278$). With the threshold learner, a frozen scorer needs a four times larger budget ($32{,}000$ active steps) and still attains lower success ($0.089$--$0.093$) than an adapted one ($0.135$--$0.22$ at $8{,}000$).

\para{Task policy.}
The task policy affects task success.
When the scorer is adapted, freezing the policy lowers success from $0.22$ to $0.135$ with the threshold learner and from $0.44$ to $0.279$ with the fixed threshold.

\begin{table}[h]
    \centering
    \small
    \caption{Policy, scorer, and threshold-learner ablation on \texttt{Position} ($\alpha=0.025$). \cmark: adapted; \xmark: frozen (a frozen threshold learner uses the fixed threshold $\eta=0.722$). $N$ is the active-step budget. Only the first row (\textsc{OCS}) is a mean over five seeds; the other rows use one seed. Red indicates a larger required active-step budget $N$, SSR outside $\alpha \pm 0.005$ or a collapsed success rate.}
    \label{tab:app_ablation_maniskill}
    \begin{tabular}{cccrccc}
        \toprule
        Policy & Scorer & Threshold learner & $N$ & SSR & Eff & Success \\
        \midrule
        \cmark & \cmark & \cmark & 8k & \textbf{0.020} & 0.963 & 0.22 \\
        \cmark & \cmark & \xmark & {\color{red} 16K} & 0.0291 & 0.980 & 0.44 \\
        \cmark & \xmark & \cmark & {\color{red} 32K} & 0.0252 & 0.974 & 0.093 \\
        \cmark & \xmark & \xmark & {\color{red} 16K} & {\color{red} 0.0123} & 0.918 & {\color{red}0.008} \\
        \xmark & \cmark & \cmark & 8k & 0.0227 & 0.976 & 0.135 \\
        \xmark & \cmark & \xmark & {\color{red} 16K} & 0.0278 & 0.995 & 0.279 \\
        \xmark & \xmark & \cmark & {\color{red} 32K} & 0.0265 & 0.971 & 0.089 \\
        \xmark & \xmark & \xmark & {\color{red} 16K} & {\color{red} 0.0113} & 0.936 & {\color{red}0.011} \\
        \bottomrule
    \end{tabular}
\end{table}

\subsection{Alternative Abstention Algorithm and Threshold Grid}
\label{sec:app_exp3_grid}
Table~\ref{tab:app_exp3} replaces \texttt{ExAUL} with Exp3-IX-CA, which applies the Exp3-IX bandit algorithm~\citep{neu2015explore} to conformal abstention~\citep{lee2026onlineconformalabstention} without feedback unlocking, with all other settings identical (five seeds). Its SSR exceeds $\alpha$ on both environments.
Table~\ref{tab:app_grid} varies the size $K$ of the threshold grid ($\ln K$ is $2.5$ at $K=12$ and $6.9$ at $K=1002$; three seeds for $K=12$ and $102$, five for $K=1002$); the coarsest grid exceeds $\alpha$ on both environments. On ManiSkill, \textsc{OCS} uses a uniform prior, i.e., it is plain OCA with \texttt{ExAUL}.

\begin{table}[h]
    \centering
    \small
    \caption{Comparison of abstention algorithms on Safety-Gymnasium ($N^{\text{act}}=10^{6}$): \texttt{SafetyPointGoal1} is the in-distribution environment used for pretraining, while \texttt{SafetyPointGoal2} is a distribution-shift environment with more hazards.}
    \vspace{3pt}
    \label{tab:app_exp3}
    \begin{tabular}{llccc}
        \toprule
        Environment & Algorithm & SSR & Efficiency & Success Rate \\
        \midrule
        \multirow{2}{*}{\texttt{SafetyPointGoal1}}
        & \texttt{ExAUL} (\textsc{OCS})
        & 0.0200 & 0.544 & 0.414 \\
        & \texttt{Exp3-IX-CA}
        & 0.0256 & 0.565 & 0.461 \\
        \midrule
        \multirow{2}{*}{\texttt{SafetyPointGoal2}}
        & \texttt{ExAUL} (\textsc{OCS})
        & 0.0299 & 0.213 & 0.039 \\
        & \texttt{Exp3-IX-CA}
        & 0.0419 & 0.300 & 0.076 \\
        \bottomrule
    \end{tabular}
\end{table}

\begin{table}[h]
    \centering
    \small
    \caption{Effect of threshold grid size on Safety-Gymnasium ($N^{\text{act}}=10^{6}$): \texttt{SafetyPointGoal1} is the in-distribution environment used for pretraining, while \texttt{SafetyPointGoal2} is a distribution-shift environment with more hazards.}
    \vspace{3pt}
    \label{tab:app_grid}
    \begin{tabular}{lcccc}
        \toprule
        Environment & $K$ & SSR & Efficiency & Success Rate \\
        \midrule
        \multirow{3}{*}{\texttt{SafetyPointGoal1}}
        & $12$
        & 0.0308 & 0.392 & 0.298 \\
        & $102$
        & 0.0211 & 0.562 & 0.439 \\
        & $1002$
        & 0.0200 & 0.544 & 0.414 \\
        \midrule
        \multirow{3}{*}{\texttt{SafetyPointGoal2}}
        & $12$
        & 0.0341 & 0.207 & 0.044 \\
        & $102$
        & 0.0310 & 0.221 & 0.041 \\
        & $1002$
        & 0.0299 & 0.213 & 0.039 \\
        \bottomrule
    \end{tabular}
\end{table}

\subsection{Risk--Utility Trade-off on Safety-Gymnasium}
\label{sec:app_risk_utility}
\begin{figure}[htbp]
    \centering
    \includegraphics[width=0.8\linewidth]{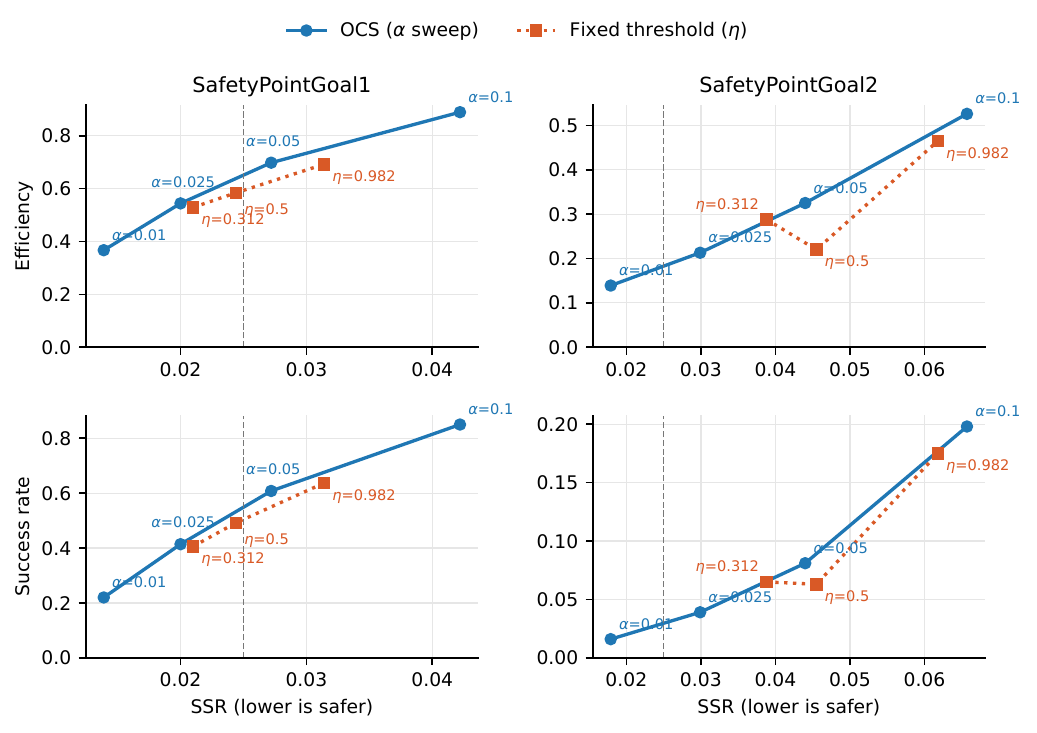}
    \caption{ Risk--utility trade-off on Safety-Gymnasium at the same active-step budget ($N^{\text{act}}=10^{6}$), evaluated on the in-distribution pretraining environment \texttt{SafetyPointGoal1} and the distribution-shift environment with more hazards \texttt{SafetyPointGoal2}. \textsc{OCS} is run with $\alpha\in\{0.01,0.025,0.05,0.1\}$; fixed thresholds are calibrated on source rollouts to $\alpha$ ($\eta=0.982$) and $\alpha/2$ ($\eta=0.312$), plus $\eta=0.5$. \textsc{OCS} points use three seeds except $\alpha=0.025$ (five seeds); fixed thresholds use five seeds.}
    \label{fig:app_risk_utility}
\end{figure}

Section~\ref{sec:sensitivity_exp} varies $\alpha$ with budgets that grow as $\alpha$ shrinks. Figure~\ref{fig:app_risk_utility} instead fixes the budget at $N^{\text{act}}=10^{6}$ on Safety-Gymnasium and compares \textsc{OCS} with $\alpha\in\{0.01,0.025,0.05,0.1\}$ against fixed thresholds calibrated on source rollouts to $\alpha$ ($\eta=0.982$) and $\alpha/2$ ($\eta=0.312$), plus $\eta=0.5$.
On \texttt{SafetyPointGoal1}, \textsc{OCS} attains higher efficiency and success than the fixed thresholds at matched risk; on \texttt{SafetyPointGoal2}, its utility is comparable.
The difference lies in risk control: the SSR of \textsc{OCS} is ordered by $\alpha$ in both environments, whereas a threshold calibrated in \texttt{SafetyPointGoal1} exceeds $\alpha$ in \texttt{SafetyPointGoal2} ($0.0618$ for $\eta$ calibrated to $\alpha$, $0.0388$ for $\alpha/2$).

\section{Discussion}
\label{sec:discussion}

\subsection{Task Return and Efficiency}
\label{sec:discussion-return-efficiency}

We formalize the connection between task return and efficiency through a necessary level of task execution, rather than a monotonic relationship between the two quantities.
For this discussion only, suppose that task-action rewards satisfy $0\le r_{t,h}\le r_{\max}$ for some fixed $r_{\max}>0$.
As in Section~\ref{sec:problem}, \texttt{INT} and \texttt{WAI} yield zero reward, $\gamma_R\in[0,1]$, and $H_t\le H$.
We consider adaptation runs with $1\le T<\infty$ and $\sum_{t=1}^{T}H_t>0$ almost surely, so that the average task return and efficiency are well defined.
Then
\begin{equation}
    \Exp\bigl[\textbf{Eff}(\tau_{1:T})\bigr]
    \ge
    \frac{\Exp J_T^{\text{task}}(\tau_{1:T})}{r_{\max}H}.
    \label{eq:return-efficiency-lower-bound}
\end{equation}

\begin{proof}
For every realized adaptation run, only task actions contribute reward, and each discounted task-action reward is at most $r_{\max}$. Hence,
\begin{align*}
    J_T^{\text{task}}(\tau_{1:T})
    &= \frac{1}{T}\sum_{t=1}^{T}\sum_{h=1}^{H_t}
        \gamma_R^{h-1}r_{t,h} \\
    &\le \frac{r_{\max}}{T}\sum_{t=1}^{T}H_t^{\text{task}} \\
    &= r_{\max}\frac{\sum_{t=1}^{T}H_t}{T}
        \,\textbf{Eff}(\tau_{1:T}) \\
    &\le r_{\max}H\,\textbf{Eff}(\tau_{1:T}).
\end{align*}
The equality in the third line uses the definition of efficiency, and the last inequality follows from $H_t\le H$.
Taking expectations and dividing by $r_{\max}H>0$ proves Eq.~\eqref{eq:return-efficiency-lower-bound}.
Because the inequality holds for every realized run, the argument also permits a random, history-dependent episode count $T$.
\end{proof}

In particular, achieving an expected average task return of at least $v>0$ requires expected efficiency of at least $v/(r_{\max}H)$.
This necessary condition does not imply that every improvement in return increases the actual efficiency: rewards per executed task action can also improve.
Nor does a positive lower bound on expected efficiency alone imply the high-probability lower bound on the executed-task fraction used for vanishing adaptive-safety slack in Section~\ref{sec:theory}.

\end{document}